\documentclass[letterpaper]{article}
\usepackage[preprint]{aaai2027}
\usepackage[hyphens]{url}
\usepackage{graphicx}
\usepackage{natbib}
\usepackage{caption}
\usepackage{amsmath,amssymb,amsthm,mathtools,bm}
\usepackage{booktabs,array,multirow}
\graphicspath{{figures/}}

\theoremstyle{definition}
\newtheorem{defn}{Definition}[section]
\newtheorem{fstatement}[defn]{Formal Statement}

\theoremstyle{plain}
\newtheorem{prop}[defn]{Proposition}
\newtheorem{thm}[defn]{Theorem}
\newtheorem{lem}[defn]{Lemma}
\newtheorem{cor}[defn]{Corollary}

\newcounter{algobox}
\renewcommand{\thealgobox}{\arabic{algobox}}
\newenvironment{algobox}[2]{%
\refstepcounter{algobox}\par\medskip\noindent\label{#2}%
\hrule\smallskip\noindent\textbf{Algorithm \thealgobox. #1}\par\smallskip%
\begin{enumerate}%
}{%
\end{enumerate}\smallskip\hrule\medskip%
}

\newcommand{\R}{\mathbb{R}}
\newcommand{\E}{\mathbb{E}}
\newcommand{\Cov}{\mathrm{Cov}}
\newcommand{\tr}{\mathrm{tr}}
\newcommand{\diag}{\mathrm{diag}}
\newcommand{\dd}{\mathrm{d}}

\newcommand{\msr}{MSRJD}
\newcommand{\wti}{WTI}
\newcommand{\cJ}{\mathcal{J}}
\newcommand{\cK}{\mathcal{K}}
\newcommand{\cO}{\mathcal{O}}

\newcommand{\cL}{\mathcal{L}}
\newcommand{\cQ}{\mathcal{Q}}

\newcommand{\cZ}{\mathcal{Z}}

\newcommand{\NumBridgeEnsemble}{100}
\newcommand{\NumBridgeCumObs}{1.65\times 10^{-3}}
\newcommand{\NumBridgeCumPred}{1.72\times 10^{-3}}
\newcommand{\NumBridgeCumDiff}{3.03\times 10^{-4}}
\newcommand{\NumBridgeRelCum}{4.1\%}
\newcommand{\NumBridgeRelRaw}{71\%}
\newcommand{\NumBridgeSeedFullWins}{95}
\newcommand{\NumBridgeSeedTotal}{100}
\newcommand{\NumBridgeSeedRmseRatioMedian}{0.17}
\newcommand{\NumBridgeMedErrRatioMid}{7.0}
\newcommand{\NumBridgeSeedShortfallMedian}{2.4}
\newcommand{\NumBridgeEndResidT}{-0.49}
\newcommand{\NumClosureMaxAbsZ}{2.07}
\newcommand{\NumClosureConservedZMax}{16}
\newcommand{\NumClosureConservedRelGapMax}{7.9\%}
\newcommand{\NumClosureCrnResid}{7.7\times 10^{-13}}
\newcommand{\NumClosureMaxLag}{40}
\newcommand{\NumClosureEnsemble}{16}
\newcommand{\NumClosureMidKick}{60}
\newcommand{\NumClosureLateKick}{120}
\newcommand{\NumClosureMaxZPermP}{0.73}
\newcommand{\NumClosureMaxZPermNinetyFive}{3.92}
\newcommand{\NumClosureEarlyConservedZ}{0.08}
\newcommand{\NumRemainderSlopeMin}{2.00}
\newcommand{\NumRemainderSlopeMax}{2.00}
\newcommand{\NumRemainderLinearFloor}{1.4\times 10^{-16}}
\newcommand{\NumRemainderMaxBoundRatio}{0.9997}
\newcommand{\NumMixedContactMin}{2.56}
\newcommand{\NumMixedContactMax}{2.77}
\newcommand{\NumMixedMaxRatioDev}{8.0\times 10^{-7}}
\newcommand{\NumDefectMaxAbsZ}{1.75}
\newcommand{\NumEtaSlopeCorrect}{2.00}
\newcommand{\NumEtaSlopeWrong}{1.00}
\newcommand{\NumEtaWrongOverCorrectBase}{58}
\newcommand{\NumEtaGridMin}{0.003125}
\newcommand{\NumEtaGridMax}{0.1}
\newcommand{\NumRestoreContractMin}{0.36\%}
\newcommand{\NumRestoreContractMax}{0.66\%}
\newcommand{\NumRestoreTMin}{11}
\newcommand{\NumRestoreTMax}{21}
\newcommand{\NumDwcFAuc}{0.019}
\newcommand{\NumDwcFDrift}{0.388}
\newcommand{\NumDwcFScore}{1.002}
\newcommand{\NumDwcAAuc}{0.063}
\newcommand{\NumRwbcAuc}{0.268}
\newcommand{\NumDwcOAucMax}{138}
\newcommand{\NumDwcODriftMax}{429}
\newcommand{\NumDwcOLossGapMax}{1.2\times 10^{-3}}
\newcommand{\NumDwcFIndAuc}{0.025}
\newcommand{\NumDwcFIndDrift}{0.419}
\newcommand{\NumScaleWdZeroDefect}{1.25\times 10^{-3}}
\newcommand{\NumScaleWdMaxDefect}{3.00\times 10^{-2}}
\newcommand{\NumScaleWdZeroStoch}{1.25\times 10^{-3}}
\newcommand{\NumScaleWdMaxStoch}{1.23\times 10^{-3}}
\newcommand{\NumScaleWdMaxExplicit}{2.87\times 10^{-2}}
\newcommand{\NumScaleWdZeroExcur}{5.39\times 10^{-2}}
\newcommand{\NumScaleWdMaxExcur}{1.29}
\newcommand{\NumScaleWdTangentCorrA}{0.80}
\newcommand{\NumScaleWdTangentCorrB}{0.82}
\newcommand{\NumScaleWdTangentCorrC}{0.92}
\newcommand{\NumScaleStochEffCorrMin}{0.60}
\newcommand{\NumScaleStochEffCorrMax}{0.86}
\newcommand{\NumScaleLrMinDefect}{1.12\times 10^{-3}}
\newcommand{\NumScaleLrMaxDefect}{1.35\times 10^{-3}}
\newcommand{\NumScaleLrMinEff}{1.33\times 10^{-2}}
\newcommand{\NumScaleLrMaxEff}{3.46\times 10^{-2}}
\newcommand{\NumScaleLrMinExcur}{2.16\times 10^{-2}}
\newcommand{\NumScaleLrMaxExcur}{1.56\times 10^{-1}}
\newcommand{\NumScaleClipRate}{0.442}
\newcommand{\NumScaleClipDefectOpen}{1.24\times 10^{-3}}
\newcommand{\NumScaleClipDefectTight}{7.32\times 10^{-4}}
\newcommand{\NumScaleClipExcurOpen}{5.37\times 10^{-2}}
\newcommand{\NumScaleClipExcurTight}{3.16\times 10^{-2}}
\newcommand{\NumScaleClipEffOpen}{1.90\times 10^{-2}}
\newcommand{\NumScaleClipEffTight}{2.88\times 10^{-2}}
\newcommand{\NumUpliftClipExcur}{0.176}
\newcommand{\NumUpliftLrExcur}{0.041}
\newcommand{\NumUpliftWdExcur}{0.042}
\newcommand{\NumUpliftWdExcurStoch}{0.0009}
\newcommand{\NumUpliftClipLogRatio}{0.036}
\newcommand{\NumUpliftClipExcurStd}{0.018}
\newcommand{\NumUpliftLrExcurStd}{0.018}
\newcommand{\NumUpliftWdExcurStd}{0.013}
\newcommand{\NumUpliftWdExcurStochStd}{0.0004}
\newcommand{\NumMlpBridgeEnsemble}{24}
\newcommand{\NumMlpBridgeCumObs}{-1.25}
\newcommand{\NumMlpBridgeCumPred}{-1.23}
\newcommand{\NumMlpBridgeCumDiff}{-0.73}
\newcommand{\NumMlpDiffShortfall}{1.7}
\newcommand{\NumMlpRelCum}{3.3\%}
\newcommand{\NumMlpRelCumDiff}{51\%}
\newcommand{\NumMlpCorrCum}{0.9999}
\newcommand{\NumMlpNetDriftNeg}{3.57}
\newcommand{\NumMlpNetDriftNegT}{10}
\newcommand{\NumMlpNetDriftZero}{-1.57}
\newcommand{\NumMlpNetDriftZeroT}{5.5}
\newcommand{\NumMlpNetDriftPos}{-16.6}
\newcommand{\NumMlpNetDriftPosT}{15}
\newcommand{\NumMlpDriftPredCorrMin}{0.992}
\newcommand{\NumMlpRwbcAuc}{0.505}
\newcommand{\NumMlpRwbcDrift}{0.853}
\newcommand{\NumMlpRwbcLossGap}{3.1\times 10^{-5}}
\newcommand{\NumMlpDwcFAuc}{0.031}
\newcommand{\NumMlpDwcFDrift}{0.888}
\newcommand{\NumMlpDwcFLossGap}{6.2\times 10^{-5}}
\newcommand{\NumMlpClosureEnsemble}{32}
\newcommand{\NumMlpClosureMaxLag}{40}
\newcommand{\NumMlpClosureKicks}{20, 120, 240}
\newcommand{\NumMlpClosureMaxAbsZ}{2.16}
\newcommand{\NumMlpClosureCrnResid}{8.1\times 10^{-4}}
\newcommand{\NumMlpClosureMaxZPermP}{0.57}
\newcommand{\NumMlpClosureMaxZPermNinetyFive}{3.37}
\newcommand{\NumMlpClosureConservedZEarly}{6.7}
\newcommand{\NumMlpClosureConservedZLate}{2.01}
\newcommand{\NumMlpClosureCrnMedian}{2.3\times 10^{-11}}
\newcommand{\NumMlpClosureCrnClean}{94}
\newcommand{\NumMlpClosureCrnTotal}{96}
\newcommand{\NumMlpClosureConservedGapEarly}{0.83\%}
\newcommand{\NumMlpClosureEarlyKick}{20}
\newcommand{\NumMlpClosureLateKick}{240}
\newcommand{\NumFashionCeRelCum}{7.9\%}
\newcommand{\NumFashionCeCorrCum}{0.999}
\newcommand{\NumFashionCeShortfall}{0.95}
\newcommand{\NumFashionCeRelCumDiffPct}{10\%}
\newcommand{\NumFashionCeSeedFullWins}{11}
\newcommand{\NumFashionCeEnsemble}{16}
\newcommand{\NumFashionCeRmseRatioMedian}{0.66}
\newcommand{\NumFashionCeFinalLoss}{0.51}
\newcommand{\NumDepthEnsemble}{8}
\newcommand{\NumDepthHiddenOne}{128}
\newcommand{\NumDepthHiddenTwo}{64}
\newcommand{\NumDepthCOneRelCum}{0.4\%}
\newcommand{\NumDepthCOneShortfall}{1.1}
\newcommand{\NumDepthCOneWins}{8}
\newcommand{\NumDepthCOneRmseRatio}{0.15}
\newcommand{\NumDepthCTwoRelCum}{1.0\%}
\newcommand{\NumDepthCTwoShortfall}{1.2}
\newcommand{\NumDepthCTwoRmseRatio}{0.09}
\newcommand{\NumBetaAucMax}{0.203}
\newcommand{\NumBetaAucZero}{0.000}
\newcommand{\NumBetaGridMax}{0.99}
\newcommand{\NumMlpWideHidden}{64}
\newcommand{\NumMlpWideRelCum}{2.4\%}
\newcommand{\NumMlpWideCorrCum}{0.9999}
\newcommand{\NumMlpWideDiffShortfall}{2.5}
\newcommand{\NumMlpWideRwbcAuc}{0.491}
\newcommand{\NumMlpWideDwcFAuc}{0.036}
\newcommand{\NumFashionEnsemble}{32}
\newcommand{\NumFashionTrainSize}{8192}
\newcommand{\NumFashionHidden}{128}
\newcommand{\NumFashionSteps}{600}
\newcommand{\NumFashionBatch}{64}
\newcommand{\NumFashionLr}{0.05}
\newcommand{\NumFashionCumObs}{-1.3\times 10^{-2}}
\newcommand{\NumFashionCumPred}{-1.1\times 10^{-2}}
\newcommand{\NumFashionCumDiff}{4.6\times 10^{-2}}
\newcommand{\NumFashionRelCum}{4.0\%}
\newcommand{\NumFashionRelCumDiff}{115\%}
\newcommand{\NumFashionCorrCum}{0.996}
\newcommand{\NumFashionFinalLoss}{0.17}
\newcommand{\NumFashionSeedFullWins}{31}
\newcommand{\NumFashionSeedRmseRatioMedian}{0.11}
\newcommand{\NumFashionNoiseCum}{0.046}
\newcommand{\NumFashionGradCum}{-0.057}
\newcommand{\NumFashionObsEndT}{0.9}
\newcommand{\NumFashionNoiseEndT}{4.1}
\newcommand{\NumFashionPairedT}{13}
\newcommand{\NumFashionPairedSameSign}{32}
\newcommand{\NumFashionRwbcAuc}{1.48}
\newcommand{\NumFashionDwcFAuc}{0.061}
\newcommand{\NumFashionRwbcLossGap}{-2.5\times 10^{-7}}
\newcommand{\NumFashionDwcFLossGap}{-1.4\times 10^{-7}}
\newcommand{\NumFashionRwbcTestAccGap}{4.2\times 10^{-6}}
\newcommand{\NumFashionDwcFTestAccGap}{-4.2\times 10^{-5}}
\newcommand{\NumFashionControlEnsemble}{24}
\newcommand{\NumFashionRwbcWorseSeeds}{20}
\newcommand{\NumFashionDwcFBetterSeeds}{24}
\newcommand{\NumFashionDwcFBetterCI}{[0.86, 1.00]}
\newcommand{\NumFashionRwbcWorseCI}{[0.64, 0.93]}
\newcommand{\NumFashionSeedFullWinsCI}{[0.84, 0.99]}
\newcommand{\NumBridgeSeedFullWinsCI}{[0.89, 0.98]}
\newcommand{\NumShuffleEnsemble}{8}
\newcommand{\NumShuffleCumObs}{-2.4\times 10^{-2}}
\newcommand{\NumShuffleCumPred}{-2.5\times 10^{-2}}
\newcommand{\NumShuffleCumDiff}{3.2\times 10^{-2}}
\newcommand{\NumShuffleRelCum}{3.6\%}
\newcommand{\NumShuffleRelCumDiff}{95\%}
\newcommand{\NumShuffleCorrCum}{0.996}
\newcommand{\NumShuffleSeedFullWins}{8}
\newcommand{\NumShuffleSeedFullWinsCI}{[0.68, 1.00]}
\newcommand{\NumShuffleSeedRmseRatioMedian}{0.15}
\newcommand{\NumShuffleRelCumDiffFromReplacement}{-0.005}
\newcommand{\NumFashionClosureEnsemble}{16}
\newcommand{\NumFashionClosureMaxLag}{40}
\newcommand{\NumFashionClosureKicks}{30, 180, 360}
\newcommand{\NumFashionClosureEarlyKick}{30}
\newcommand{\NumFashionClosureMidKick}{180}
\newcommand{\NumFashionClosureLateKick}{360}
\newcommand{\NumFashionClosureMaxAbsZ}{3.03}
\newcommand{\NumFashionClosureMaxZPermP}{0.15}
\newcommand{\NumFashionClosureMaxZPermNinetyFive}{3.60}
\newcommand{\NumFashionClosureConservedZEarly}{13.6}
\newcommand{\NumFashionClosureConservedGapEarly}{0.05\%}
\newcommand{\NumFashionClosureConservedZMid}{2.42}
\newcommand{\NumFashionClosureConservedZLate}{5.0}
\newcommand{\NumFashionClosureCrnMedian}{2.6\times 10^{-11}}
\newcommand{\NumFashionClosureCrnResid}{1.3\times 10^{-4}}
\newcommand{\NumFashionClosureCrnClean}{41}
\newcommand{\NumFashionClosureCrnTotal}{48}
\newcommand{\NumDwuEnsemble}{48}
\newcommand{\NumDwuEffLrRedLow}{9.2\%}
\newcommand{\NumDwuLogRatioRedLow}{24.1\%}
\newcommand{\NumDwuLossIncLow}{1.2\%}
\newcommand{\NumDwuLossGapAbsLow}{4.5\times 10^{-5}}
\newcommand{\NumDwuLossBaseLow}{3.42\times 10^{-3}}
\newcommand{\NumDwuEffLrRedMid}{30.9\%}
\newcommand{\NumDwuLogRatioRedMid}{57.8\%}
\newcommand{\NumDwuLossIncMid}{4.1\%}
\newcommand{\NumDwuLossGapAbsMid}{3.9\times 10^{-4}}
\newcommand{\NumDwuLossBaseMid}{9.38\times 10^{-3}}
\newcommand{\NumDwuEffLrRedHigh}{48.7\%}
\newcommand{\NumDwuLogRatioRedHigh}{78.9\%}
\newcommand{\NumDwuLossIncHigh}{10.0\%}
\newcommand{\NumDwuLossGapAbsHigh}{2.1\times 10^{-3}}
\newcommand{\NumDwuLossBaseHigh}{2.02\times 10^{-2}}
\newcommand{\NumDwuFracLowerHigh}{0.98}
\newcommand{\NumDwuMaxP}{1.8\times 10^{-10}}
\newcommand{\NumDwuAlphaLowEffLr}{0.717}
\newcommand{\NumDwuAlphaLowLogRatio}{0.595}
\newcommand{\NumDwuAlphaLowLossIncPct}{4.8\%}
\newcommand{\NumDwuAlphaPrimaryEffLr}{0.513}
\newcommand{\NumDwuAlphaPrimaryLogRatio}{0.211}
\newcommand{\NumDwuAlphaPrimaryLossIncPct}{10.2\%}
\newcommand{\NumDwuAlphaHighEffLr}{0.854}
\newcommand{\NumDwuAlphaHighLogRatio}{0.802}
\newcommand{\NumDwuAlphaHighLossIncPct}{22.7\%}
\newcommand{\NumDwuExactMapMaxDiff}{2.7\times 10^{-7}}
\newcommand{\NumDwuExactMapDiverged}{0}
\newcommand{\NumDwuExactMapRuns}{144}
\newcommand{\NumCifarTestAcc}{26.4\%}
\newcommand{\NumCifarTrainLoss}{0.421}
\newcommand{\NumCifarTestLoss}{0.422}
\newcommand{\NumCifarBaselineSeeds}{12}
\newcommand{\NumRegimeInitConfigs}{11}
\newcommand{\NumRegimeInitCorrect}{3}
\newcommand{\NumRegimeInitCorrectCI}{[0.10, 0.57]}
\newcommand{\NumRegimeInitEnsemble}{8}
\newcommand{\NumBsMin}{16}
\newcommand{\NumBsMax}{256}
\newcommand{\NumBsCount}{5}
\newcommand{\NumBsEnsemble}{32}
\newcommand{\NumBsNoiseMin}{1.0\times 10^{-2}}
\newcommand{\NumBsNoiseMax}{2.7\times 10^{-1}}
\newcommand{\NumBsNoiseSpan}{27}
\newcommand{\NumBsGradSpan}{6.1}
\newcommand{\NumBsSlope}{-1.18}
\newcommand{\NumBsWinsMin}{31}
\newcommand{\NumBsWinsMax}{32}
\newcommand{\NumBsCrossS}{46}
\newcommand{\NumBsPredSmall}{1.0\times 10^{-1}}
\newcommand{\NumBsPredLarge}{-1.7\times 10^{-2}}
\newcommand{\NumBsShippedS}{64}
\newcommand{\NumExactBeta}{4}
\newcommand{\NumExactOneStepSeeds}{16}
\newcommand{\NumExactProbes}{1\times 10^{6}}
\newcommand{\NumExactEtaMin}{0.1}
\newcommand{\NumExactEtaMax}{0.8}
\newcommand{\NumExactZSecondMax}{50}
\newcommand{\NumExactEtaResolved}{0.2}
\newcommand{\NumExactZExactMaxAbs}{0.83}
\newcommand{\NumExactGapRatioMin}{0.97}
\newcommand{\NumExactGapRatioMax}{1.23}
\newcommand{\NumExactTrajSeeds}{32}
\newcommand{\NumExactTrajEta}{0.05}
\newcommand{\NumExactTrajNoiseShort}{46\%}
\newcommand{\NumExactTrajSecGapRel}{7\times 10^{-5}}
\newcommand{\NumExactIdentResidMax}{3.5\times 10^{-8}}
\newcommand{\NumGenericityConfigs}{11}
\newcommand{\NumGenericityEnsemble}{8}
\newcommand{\NumGenericityKappaBase}{0.14}
\newcommand{\NumGenericityKappaHiEta}{0.15}
\newcommand{\NumFashionRwbcOracleAuc}{1.56}
\newcommand{\NumFashionRwbcNoEmaAuc}{1.57}
\newcommand{\NumFashionRwbcAblWorse}{10}
\newcommand{\NumFashionRwbcAblEnsemble}{12}
\newcommand{\NumClosureConservedPermP}{<10^{-4}}
\newcommand{\NumMlpClosureConservedPermP}{<10^{-4}}
\newcommand{\NumFashionClosureConservedPermP}{<10^{-4}}
\newcommand{\NumFashionObsEndSem}{1.5\times 10^{-2}}
\newcommand{\NumFashionMinDetect}{2.9\times 10^{-2}}
\newcommand{\NumFashionPredEndSem}{1.4\times 10^{-2}}
\newcommand{\NumCifarEnsemble}{8}
\newcommand{\NumCifarTrainSize}{4096}
\newcommand{\NumCifarSteps}{600}
\newcommand{\NumCifarBatch}{64}
\newcommand{\NumCifarLr}{0.1}
\newcommand{\NumCifarChanOne}{16}
\newcommand{\NumCifarChanTwo}{32}
\newcommand{\NumCifarIdentityResid}{2.1\times 10^{-11}}
\newcommand{\NumCifarCOneRelCum}{0.5\%}
\newcommand{\NumCifarCOneRelCumDiff}{24\%}
\newcommand{\NumCifarCOneCorr}{1.000}
\newcommand{\NumCifarCOneWins}{8}
\newcommand{\NumCifarCOneRmseRatio}{0.09}
\newcommand{\NumCifarCOneObsEndT}{12.3}
\newcommand{\NumCifarCTwoRelCum}{0.6\%}
\newcommand{\NumCifarCTwoRelCumDiff}{26\%}
\newcommand{\NumCifarCTwoCorr}{1.000}
\newcommand{\NumCifarCTwoWins}{8}
\newcommand{\NumCifarCTwoRmseRatio}{0.10}
\newcommand{\NumCifarCOneWinsCI}{[0.68, 1.00]}
\newcommand{\NumCifarControlEnsemble}{12}
\newcommand{\NumCifarRwbcAuc}{0.29}
\newcommand{\NumCifarDwcFAuc}{0.026}
\newcommand{\NumCifarRwbcLossGap}{-1.0\times 10^{-7}}
\newcommand{\NumCifarDwcFLossGap}{8.7\times 10^{-8}}
\newcommand{\NumCifarDwcFTestAccGap}{5.8\times 10^{-5}}
\newcommand{\NumCifarRwbcBetterSeeds}{12}
\newcommand{\NumCifarDwcFBetterSeeds}{12}
\newcommand{\NumCifarDwcFBetterCI}{[0.76, 1.00]}
\newcommand{\NumSrcEnsemble}{48}
\newcommand{\NumSrcProbes}{40}
\newcommand{\NumSrcKick}{20}
\newcommand{\NumSrcTaus}{40; 60}
\newcommand{\NumSrcContactTauForty}{-2.570}
\newcommand{\NumSrcAccZTauForty}{0.07}
\newcommand{\NumSrcConservedZTauForty}{3.16}
\newcommand{\NumSrcGapTauForty}{0.0168}
\newcommand{\NumSrcContactTauSixty}{-2.588}
\newcommand{\NumSrcAccZTauSixty}{1.07}
\newcommand{\NumSrcConservedZTauSixty}{7.56}
\newcommand{\NumSrcGapTauSixty}{0.0182}
\newcommand{\NumSrcCrnResid}{2.1\times 10^{-13}}
\newcommand{\NumSrcClosureZ}{2.04}
\newcommand{\NumSrcConservedZ}{7.56}
\newcommand{\NumSrcMaxRelGap}{0.70\%}
\newcommand{\NumSrcReconResid}{2.8\times 10^{-15}}

\title{The One-Step Symmetry Defect of Stochastic Gradient Descent:\\Where Noise-Only Diffusion Misleads}
\author{Kangqiao Liu}
\affiliations{School of Science, Key Laboratory of High Performance Scientific Computation,\\
Xihua University, Chengdu 610039, China\\
kqliu@xhu.edu.cn}

\begin{document}
\maketitle
\begin{abstract}
Continuous-time and diffusion approximations underpin current accounts of how stochastic gradient descent (SGD) interacts with continuous parameter symmetries and motivate training-time interventions. We derive an exact per-mini-batch description in terms of the one-step symmetry defect, which measures the failure of the SGD update map to commute with the symmetry flow. Its leading expansion unifies the noise-balance and squared-gradient terms. For the rescaling channels considered here, each sample gradient is orthogonal to the symmetry direction. The exact normalized drift agrees with the second-order continuum prediction through $O(\eta^2)$, and a one-step test resolves the $O(\eta^3)$ discreteness correction. Near a symmetry-channel balance point on Fashion-MNIST, the two terms nearly cancel. The noise-only prediction then gives a statistically resolved drift. The observed net drift remains consistent with zero, while the paired per-seed gap between the two is resolved. The associated noise-only controller amplifies orbit wandering. Feedback on the observed normalized drift suppresses it, and a full-dataset noise-only oracle reproduces the amplification. The exact finite-step prediction and drift-feedback controller transfer to a CIFAR-10 convolutional network. The same defect yields a proved multi-time Markov hierarchy, with lagged responses predicted within error and the unbroken-symmetry reference rejected at up to $16$ standard errors. It also yields a formal diffusion-level broken Ward--Takahashi identity whose response current is measured by perturbing the update. The experiments use small networks under plain SGD and show that finite-step symmetry breaking controls drift prediction and intervention near balance.
\end{abstract}

\section{Introduction}

Continuous parameter symmetries are now understood as dynamical constraints in learning \citep{zhao2025symmetry}. Under gradient flow they generate conservation laws whose complete structure has been characterized \citep{marcotte2023conservation,marcotte2024momentum}. A finite SGD step can break these conservation laws. How does symmetry breaking at each update affect the response measured several steps after a perturbation?

For rescaling symmetry, the exact scalar recurrence and its modified-flow limit are known \citep[App.~I, Eq.~41]{kunin2021neural}. A Lagrangian formulation describes the same symmetry breaking \citep{tanaka2021noether}. Related scale symmetries motivate path-normalized and quotient-space optimization \citep{neyshabur2015path,meng2019gsgd} and layer-alignment effects in deep linear models \citep{ji2018align}. For SGD the same symmetries select drift along flat directions, organize noise-balance phenomena in rescaling-symmetric models, and shape representation formation; they can also be modified to control expressivity or optimization \citep{ziyin2024symmetry,ziyin2024psne,liu2025noise,ziyin2025hierarchy,ziyin2025repr,ziyin2025remove}, and the orbit itself can be traversed to reach better optima by teleportation \citep{zhao2024improving}. In parallel, \citet{miyagawa2026shockwave} studies symmetry-reduced SGD on a quotient manifold, while \citet{ziyin2025thermodynamics} use the expected squared mini-batch gradient in their effective loss. This second moment contains both the squared mean-gradient and covariance contributions to single-time drift.

A second line of work treats SGD at the trajectory level. Heavy-tailed gradient noise motivates L\'evy dynamics \citep{simsekli2019heavytail}. Exact discrete fluctuation-dissipation relations (FDTs) describe finite-rate stationarity \citep{yaida2019fdt}. Modified-loss, phase-space, and anomalous-diffusion analyses characterize late-time dynamics \citep{liu2021noise,kunin2021limiting}. Second-order stochastic modified equations (SMEs) and implicit gradient regularization add the squared-gradient term $-\tfrac{\eta}{4}\nabla\|\nabla L\|^2$ to the continuum flow \citep{li2019sme,barrett2021implicit,smith2021origin}, and higher-order stochastic modified flows extend this expansion \citep{gess2024smf}. Finite-step SGD can also converge to local maxima on adversarial landscapes \citep{ziyin2022localmaxima}. Testable conditions delimit the weak validity of the It\^o stochastic differential equation (SDE) approximation \citep{li2021validity}.

Path-integral methods provide a complementary trajectory description. Martin--Siggia--Rose--Janssen--de Dominicis (\msr{}) path integrals \citep{martin1973statistical,janssen1976lagrange,dominicis1976techniques} underlie dynamical mean-field descriptions of SGD \citep{mignacco2020dmft,bordelon2022dmft,helias2020statistical}. Symmetry transformations of Langevin generating functionals yield Ward--Takahashi identities (\wti{}s) \citep{aron2010symmetries,aron2018keldysh,ward1950identity,takahashi1957generalized}, with the response and FDT framework as a Markov-process counterpart \citep{dembo2010markovian,baez2013noether}.

In a bias-free two-layer ReLU network, doubling the first-layer weights while halving the second preserves every prediction, yet rescales the effective learning rates of the next SGD step by factors of $1/4$ and $4$ in the original coordinates. The one-step symmetry defect captures this noncommutation for an infinitesimal rescaling (Table~\ref{tab:main-nearest-work}), and iterating the one-step identity gives the multi-step orbit response as conserved transport plus accumulated defect insertions (Eq.~\eqref{eq:main-response-closure}).

We obtain four results.
\begin{itemize}
\item An exact per-step, per-mini-batch drift law that unifies the noise-balance and squared-gradient contributions---the latter the symmetry-channel form of the implicit-regularization/modified-flow correction \citep{barrett2021implicit,kunin2021neural}---in one object usable as a per-batch diagnostic. Being exact, it delimits the continuum description. On per-sample-orthogonal channels with quadratic Noether potential that second-order level is provably exact, not approximate, and a one-step quartic test resolves the $O(\eta^3)$ error it incurs outside that class.
\item A real-data case on Fashion-MNIST where the two contributions nearly cancel and the noise-only diffusion level predicts a resolved drift. Batch size traverses the balance point, the predicted net drift changing sign near $S\approx\NumBsCrossS$. The noise-only controller amplifies orbit wandering there to $\NumFashionRwbcAuc$ times SGD. Feedback on the observed normalized drift suppresses it to $\NumFashionDwcFAuc$ at $O(10^{-5})$ loss change. Both transfer to CIFAR-10.
\item A proved Markov-operator commutator hierarchy carrying the same defect onto ordinary observables (extending \citet{baez2013noether} to the broken case), with a direct multi-time test in which the lagged Noether-potential response is predicted within statistical error, while the unbroken-symmetry reference is rejected at up to $\NumClosureConservedZMax$ standard errors.
\item Formal finite-step Ward representations on batch-augmented and response-only path spaces, together with a diffusion-level response current measured by perturbing the update (Supplementary Section~\ref{suppsec:ward-hierarchies}).
\end{itemize}

\begin{table}[t]
\centering
\small
\setlength{\tabcolsep}{4pt}
\begin{tabular}{p{2.35cm}p{2.05cm}p{1.15cm}p{1.15cm}}
\toprule
Approach & Regime & Time & Orbit \\
\midrule
Modified flow \citep{kunin2021neural} & continuum, leading-$\eta$ & single-time & drift \\
SME / implicit reg. \citep{li2019sme,barrett2021implicit} & continuum, $O(\eta^2)$ & single-time & drift \\
Stationary FDT \citep{yaida2019fdt} & discrete, stationary & corr. & balance \\
Noise equilibrium \citep{ziyin2024psne} & SDE, equilibrium & single-time & score \\
Teleportation \citep{zhao2024improving} & orbit optima & endpoint & traverse \\
This work & discrete, per-step/batch & transient & feedback \\
\bottomrule
\end{tabular}
\caption{Time distinguishes single-time drift, stationary time correlations and transient response. Orbit identifies the use of symmetry for drift prediction, equilibrium balance, optimization along an orbit or feedback.}
\label{tab:main-nearest-work}
\end{table}

\section{Setup and central finite-step object}
\label{sec:main-setup}

\subsection{Symmetry, diffusion, and the SGD chain}

Let $U\subset \R^d$ be an open parameter domain, let $\ell:U\times Z\to \R$ be the per-sample loss, and write the risk $L(\theta)=\E_z\big[\ell(\theta,z)\big]$ and gradient-noise covariance
\begin{equation}
\Sigma(\theta)=\E_z\big[\nabla \ell(\theta,z)\nabla \ell(\theta,z)^\top\big]-\nabla L(\theta)\nabla L(\theta)^\top.
\label{eq:main-risk-and-covariance}
\end{equation}
We follow \citet{ziyin2024psne,liu2025noise} and use the SGD-induced diffusion
\begin{equation}
\dd \theta_t=-\nabla L(\theta_t)\,\dd t+\sqrt{2\sigma^2}\,\Sigma(\theta_t)^{1/2}\,\dd W_t,
\ 
\sigma^2=\frac{\eta}{2S},
\label{eq:main-diffusion}
\end{equation}
where $\eta$ is the learning rate and $S$ the batch size, following diffusion-level analyses \citep{mandt2017sgd,chaudhari2018sgd,kunin2021limiting}. This diffusion supplies one representation layer \citep{yaida2019fdt,liu2021noise,li2021validity,simsekli2019heavytail}; the exact finite-step results are derived directly from the update map. For mini-batch SGD we write $F_B(\theta)=\theta-\eta g(\theta,B)$ and $\theta_{k+1}=F_{B_k}(\theta_k)$, with $B_0,B_1,\dots$ i.i.d.\ mini-batches.

\begin{defn}[Per-sample parameter symmetry and Noether potential]
\label{def:main-symmetry}
Let $\{\Phi_\rho\}_{\rho\in\R}$ be a local one-parameter group of $C^2$ diffeomorphisms on $U$ ($\Phi_0=\mathrm{id}$, $\Phi_{\rho+\sigma}=\Phi_\rho\circ\Phi_\sigma$) with infinitesimal generator $X(\theta)=\frac{\dd}{\dd\rho}\Phi_\rho(\theta)\big|_{\rho=0}$. We call $X$ a continuous parameter symmetry of the per-sample loss if $\ell(\Phi_\rho(\theta),z)=\ell(\theta,z)$ for every $z$ and every sufficiently small $\rho$. Thus $X(\theta)\cdot\nabla_\theta\ell(\theta,z)=0$ for each sample $z$ wherever the gradient exists. A $C^2$ function $C:U\to \R$ is a Noether potential if $\nabla C(\theta)=X(\theta)$.
\end{defn}

For $f(x)=V\,\mathrm{ReLU}(Wx)$, the per-sample rescaling symmetry \citep{ziyin2024psne,liu2025noise} has Noether potential $C=(\|W\|_F^2-\|V\|_F^2)/2$. For a batch of $S$ independent samples,
\[
 \frac{\E[\Delta C\mid W,V]}{\eta}
 =\frac{\eta}{2}\left(q_W-q_V+\frac{v_W-v_V}{S}\right),
\]
where $q_P=\|\nabla_P L\|_F^2$ and $v_P=\tr\Cov_z(\nabla_P\ell_z)$ for $P\in\{W,V\}$. When the two contributions nearly cancel, omitting the term of larger magnitude reverses the sign of the predicted drift (see Supplementary Section~\ref{suppsec:technical-preliminaries} for generator identities and the cotangent lift).

\subsection{The one-step defect and its operator}

The finite-step object that connects the whole paper is the one-step symmetry defect
\begin{equation}
D_X^{\eta}(\theta,B):=X\big(F_B(\theta)\big)-DF_B(\theta)X(\theta).
\label{eq:main-one-step-defect}
\end{equation}
If $X\in C^2$ and each batch gradient field $g_B$ is $C^1$, then
\begin{equation}
D_X^{\eta}(\theta,B)=\eta\,[X,g_B](\theta)+O(\eta^2),
\label{eq:main-small-step-defect}
\end{equation}
with the bracket convention $[X,v]=\nabla v\,X-\nabla X\,v$ and an explicit second-order remainder bound (Supplementary Lemma~\ref{prop:sec4-discrete-small-step}). Under the field dictionary between discrete and continuum representations, the batch average of \eqref{eq:main-small-step-defect} reproduces the drift part of the diffusion breaking density; Supplementary Section~\ref{suppsec:ward-hierarchies} discusses the noise and Jacobian terms.

For ordinary observables we introduce the one-step Markov operator
\begin{equation}
(T_\eta H)(\theta)=\E_B\,H(F_B(\theta)),
\qquad
\cL_XH=X\cdot \nabla H,
\label{eq:main-markov-operator}
\end{equation}
and the observable defect operator
\begin{equation}
\Delta_X^{\eta}H:=\cL_XT_\eta H-T_\eta \cL_XH.
\label{eq:main-observable-defect-operator}
\end{equation}
For the scale coordinate, $(T_\eta-I)C$ is the expected step increment. An initial orbit perturbation produces response $\cL_X T_\eta C$, of which $\Delta_X^\eta C$ is the symmetry-breaking part.

\section{Main results}
\label{sec:main-results}

\subsection{Ordinary-observable hierarchy}

\begin{thm}[Exact ordinary-observable defect and hierarchy]
\label{prop:main-markov-hierarchy}
Let $H\in C^1(U)$ and $g_B\in C^1$ for every batch. For each iterate $h=T_\eta^j H$ used below, assume $h\in C^1$ and a batch-integrable bound on $\|\nabla(h\circ F_B)\|$ locally uniform in the state. Then
\begin{equation}
(\Delta_X^{\eta}H)(\theta)=-\E_B\Big[D_X^{\eta}(\theta,B)\cdot \nabla H\big(F_B(\theta)\big)\Big].
\label{eq:main-markov-defect}
\end{equation}
Consequently, for every integer $m\ge 1$,
\begin{equation}
[\cL_X,T_\eta^m]H=\sum_{r=0}^{m-1}T_\eta^r\,\Delta_X^{\eta}\,T_\eta^{m-1-r}H.
\label{eq:main-markov-hierarchy}
\end{equation}
If $C$ is a Noether potential for $X$, then
\begin{equation}
(\cL_XT_\eta C)(\theta)-(T_\eta\|X\|^2)(\theta)=\Delta_X^{\eta}C(\theta)
\label{eq:main-markov-noether}
\end{equation}
and hence the exact multi-step hierarchy closes on ordinary observables through the same finite-step defect.
\end{thm}

The chain-rule identity underlying Eq.~\eqref{eq:main-markov-defect} holds for each fixed batch before averaging. The hierarchy extends the commutator characterization of Markov-process conservation laws \citep{baez2013noether} to the broken case and projects the path-space hierarchy onto ordinary observables. The diffusion projection retains its drift component through covariance and response variation. For a Noether potential, \eqref{eq:main-markov-hierarchy} predicts the lagged response of $C$ to an orbit kick as conserved transport plus accumulated defect insertions. The prediction is multi-time, relating an earlier orbit kick to the potential measured at a later step. Section~\ref{sec:main-numerics} estimates the response and insertions on disjoint batch streams. Under common randomness, the two estimator constructions agree per realization. Under disjoint randomness, the closure residual, the small-step scaling with its remainder bound, and the defect-free response residual carry independent sampling errors (full proofs in Supplementary Section~\ref{suppsec:ward-hierarchies}).

\subsection{Exact finite-step Ward representations}

The discrete theory has two exact representation-level forms, each sharing the formal status of the discrete Fourier representation. Supplementary Formal Statement~\ref{prop:sec4-discrete-master} lives on batch-augmented path space. A localized interior variation generates an exact identity in which the half-step currents $Q^{\eta}_{X,k+\frac12}=i\hat\theta_k^\top X(\theta_{k+1})$ are balanced step by step by a breaking density containing the one-step defect \eqref{eq:main-one-step-defect} on the constraint surface.

Supplementary Formal Statement~\ref{prop:sec4-discrete-averaged-representation} integrates out the mini-batches and rewrites the identity on response-only $(\theta,\hat\theta)$ path space. Its breaking density is built from $\Psi_\eta(\theta,\hat\theta)=\log \E_B\exp(i\eta\hat\theta^\top g(\theta,B))$, which collects all mini-batch-gradient cumulants.

The on-map substitution of the defect is exact for the affine generators used below. General generators contribute a divergence contact term (Supplementary Section~\ref{suppsec:ward-hierarchies}). The ordinary-observable hierarchy of Theorem~\ref{prop:main-markov-hierarchy} carries $D_X^{\eta}$ exactly.

\subsection{Diffusion-level broken Ward identity}

Write $\hat\theta$ for the \msr{} response field and $\cJ,\cK$ for sources coupled to $\theta,\hat\theta$. Let $\cQ_X(t)=\hat\theta_t^\top X(\theta_t)$ be the Ward current, let $\mathfrak s_X^{\cJ,\cK}(t)=\cJ_t\cdot X(\theta_t)-\cK_t\cdot \nabla X(\theta_t)^\top \hat\theta_t$ be the source insertion, and let
\begin{equation}
\mathfrak b_X^{\mathrm{diff}}(t)= -\hat\theta_t^\top[X,\nabla L](\theta_t)+\sigma^2\hat\theta_t^\top(\cL_X\Sigma)(\theta_t)\hat\theta_t-\mathfrak b_X^{\mathrm{Jac}}(t).
\label{eq:main-diff-breaking-density}
\end{equation}
Here $\cL_X\Sigma$ is the Lie derivative of the covariance field along $X$, and the convention-dependent Jacobian contribution $\mathfrak b_X^{\mathrm{Jac}}$ vanishes in the It\^o convention used throughout. The formal path-space derivation is given in Supplementary Section~\ref{suppsec:ward-hierarchies}.

\begin{fstatement}[Diffusion-level broken Ward identity]
\label{prop:main-diffusion-ward}
For every compactly supported localized variation $\varepsilon\in C_c^1((0,T))$ and every trajectory observable $\cO[\theta,\hat\theta]$ for which the source-dependent expectations exist,
\begin{equation}
0=\big\langle \delta_{\varepsilon,X}\cO\big\rangle_{\cJ,\cK}
-\big\langle \cO\!\int_0^T\!\! \dd t\,\big[\dot\varepsilon\,\cQ_X-\varepsilon\,\big(\mathfrak b_X^{\mathrm{diff}}+\mathfrak s_X^{\cJ,\cK}\big)\big]\big\rangle_{\cJ,\cK}.
\label{eq:main-diffusion-ward}
\end{equation}
At zero sources this yields the response-field balance law
\begin{equation}
\frac{\dd}{\dd t}\langle \cQ_X(t)\rangle=-\langle \mathfrak b_X^{\mathrm{diff}}(t)\rangle
\label{eq:main-current-balance}
\end{equation}
in the sense of distributions.
\end{fstatement}

In the It\^o convention adopted throughout, equal-time response contractions vanish, and both sides of \eqref{eq:main-current-balance} vanish for $\cO\equiv 1$. Observable content enters through inserted identities, including \eqref{eq:main-mixed-noether-identity} below. Under exponential symmetry $X(\theta)=A\theta$ with $A^\top=A$, Supplementary Propositions~\ref{prop:sec4-covariance-transform}--\ref{prop:sec4-rescaling-breaking} reduce the breaking density to an explicit SGD form. For antisymmetric linear generators the breaking density vanishes (Supplementary Proposition~\ref{prop:sec4-orthogonal-exact}).

\subsection{Separation of Ward and Noether levels}

The zero-source Ward projection gives the balance law \eqref{eq:main-current-balance}; inserting the Noether potential $C$ yields the mixed insertion identity
\begin{equation}
\tfrac{\dd}{\dd t}\langle \cQ_X(t)C(\theta_\tau)\rangle
=-\langle \mathfrak b_X^{\mathrm{diff}}(t)C(\theta_\tau)\rangle\!-\!\delta(t\!-\!\tau)\langle \|X(\theta_\tau)\|^2\rangle,
\label{eq:main-mixed-noether-identity}
\end{equation}
proved in Supplementary Proposition~\ref{prop:sec4-noether-potential-insertion}. Ordinary observables obey the exact commutator-defect hierarchy \eqref{eq:main-markov-hierarchy}--\eqref{eq:main-markov-noether}. Together the three statements, living at different levels, show that Ward and Noether remain distinct in discrete SGD.

Table~\ref{tab:main-status} summarizes the mathematical status of each layer.

\begin{table*}[t]
\centering
\footnotesize
\setlength{\tabcolsep}{5pt}
\begin{tabular}{p{4.1cm}p{3.6cm}p{4.6cm}p{3.4cm}}
\toprule
Result & Main assumption & Numerical test & Status \\
\midrule
Ordinary-observable Markov hierarchy, Eq.~\eqref{eq:main-markov-hierarchy} & Dominated differentiation, automatic for finite data & Two-estimator closure, Fig.~\ref{fig:sec5-observable-defect}; multi-step response closure & Proved \\
Finite-step defect expansion, Eq.~\eqref{eq:main-small-step-defect} & $X\in C^2$, $g_B\in C^1$ & Step-size scan; remainder and Taylor bound, nonlinear generator (Suppl.) & Second-order Taylor with remainder bound \\
Finite-step Ward representations, Suppl.~Formal Statements~\ref{prop:sec4-discrete-master} and~\ref{prop:sec4-discrete-averaged-representation} & Oscillatory reading of the discrete Fourier form & Structural & Formal, exact at representation level \\
Diffusion broken Ward identity, Eq.~\eqref{eq:main-diffusion-ward} & SDE approximation, formal measure variation & Response-current measurement (Suppl.\ Section~\ref{suppsubsec:source-response-current}) & Formal (\msr{} path space) \\
\bottomrule
\end{tabular}
\caption{Rigor levels of the symmetry-defect results, with the main assumption and the numerical test probing each layer.}
\label{tab:main-status}
\end{table*}

\section{Numerical tests}
\label{sec:main-numerics}

We begin with a diagonal two-block model under rescaling $X(a,b)=(a,-b)$. For its quadratic potential, the second-order prediction gives the exact normalized conditional drift $\E[\Delta C_k\mid\theta_k]/\eta$ by adding the squared-gradient term to the noise trace $\sigma^2\tr(\Sigma A)$. A quartic potential on the same model isolates the first correction beyond second order (Supplementary Proposition~\ref{prop:sec4-even-order}). We then test orbit responses before moving via ReLU networks to control on Fashion-MNIST and CIFAR-10 (protocols and confirmatory summaries in Supplementary Section~\ref{suppsec:numerical-details} and Table~\ref{tab:sm-confirmatory}).

\subsection{Integrated finite-step bridge}

The first experiment compares the observed normalized drift $\Delta C_k/\eta$ with the noise-only and exact finite-step predictions. The noise-only term is the score used by the regularized Ward-balance controller (rWBC) in Section~\ref{sec:main-control}. The exact finite-step prediction adds the squared-gradient contribution and equals $\E[\Delta C_k\mid\theta_k]/\eta$ on this benchmark. Supplementary Proposition~\ref{prop:sec4-even-order} shows that it agrees with the second-order continuum prediction through $O(\eta^2)$. Their difference at this order is the squared-gradient contribution, and the exactness test below resolves the higher-order discreteness correction.

\begin{figure*}[t]
\centering
\includegraphics[width=\textwidth]{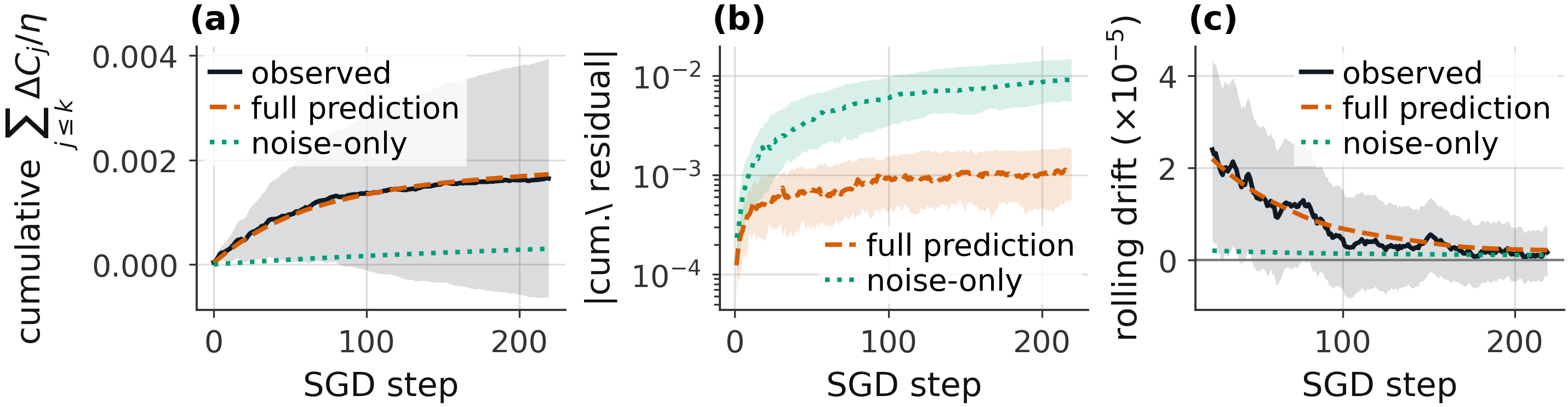}
\caption{The exact finite-step prediction $\E[\Delta C_k\mid\theta_k]/\eta$ tracks the cumulative symmetry drift pathwise and has lower error than the noise-only prediction in $\NumBridgeSeedFullWins$ of $\NumBridgeSeedTotal$ seeds on the diagonal two-block model. Panel (a) shows ensemble means with standard-error bands, whose width reflects seed-to-seed drift variation. Panel (b) shows the per-seed median and interquartile range of the absolute cumulative tracking error. Panel (c) shows $25$-step rolling means.}
\label{fig:sec5-discrete-bridge}
\end{figure*}

Figure~\ref{fig:sec5-discrete-bridge} gives the paired pathwise comparison over $\NumBridgeEnsemble$ seeds. Both predictions are evaluated along each seed's trajectory, whose net drift varies across seeds. The exact finite-step prediction has lower error in $\NumBridgeSeedFullWins$ of $\NumBridgeSeedTotal$ seeds (CI $\NumBridgeSeedFullWinsCI$), with a median root-mean-square-error ratio of $\NumBridgeSeedRmseRatioMedian$. Its paired end-of-training residual is consistent with zero ($t=\NumBridgeEndResidT$). The noise-only shortfall has median $\NumBridgeSeedShortfallMedian$ and changes sign across seeds. Its median absolute cumulative error is $\NumBridgeMedErrRatioMid$ times that of the exact finite-step prediction at the median step (Fig.~\ref{fig:sec5-discrete-bridge}b). The ensemble-mean cumulative drift ends at $\NumBridgeCumObs$, compared with $\NumBridgeCumPred$ from the exact finite-step prediction and $\NumBridgeCumDiff$ from the noise-only prediction. The corresponding relative deviations are $\NumBridgeRelCum$ for the cumulative exact prediction and $\NumBridgeRelRaw$ at raw-step resolution, where mini-batch sampling noise dominates.

\subsection{Beyond the second-order continuum level}
\label{subsec:main-exactness}

To test higher orders on the same diagonal model, choose $X_\beta=\nabla C_\beta$ for the quartic Noether potential $C_\beta=\sum_i\big[\tfrac12(a_i^2-b_i^2)+\tfrac{\beta}{8}(a_i^2-b_i^2)^2\big]$. For this potential at a fixed state and mini-batch, $\Delta C$ depends on the learning rate through $\eta^2$. The normalized drift $\Delta C/\eta$ therefore contains only odd powers of $\eta$. The exact finite-step prediction agrees with the second-order continuum prediction through $O(\eta^2)$. For this quartic potential, the first discreteness correction is $(\eta^3\beta/8)\sum_i\E_B[\kappa_i^2]$, where $\kappa_i=\bar g_{a,i}^2-\bar g_{b,i}^2$, and enters at $O(\eta^3)$ (Supplementary Proposition~\ref{prop:sec4-even-order}). The factor $\beta$ makes it vanish identically for the quadratic Noether potentials of every real-data channel below, where the exact and second-order predictions coincide; separating them requires this quartic channel.

A frozen-state conditional-mean experiment over one update isolates this correction. Over $\NumExactOneStepSeeds$ seeds and $\NumExactProbes$ probe batches per state, the second-order residual becomes resolved from $\eta=\NumExactEtaResolved$ onward and reaches combined $|z|=\NumExactZSecondMax$ at $\eta=\NumExactEtaMax$. The exact finite-step residual stays within $|z|\le\NumExactZExactMaxAbs$ throughout. The measured gap follows the predicted $\eta^3$ coefficient, with measured-to-predicted ratios $\NumExactGapRatioMin$--$\NumExactGapRatioMax$ where resolved (Supplementary Section~\ref{suppsubsec:exactness}).

At the training step size the second-order and exact predictions agree to relative deviation $\NumExactTrajSecGapRel$. The noise-only cumulative prediction is $\NumExactTrajNoiseShort$ short of the observed drift (Supplementary Fig.~\ref{fig:sm-exactness}).

The frozen-state and trajectory experiments therefore probe different scales of the same expansion. The former resolves the $O(\eta^3)$ coefficient by varying $\eta$ at a fixed state, and the latter shows that the squared-gradient contribution already controls the practically relevant gap at the training step size.

An offset experiment measures restoring toward the balance locus $C=0$, where nonzero offsets contract by $\NumRestoreContractMin$--$\NumRestoreContractMax$, resolved per seed at $t$ between $\NumRestoreTMin$ and $\NumRestoreTMax$ (Supplementary Section~\ref{suppsec:numerical-details}).

\subsection{Multi-step response closure}

We next measure the multi-time response in Theorem~\ref{prop:main-markov-hierarchy}. Applied to the Noether potential and evaluated at a kick state $\theta_{k_0}$, the $m$-step identity \eqref{eq:main-markov-hierarchy} predicts the lag-$m$ kick response,
\begin{equation}
\cL_XT_\eta^{m}C
=T_\eta^{m}\|X\|^2
+\sum_{r=0}^{m-1}T_\eta^{r}\,\Delta_X^{\eta}\,T_\eta^{m-1-r}C.
\label{eq:main-response-closure}
\end{equation}
The left side is a Richardson-extrapolated orbit-kick response evaluated on fresh probe-batch streams. The right side is reconstructed on disjoint streams from conserved transport and defect insertions propagated by an adjoint Jacobian pass. Removing the insertions gives the unbroken-symmetry reference: the null that $C$ is transported unbroken. Rejecting it establishes that the correction is measurable, and the closure residual then tests its predicted form (Supplementary Section~\ref{suppsec:numerical-details}).

Over $\NumClosureEnsemble$ seeds, kick steps $k_0\in\{20,60,120\}$, and lags up to $\NumClosureMaxLag$, the closure residual over positive lags stays within $|z|\le\NumClosureMaxAbsZ$. At $k_0=\NumClosureLateKick$, the unbroken reference reaches $|z|=\NumClosureConservedZMax$ with sign-flip permutation $p\NumClosureConservedPermP$, and the defect insertions carry $\NumClosureConservedRelGapMax$ of the measured response (Supplementary Fig.~\ref{fig:sm-response-closure}). At $k_0=20$, the insertions are negligible and the conserved gap stays within one standard error, consistent with early-time conserved transport. Under common random numbers, the identity telescopes per realization and the estimators agree to $\NumClosureCrnResid$.

The lag dependence separates conserved transport from accumulated symmetry breaking. Early kicks remain dominated by the transported Noether response. Later kicks acquire a resolved contribution from repeated defect insertions. This provides the multi-time consequence of the local commutator identity in Theorem~\ref{prop:main-markov-hierarchy}.

On the nonlinear ReLU network, the positive-lag residual stays within $|z|\le\NumMlpClosureMaxAbsZ$ with sign-flip permutation $p=\NumMlpClosureMaxZPermP$. The unbroken reference reaches $|z|=\NumMlpClosureConservedZEarly$ with $p\NumMlpClosureConservedPermP$ at the early kick, where symmetry breaking accumulates during convergence (Supplementary Section~\ref{suppsec:nonlinear-validation}).

\subsection{Defect and step-size scaling}

The one-step response tests the local identity in Theorem~\ref{prop:main-markov-hierarchy}. With $H=C$, \eqref{eq:main-markov-noether} gives
\begin{equation}
(\cL_XT_\eta C)-T_\eta\|X\|^2=\Delta_X^{\eta}C .
\label{eq:main-ordinary-observable-test}
\end{equation}
The two sides use disjoint batch streams and structurally different estimators. The left side is a Richardson-extrapolated finite difference along the exact orbit. The right side uses the explicit defect formula \eqref{eq:main-markov-defect}, with $DF_B(\theta)X(\theta)$ obtained from an analytic Jacobian-vector product. Their sampling errors are independent, and the same construction is applied to $H=\|\theta\|^2/2$. For the expansion \eqref{eq:main-small-step-defect}, the residual of $\Delta_X^\eta C$ against $-\eta\,\E_B[[X,g_B]\cdot X]$ scales as $\eta^2$. Reversing the bracket sign leaves an $O(\eta)$ residual.

\begin{figure*}[t]
\centering
\includegraphics[width=\textwidth]{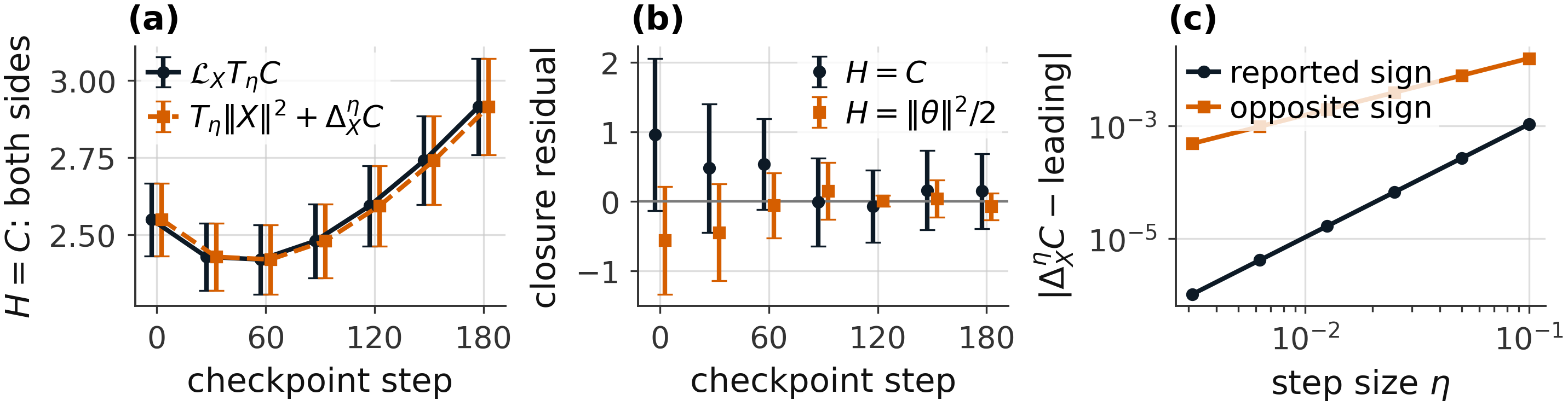}
\caption{The one-step defect identity closes between two estimators with disjoint randomness, and the defect expansion has the predicted second-order step-size scaling. Panel (a) shows the orbit-derivative and Jacobian-reconstruction estimates of \eqref{eq:main-ordinary-observable-test} for $H=C$ at seven checkpoints. Panel (b) shows the closure residuals ($\times 10^{-6}$) for $H=C$ and $H=\|\theta\|^2/2$ with $\pm2$ standard-error bars. Panel (c) shows the residual of $\Delta_X^\eta C$ against the leading bracket term over $\eta\in[\NumEtaGridMin,\NumEtaGridMax]$, with fitted slope $\NumEtaSlopeCorrect$ for the reported sign and $\NumEtaSlopeWrong$ for the opposite-sign alternative.}
\label{fig:sec5-observable-defect}
\end{figure*}

Figure~\ref{fig:sec5-observable-defect} shows the result. Across seven checkpoints and both observables, the standardized closure residual stays within $|z|\le \NumDefectMaxAbsZ$, consistent with zero. The step-size scan gives slope $\NumEtaSlopeCorrect$ for the residual against the reported leading term and slope $\NumEtaSlopeWrong$ against the opposite-sign alternative, which is larger by a factor of $\NumEtaWrongOverCorrectBase$ at the training step size.

For the linear rescaling generator, $\nabla^2X\equiv 0$ makes the expansion \eqref{eq:main-small-step-defect} exact. The measured $\eta^2$ residual therefore comes from evaluating $\nabla H$ at the moved point. The quartic potential introduced above gives $X_\beta(a,b)=(w\odot a,-w\odot b)$ with $w_i=1+\tfrac{\beta}{2}(a_i^2-b_i^2)$. These generators isolate the Taylor remainder. Their flows preserve every per-sample loss on this benchmark and satisfy $\nabla^2X_\beta\neq 0$ for $\beta\neq 0$. The measured remainder $\|D_X^\eta-\eta[X,g_B]\|$ is at the numerical floor ($\le\NumRemainderLinearFloor$) for $\beta=0$ and has fitted slope $\NumRemainderSlopeMin$--$\NumRemainderSlopeMax$ for $\beta\in\{0.5,1\}$. It remains below the pathwise Taylor bound of Supplementary Lemma~\ref{prop:sec4-discrete-small-step}, reaching at most $\NumRemainderMaxBoundRatio$ of the bound (Supplementary Fig.~\ref{fig:sm-defect-remainder}).

\subsection{Nonlinear validation}

Supplementary Section~\ref{suppsec:nonlinear-validation} transfers the bridge, offset, and control protocols to a two-layer ReLU teacher--student network of hidden width $32$. Positive homogeneity realizes the per-neuron rescaling symmetry exactly, with a nonconvex loss and data-dependent activation pattern. The exact finite-step prediction tracks the drift with relative deviation $\NumMlpRelCum$, against a noise-only shortfall of about $\NumMlpDiffShortfall$. Across offsets, the net drift changes sign around an architecture-dependent balance locus. Drift-feedback defect Ward control (DWC-F) holds the excursion to $\NumMlpDwcFAuc$ of SGD at loss change $\NumMlpDwcFLossGap$. At width $\NumMlpWideHidden$, the corresponding values are $\NumMlpWideRelCum$, $\NumMlpWideDiffShortfall$, and $\NumMlpWideDwcFAuc$ (Supplementary Fig.~\ref{fig:sm-nonlinear-mlp}).

\begin{figure*}[t]
\centering
\includegraphics[width=\textwidth]{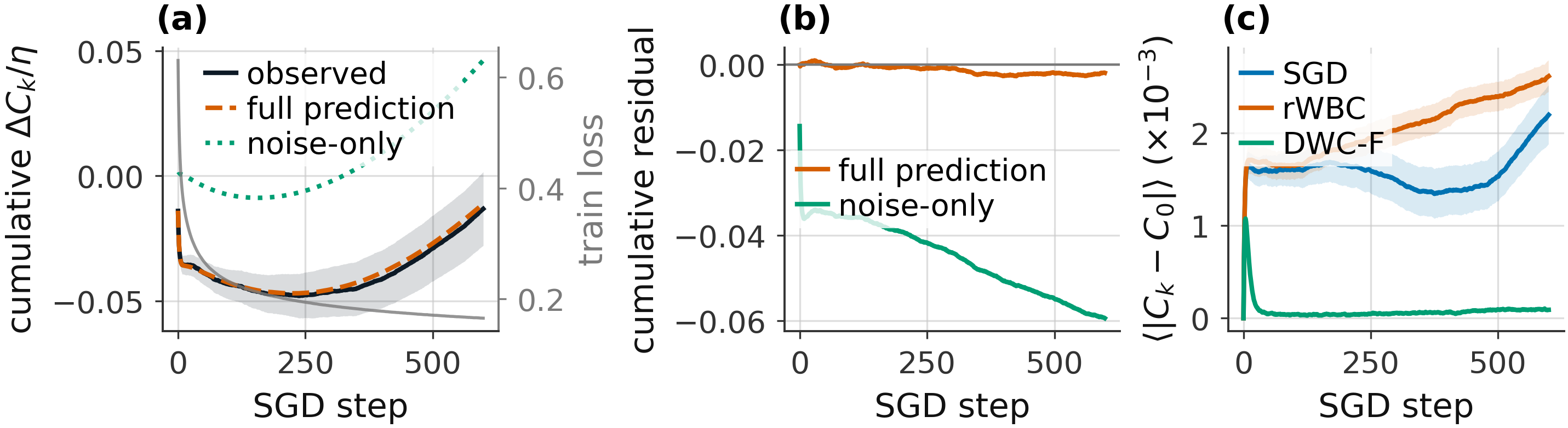}
\caption{The exact finite-step prediction, which coincides with the second-order continuum prediction on this channel, captures the near-cancellation on Fashion-MNIST together with the drift-feedback controller. Panel (a) shows cumulative symmetry drift over $\NumFashionEnsemble$ seeds with both predictions and the training loss on the right axis. Panel (b) shows cumulative residuals. Panel (c) compares paired orbit excursions. rWBC uses the noise-only score and amplifies the excursion. DWC-F uses the observed normalized drift and suppresses it to $\NumFashionDwcFAuc$ of SGD.}
\label{fig:main-realdata}
\end{figure*}

\subsection{Real-data validation on Fashion-MNIST}
\label{subsec:main-realdata}

A two-layer ReLU classifier $f(x)=V\sigma(Wx)$ with hidden width $\NumFashionHidden$ is trained by mini-batch SGD on Fashion-MNIST \citep{xiao2017fashion}. The protocol uses squared loss on one-hot targets, $\NumFashionTrainSize$ examples per seed, batch size $\NumFashionBatch$, learning rate $\eta=\NumFashionLr$, $\NumFashionSteps$ steps, and $\NumFashionEnsemble$ seeds. The exact per-neuron rescaling symmetry has Noether potential $C=\tfrac12(\|W\|_F^2-\|V\|_F^2)$. Its per-sample orthogonality is architectural, so the exact per-batch law $\Delta C_k/\eta=\tfrac{\eta}{2}(\|\hat g_{W,k}\|^2-\|\hat g_{V,k}\|^2)$---the identity every lane below tests---holds for every mini-batch.

Figure~\ref{fig:main-realdata} shows training near the symmetry-channel balance point, where the cumulative noise term ($\NumFashionNoiseCum$) and squared-gradient term ($\NumFashionGradCum$) nearly cancel. The noise-only prediction ends at $\NumFashionCumDiff$ and is resolved away from zero at $t=\NumFashionNoiseEndT$, while the observed net drift is $\NumFashionCumObs$ and stays consistent with zero ($|t|=\NumFashionObsEndT$, against a $2\sigma$ floor of $\NumFashionMinDetect$ at $\NumFashionEnsemble$ seeds). Per seed the gap between the two is resolved at $|t|=\NumFashionPairedT$, with the same sign in all $\NumFashionPairedSameSign$ seeds. Across a learning-rate sweep and width--initialization grid of $\NumGenericityConfigs$ configurations, the cancellation persists when $\eta$ doubles, with index $\NumGenericityKappaBase\to\NumGenericityKappaHiEta$. Smaller initializations give a noise-dominated regime, and larger initializations give a gradient-dominated regime (Supplementary Section~\ref{suppsubsec:genericity}).

The exact finite-step prediction tracks each seed's realized drift with median trajectory-error ratio $\NumFashionSeedRmseRatioMedian$ relative to the noise-only prediction. It has lower error in $\NumFashionSeedFullWins$ of $\NumFashionEnsemble$ seeds, with Wilson confidence interval (CI) $\NumFashionSeedFullWinsCI$, and path-level relative deviation $\NumFashionRelCum$ compared with $\NumFashionRelCumDiff$ for the noise-only prediction. At the intervention level, rWBC amplifies the orbit excursion to a time-averaged paired ratio of $\NumFashionRwbcAuc$ and exceeds SGD in $\NumFashionRwbcWorseSeeds$ of $\NumFashionControlEnsemble$ seeds (CI $\NumFashionRwbcWorseCI$). DWC-F suppresses the excursion to $\NumFashionDwcFAuc$ in every seed, with loss and test-accuracy changes of $\NumFashionDwcFLossGap$ and $\NumFashionDwcFTestAccGap$.

Oracle and unsmoothed scores amplify equally, locating the amplification in the noise-only score itself. Cross-entropy places the network in a noise-dominated regime, where the same bookkeeping tracks the drift at correlation $\NumFashionCeCorrCum$. A three-layer variant reproduces the underestimation on both aggregate rescaling channels, and the exact finite-step prediction tracks both (Supplementary Section~\ref{suppsec:realdata-validation}). On a bias-free CIFAR-10 convolutional network \citep{krizhevsky2009cifar}, two interface rescaling channels satisfy the per-batch identity to machine precision with higher-rank per-sample gradients. The exact finite-step prediction has lower error in $\NumCifarCOneWins$ of $\NumCifarEnsemble$ seeds on $C_1$ and $\NumCifarCTwoWins$ of $\NumCifarEnsemble$ seeds on $C_2$, and drift feedback suppresses the excursion to $\NumCifarDwcFAuc$ of SGD (Supplementary Section~\ref{suppsec:cifar-validation}).

The batch size, unlike the learning rate, moves this network through the balance point, and it is set directly by the practitioner. Only the noise contribution carries the $1/(2S)$ factor, so across $S\in\{\NumBsMin,\dots,\NumBsMax\}$ ($\NumBsEnsemble$ seeds each) it moves by a factor of $\NumBsNoiseSpan$ against $\NumBsGradSpan$ for the squared-gradient term and their sum changes sign: the predicted net drift runs from $\NumBsPredSmall$ to $\NumBsPredLarge$, crossing zero near $S\approx\NumBsCrossS$, inside the range of batch sizes in ordinary use. The near-cancellation studied here is therefore one point on a curve the batch size traverses, and the exact prediction wins the paired comparison at every $S$ (Supplementary Section~\ref{suppsubsec:batchsize}).

\section{Intervention: orbit control}
\label{sec:main-control}

The controllers decide which drift description supplies the correct control signal under a loss-invariant symmetry action. The measured outcomes are orbit excursion and loss preservation. For exponential symmetries $X_r(\theta)=A_r\theta$ with $A_r=A_r^\top$, define the score, Gram matrix, and orbit-tangent control law
\begin{equation}
s_r=\tr\big(\Sigma A_r\big),
\quad
G_{rs}=\theta^\top A_rA_s\theta,
\quad
u=\sigma^2\big(G+\varepsilon I\big)^{-1}s.
\label{eq:main-control-law}
\end{equation}
Supplementary Section~\ref{suppsec:control-details} derives the controlled Noether drift, defines the finite-step controllers, and reports the full family comparison.

Three variants are compared on the diagonal two-block benchmark under a strictly paired protocol over $12$ seeds. rWBC implements \eqref{eq:main-control-law} with the noise-trace score as the present finite-step discretization of the noise-only controller; it is the reference point for this objective. Reparameterization and symmetry removal eliminate the orbit coordinate, teleportation traverses the orbit toward better optima, and projection presupposes the target value. DWC-F replaces this score with an exponential moving average of the observed normalized drift $\Delta C_k/\eta$. Its conditional mean is the exact finite-step prediction and combines the noise-trace and squared-gradient contributions. Adaptive-gain defect Ward control (DWC-A) uses the same drift signal with a bounded adaptive gain.

Against the shared SGD baseline, the paired orbit-excursion ratios are $\NumRwbcAuc$ for rWBC, $\NumDwcFAuc$ for DWC-F at $\alpha=1$, and $\NumDwcAAuc$ for DWC-A at $\alpha=0.75$. rWBC attenuates here and on CIFAR-10 ($\NumCifarRwbcAuc$), amplifying only at the Fashion-MNIST balance point ($\NumFashionRwbcAuc$), a regime specificity the exact law predicts. Supplementary Table~\ref{tab:sec6-dwc-summary} reports the full gain sweep. The final loss change is $O(10^{-5})$ for all three controllers, and the noise-imbalance score ratio is $\NumDwcFScore$ for each.

An independently sampled mini-batch gives an orbit-excursion ratio of $\NumDwcFIndAuc$, compared with $\NumDwcFAuc$ for the stepping-batch signal. This identifies the effective signal with the conditional drift $\E[\Delta C_k\mid\theta_k]/\eta$.

\paragraph{Scale-sensitive specialization.}
The same defect specializes to scale-sensitive training diagnostics \citep{vanlaarhoven2017l2bn,arora2019bn,heo2021adamp,li2022robust,yun2022angular,lobacheva2021periodic,kodryan2022sphere}, whose single-group norm identities carry one sign and so admit no balance point; the two-group difference used here is what lets the contributions oppose. With weight decay $\lambda$ and scalar clipping, per-sample orthogonality yields the exact per-step decomposition $\Delta C_k/\eta=-\lambda(2-\eta\lambda)C_k+\tfrac{\eta}{2}(\|\hat g_{a,k}\|^2-\|\hat g_{b,k}\|^2)$---explicit weight-decay breaking plus the stochastic finite-step part, the exact per-batch counterpart of the leading-order modified-flow integral of \citet{kunin2021neural} and, equivalently, of the implicit-regularization correction $-\tfrac{\eta}{4}\nabla\|\nabla L\|^2$ \citep{barrett2021implicit,smith2021origin,li2019sme} projected on the symmetry channel. On the diagonal model at $\lambda=2\times10^{-4}$, DWC-F reduced final-quartile standard deviations of the effective-step proxy and log norm ratio by $\NumDwuEffLrRedLow$ and $\NumDwuLogRatioRedLow$ relative to SGD with the same decay. The final regularized training objective rose by $\NumDwuLossIncLow$ ($\NumDwuEnsemble$ paired seeds, Supplementary Section~\ref{suppsubsec:downstream-utility}).

\section{Discussion and limitations}
\label{sec:main-discussion}

Near a symmetry-channel balance point, the relative accuracy of a prediction is controlled by cancellation between the noise-trace and squared-gradient contributions, each of which can remain large where their sum is small. Retaining the noise term alone then produces a resolved drift error and changes the direction of orbit control. The exact finite-step prediction follows the combined drift across this crossover. The per-batch identity supplies the realized drift from the gradient already computed by SGD.

The learning-rate and initialization sweeps trace a continuous regime map around this balance point, and the cross-entropy and depth variants place the same mechanism in distinct loss and architecture settings. A leading diffusion term can remain individually well estimated while its prediction for the net symmetry drift is resolved in the wrong direction near cancellation.

A single one-step defect connects three levels with distinct mathematical status (Table~\ref{tab:main-status}): the Markov hierarchy is proved for ordinary observables, the finite-step path representations are exact at the representation level, and the diffusion Ward--Takahashi identity is formal. Their shared defect insertion maps local breaking of the update symmetry to multi-time response and orbit intervention.

For ReLU networks, the exact per-batch drift holds under the active-set convention, while Theorem~\ref{prop:main-markov-hierarchy} applies along smooth visited activation branches, where we verify its iterated response numerically (Suppl.\ Section~\ref{suppsec:nonlinear-validation}). At the operating points above, orbit control incurs an $O(10^{-5})$ loss change (Suppl.\ Section~\ref{suppsubsec:downstream-utility}). Our real-data experiments cover small classifiers under plain SGD with exact per-sample symmetries, leaving adaptive optimizers, normalization layers, and approximate symmetries for future work.

\clearpage
\setcounter{section}{0}
\setcounter{equation}{0}
\setcounter{figure}{0}
\setcounter{table}{0}
\setcounter{algobox}{0}
\twocolumn[{\centering
{\Large\bfseries Technical Supplement\par}
The One-Step Symmetry Defect of Stochastic Gradient Descent:\\
Where Noise-Only Diffusion Misleads\par
Kangqiao Liu\par\medskip}]
This Supplementary Material collects the detailed derivations, proofs, numerical protocols, control details, and the extended scale-sensitive specialization.

\section{Technical setup and diffusion-level objects}
\label{suppsec:technical-preliminaries}
\subsection{SGD-induced diffusion and gradient-noise covariance}

Let $U\subset\R^d$ be an open parameter domain and let $\ell:U\times Z\to\R$ denote the per-sample loss. Define
\begin{equation}
L(\theta)=\E_z\big[\ell(\theta,z)\big]
\label{eq:sec3-empirical-risk}
\end{equation}
for the empirical risk. The gradient-noise covariance is
\begin{equation}
\Sigma(\theta)=\E_z\big[\nabla \ell(\theta,z)\nabla \ell(\theta,z)^\top\big]-\nabla L(\theta)\nabla L(\theta)^\top.
\label{eq:sec3-sigma}
\end{equation}
For a distinguished block of parameters $v$, define the restricted covariance
\begin{equation}
\Sigma_v(\theta)=\E_z\big[\nabla_v \ell(\theta,z)\nabla_v \ell(\theta,z)^\top\big]-\nabla_v L(\theta)\nabla_v L(\theta)^\top.
\label{eq:sec3-sigma-v}
\end{equation}
This is the only noise object used below.

\begin{defn}[SGD-induced stochastic gradient flow]
\label{def:sgd-induced-diffusion}
Consider the It\^o diffusion
\begin{equation}
\dd \theta_t=-\nabla L(\theta_t)\,\dd t+\sqrt{2\sigma^2}\,\Sigma(\theta_t)^{1/2}\,\dd W_t,
\label{eq:sec3-ito-sde}
\end{equation}
where $W_t$ is a standard Brownian motion and $\Sigma(\theta)^{1/2}$ is any measurable matrix square root satisfying
\begin{equation}
\Sigma(\theta)=\Sigma(\theta)^{1/2}\Sigma(\theta)^{1/2\top}.
\label{eq:sec3-sigma-square-root}
\end{equation}
In the SGD interpretation used by \citet{ziyin2024psne},
\begin{equation}
\sigma^2=\frac{\eta}{2S},
\label{eq:sec3-sigma2-eta-S}
\end{equation}
with $\eta$ the learning rate and $S$ the batch size.
\end{defn}

Equation \eqref{eq:sec3-ito-sde} is the only diffusion used below.

\subsection{Continuous parameter symmetry, Noether potential, and exponential symmetries}

Symmetry is imposed at the \emph{per-sample} level so that the same generator constrains both the drift and the gradient-noise covariance.

\begin{defn}[Continuous parameter symmetry of the per-sample loss]
\label{def:cont-parameter-symmetry}
Let $\{\Phi_\rho\}_{\rho\in\R}$ be a local one-parameter group of $C^2$ diffeomorphisms on $U$ ($\Phi_0=\mathrm{id}$ and $\Phi_{\rho+\sigma}=\Phi_\rho\circ\Phi_\sigma$ wherever both sides are defined) with infinitesimal generator
\begin{equation}
X(\theta)=\left.\frac{\dd}{\dd\rho}\Phi_\rho(\theta)\right|_{\rho=0}.
\label{eq:sec3-generator-X}
\end{equation}
The loss $\ell$ has a continuous parameter symmetry generated by $X$ on $U$ if
\begin{equation}
\ell\big(\Phi_\rho(\theta),z\big)=\ell(\theta,z)
\label{eq:sec3-per-sample-symmetry}
\end{equation}
for every $z\in Z$, every $\theta\in U$, and every sufficiently small $\rho$ for which the orbit remains in $U$.
\end{defn}

\begin{defn}[Noether potential]
\label{def:noether-potential}
A $C^2$ function $C:U\to\R$ is called a Noether potential for the symmetry generator $X$ if
\begin{equation}
\nabla C(\theta)=X(\theta)
\qquad\text{for all }\theta\in U.
\label{eq:sec3-noether-potential}
\end{equation}
\end{defn}

The Noether potential is an additional structural condition and is automatic for the exponential symmetries used in \citet{ziyin2024psne}.

\begin{defn}[Exponential symmetry]
\label{def:exponential-symmetry}
Following \citet{ziyin2024psne}, the symmetry generated by $X$ is exponential if
\begin{equation}
X(\theta)=A\theta
\label{eq:sec3-exponential-generator}
\end{equation}
for a symmetric matrix $A\in\R^{d\times d}$. In that case a canonical Noether potential is
\begin{equation}
C_A(\theta)=\frac12\theta^\top A\theta,
\label{eq:sec3-exponential-charge}
\end{equation}
so that $\nabla C_A=A\theta=X(\theta)$ and $\nabla^2 C_A=A$.
\end{defn}

For rescaling symmetry with parameters $\theta=(a,b)$ one has $A=\mathrm{diag}(I_a,-I_b)$ and hence
\begin{equation}
C_A(a,b)=\frac12\big(\|a\|^2-\|b\|^2\big).
\label{eq:sec3-rescaling-charge}
\end{equation}
For scale invariance one has $A=I$ and therefore $C_A(\theta)=\frac12\|\theta\|^2$.

\begin{lem}[Pointwise first- and second-order symmetry identities]
\label{prop:symmetry-first-second-order}
Assume Definition \ref{def:cont-parameter-symmetry}. Then, for every $z\in Z$ and every $\theta\in U$,
\begin{equation}
\nabla_\theta \ell(\theta,z)\cdot X(\theta)=0.
\label{eq:sec3-first-order-symmetry-sample}
\end{equation}
If in addition $\ell(\cdot,z)\in C^2(U)$ and $X\in C^1(U;\R^d)$, then
\begin{equation}
\nabla^2_\theta \ell(\theta,z)\,X(\theta)+\nabla X(\theta)^\top\nabla_\theta \ell(\theta,z)=0.
\label{eq:sec3-second-order-symmetry-sample}
\end{equation}
Consequently,
\begin{equation}
\nabla L(\theta)\cdot X(\theta)=0
\label{eq:sec3-first-order-symmetry}
\end{equation}
and
\begin{equation}
\nabla^2 L(\theta)\,X(\theta)+\nabla X(\theta)^\top\nabla L(\theta)=0.
\label{eq:sec3-second-order-symmetry}
\end{equation}
In particular, if $\nabla L(\theta_*)=0$, then
\begin{equation}
\nabla^2L(\theta_*)\,X(\theta_*)=0.
\label{eq:sec3-hessian-null}
\end{equation}
\end{lem}

\paragraph{Proof.} Differentiate \eqref{eq:sec3-per-sample-symmetry} at $\rho=0$ to obtain \eqref{eq:sec3-first-order-symmetry-sample}. Differentiating \eqref{eq:sec3-first-order-symmetry-sample} with respect to $\theta$ gives \eqref{eq:sec3-second-order-symmetry-sample}. Averaging over $z$ yields \eqref{eq:sec3-first-order-symmetry} and \eqref{eq:sec3-second-order-symmetry}, and evaluation at a critical point gives \eqref{eq:sec3-hessian-null}.

\subsection{Generator identities and the Noether flow of SGD}

\begin{defn}[SGD generator]
\label{def:sgd-generator}
For $f\in C^2(U)$, the generator associated with \eqref{eq:sec3-ito-sde} is
\begin{equation}
(\mathcal Gf)(\theta)=-\nabla L(\theta)\cdot \nabla f(\theta)+\sigma^2\,\Sigma(\theta):\nabla^2 f(\theta).
\label{eq:sec3-generator}
\end{equation}
\end{defn}

\begin{prop}[Expectation dynamics under the SGD-induced diffusion]
\label{prop:ito-generator}
Assume that the coefficients in \eqref{eq:sec3-ito-sde} are regular enough for It\^o's formula to hold on the time interval under consideration and that the expectations below are finite. If $f\in C^2(U)$, then along solutions of \eqref{eq:sec3-ito-sde},
\begin{equation}
\frac{\dd}{\dd t}\E\big[f(\theta_t)\big]=\E\big[(\mathcal Gf)(\theta_t)\big].
\label{eq:sec3-generator-expectation}
\end{equation}
\end{prop}

\paragraph{Proof.} Apply It\^o's formula to $f(\theta_t)$ and use \eqref{eq:sec3-ito-sde} together with $\dd\theta_t\dd\theta_t^\top=2\sigma^2\Sigma(\theta_t)\,\dd t$. The drift term is $(\mathcal Gf)(\theta_t)\,\dd t$, and the martingale term has zero expectation. This gives \eqref{eq:sec3-generator-expectation}.

\begin{prop}[Noether flow identity]
\label{prop:noether-flow}
Assume that Proposition \ref{prop:ito-generator} applies to a Noether potential $C$ in the sense of Definition \ref{def:noether-potential}. Then the stochastic gradient flow \eqref{eq:sec3-ito-sde} satisfies
\begin{equation}
\begin{split}
\frac{\dd}{\dd t}\E\big[C(\theta_t)\big]
&=\sigma^2\,\E\Big[\Sigma(\theta_t):\nabla^2 C(\theta_t)\Big]\\
&=\sigma^2\,\E\Big[\tr\big(\Sigma(\theta_t)\nabla^2 C(\theta_t)\big)\Big].
\end{split}
\label{eq:sec3-noether-flow}
\end{equation}
\end{prop}

\paragraph{Proof.} Apply Proposition \ref{prop:ito-generator} with $f=C$. Since $\nabla C=X$, Lemma \ref{prop:symmetry-first-second-order} yields
\begin{equation}
\nabla L(\theta)\cdot \nabla C(\theta)=\nabla L(\theta)\cdot X(\theta)=0.
\end{equation}
Substituting this into \eqref{eq:sec3-generator} gives
\begin{equation}
(\mathcal GC)(\theta)=\sigma^2\,\Sigma(\theta):\nabla^2 C(\theta).
\end{equation}
Taking expectations yields \eqref{eq:sec3-noether-flow}. The trace form follows from the Frobenius-contraction identity $A:B=\tr(A^\top B)$ together with the symmetry of $\Sigma$ and $\nabla^2 C$.

\begin{cor}[Noether flow for exponential symmetries]
\label{cor:exponential-noether-flow}
If the symmetry is exponential with generator $X(\theta)=A\theta$ for a symmetric matrix $A$, then
\begin{equation}
\frac{\dd}{\dd t}\E\big[C_A(\theta_t)\big]=\sigma^2\,\E\Big[\tr\big(\Sigma(\theta_t)A\big)\Big].
\label{eq:sec3-exponential-noether-flow}
\end{equation}
For the rescaling symmetry $A=\mathrm{diag}(I_a,-I_b)$ this becomes
\begin{equation}
\frac{\dd}{\dd t}\E\Big[\frac12\big(\|a_t\|^2-\|b_t\|^2\big)\Big]
=\sigma^2\,\E\Big[\tr\Sigma_a(\theta_t)-\tr\Sigma_b(\theta_t)\Big].
\label{eq:sec3-rescaling-balance}
\end{equation}
\end{cor}

\paragraph{Proof.} For exponential symmetry, Definition \ref{def:exponential-symmetry} gives $\nabla^2 C_A=A$, so \eqref{eq:sec3-exponential-noether-flow} follows immediately from Proposition \ref{prop:noether-flow}. The block form \eqref{eq:sec3-rescaling-balance} is the trace of the block-diagonal product $\Sigma A$.

In the rescaling case, \eqref{eq:sec3-rescaling-balance} identifies the difference of the two blockwise noise traces.

\subsection{Trajectory ensemble, lifted symmetry, and path-space objects}

The analysis uses the standard path-space objects of the \msr{} representation \citep{martin1973statistical,janssen1976lagrange,dominicis1976techniques}. Symmetry transformations of such generating functionals are discussed by \citet{aron2010symmetries}, and a rigorous perspective on the construction is given by \citet{bonicelli2025algebraic}.

\begin{defn}[\msr{} action and generating functional]
\label{def:msr-functional}
Formally,
\begin{multline}
\cZ[\cJ,\cK]=\int \mathcal D\theta\,\mathcal D\hat\theta\,\\
\exp\Big(-S_{\mathrm{MSR}}[\theta,\hat\theta]+\int_0^T \dd t\,\big[\cJ_t\cdot \theta_t+\cK_t\cdot \hat\theta_t\big]\Big),
\label{eq:sec3-msr-z}
\end{multline}
with
\begin{multline}
S_{\mathrm{MSR}}[\theta,\hat\theta]
=\\
\int_0^T \dd t\,\Big(\hat\theta_t^\top\big(\dot\theta_t+\nabla L(\theta_t)\big)-\sigma^2\hat\theta_t^\top \Sigma(\theta_t)\hat\theta_t\Big)
+S_{\mathrm{Jac}}[\theta].
\label{eq:sec3-msr-action}
\end{multline}
\end{defn}

\begin{defn}[Trajectory observable]
\label{def:trajectory-observable}
A trajectory observable is any measurable functional $\cO[\theta,\hat\theta]$ for which the expectations induced by \eqref{eq:sec3-msr-z} exist. Its source-dependent expectation is
\begin{multline}
\langle \cO\rangle_{\cJ,\cK}
=\frac{1}{\cZ[\cJ,\cK]}
\int \mathcal D\theta\,\mathcal D\hat\theta\,
\cO[\theta,\hat\theta]\\
\times\exp\Big(-S_{\mathrm{MSR}}[\theta,\hat\theta]+\int_0^T \dd t\,\big[\cJ_t\cdot \theta_t+\cK_t\cdot \hat\theta_t\big]\Big).
\end{multline}
\end{defn}

\begin{defn}[Lifted localized symmetry variation]
\label{def:lifted-localized-variation}
For $\varepsilon\in C_c^1((0,T))$,
\begin{align}
\delta_{\varepsilon,X}\theta_t &= \varepsilon(t)X(\theta_t),
\label{eq:sec3-localized-theta}
\\
\delta_{\varepsilon,X}\hat\theta_t &= -\varepsilon(t)\,\nabla X(\theta_t)^\top\hat\theta_t.
\label{eq:sec3-localized-hat}
\end{align}
The induced variation of $\cO[\theta,\hat\theta]$ is defined by the functional chain rule.
\end{defn}

\begin{defn}[Ward current]
\label{def:ward-current}
\begin{equation}
\cQ_X(t)=\hat\theta_t^\top X(\theta_t).
\label{eq:sec3-ward-current}
\end{equation}
\end{defn}

\begin{lem}[Naturality of the cotangent lift]
\label{prop:cotangent-naturality}
Let $v:U\to\R^d$ be any $C^1$ vector field. Under the constant-parameter lifted variation generated by $X$,
\begin{equation}
\delta_X\big(\hat\theta^\top v(\theta)\big)=\hat\theta^\top [X,v](\theta),
\label{eq:sec3-cotangent-naturality}
\end{equation}
where $[X,v]=\nabla v\,X-\nabla X\,v$. In particular,
\begin{equation}
\delta_X\big(\hat\theta^\top X(\theta)\big)=0.
\label{eq:sec3-current-invariant}
\end{equation}
\end{lem}

\paragraph{Proof.} Since $\delta_X\hat\theta=-(\nabla X)^\top\hat\theta$ and $\delta_X\theta=X(\theta)$,
\begin{align*}
\delta_X(\hat\theta^\top v(\theta))
&=-\hat\theta^\top \nabla X(\theta)\,v(\theta)+\hat\theta^\top \nabla v(\theta)\,X(\theta)\\
&=\hat\theta^\top[X,v](\theta).
\end{align*}
Setting $v=X$ gives \eqref{eq:sec3-current-invariant}.

\begin{defn}[Lie derivative of the gradient-noise covariance]
\label{def:lie-derivative-covariance}
For a $C^1$ matrix field $\Sigma:U\to\R^{d\times d}$,
\begin{equation}
(\cL_X\Sigma)_{ij}
=
X\cdot \nabla \Sigma_{ij}
-\sum_{k=1}^d \Sigma_{kj}\,\partial_k X_i
-\sum_{k=1}^d \Sigma_{ik}\,\partial_k X_j.
\label{eq:sec3-lie-derivative-matrix}
\end{equation}
\end{defn}

\begin{prop}[Localized variation of the diffusion-level \msr{} action]
\label{prop:localized-action-variation}
Assume that the formal manipulations defining the localized variation are valid. Then
\begin{equation}
\delta_{\varepsilon,X}S_{\mathrm{MSR}}
=
\int_0^T \dd t\,\dot\varepsilon(t)\,\cQ_X(t)
-
\int_0^T \dd t\,\varepsilon(t)\,\mathfrak b_X^{\mathrm{diff}}(t),
\label{eq:sec3-localized-action-variation}
\end{equation}
where
\begin{equation}
\mathfrak b_X^{\mathrm{diff}}(t)
=
-\hat\theta_t^\top[X,\nabla L](\theta_t)
+\sigma^2\hat\theta_t^\top (\cL_X\Sigma)(\theta_t)\hat\theta_t
-\mathfrak b_X^{\mathrm{Jac}}(t),
\label{eq:sec3-diff-breaking-density}
\end{equation}
and
\begin{equation}
\delta_{\varepsilon,X}S_{\mathrm{Jac}}[\theta]=\int_0^T \dd t\,\varepsilon(t)\,\mathfrak b_X^{\mathrm{Jac}}(t).
\label{eq:sec3-jac-breaking}
\end{equation}
\end{prop}

\paragraph{Proof.} Equations \eqref{eq:sec3-localized-theta}--\eqref{eq:sec3-localized-hat} give
\[
\delta_{\varepsilon,X}(\hat\theta_t^\top \dot\theta_t)
=(\delta_{\varepsilon,X}\hat\theta_t)^\top\dot\theta_t+\hat\theta_t^\top\frac{\dd}{\dd t}(\delta_{\varepsilon,X}\theta_t)
=\dot\varepsilon(t)\,\cQ_X(t).
\]
Lemma~\ref{prop:cotangent-naturality} with $v=\nabla L$ gives
\[
\delta_{\varepsilon,X}\big(\hat\theta_t^\top \nabla L(\theta_t)\big)=\varepsilon(t)\,\hat\theta_t^\top[X,\nabla L](\theta_t),
\]
and the quadratic term satisfies
\[
\delta_{\varepsilon,X}\big(\hat\theta_t^\top \Sigma(\theta_t)\hat\theta_t\big)
=\varepsilon(t)\,\hat\theta_t^\top(\cL_X\Sigma)(\theta_t)\hat\theta_t.
\]
Substituting these variations into \eqref{eq:sec3-msr-action} gives \eqref{eq:sec3-localized-action-variation}.

\paragraph{The Jacobian density in the It\^o convention.}
In the It\^o (pre-point) discretization adopted in Definition~\ref{def:sgd-induced-diffusion}, the drift and diffusion coefficients of each time slice are evaluated at the earlier point, so the functional Jacobian of the \msr{} construction is field-independent and $S_{\mathrm{Jac}}$ is a constant. The cotangent lift also preserves the path measure at first order, since the Jacobian factor $\tr(\varepsilon\nabla X)$ from $\delta_{\varepsilon,X}\theta$ cancels against $-\tr(\varepsilon\nabla X)$ from $\delta_{\varepsilon,X}\hat\theta$. Both contributions to the Jacobian density therefore vanish,
\begin{equation}
\mathfrak b_X^{\mathrm{Jac}}(t)\equiv 0
\qquad\text{(It\^o convention)}.
\label{eq:sec3-jac-ito-zero}
\end{equation}
The displayed formulas retain $\mathfrak b_X^{\mathrm{Jac}}$ to track how the breaking density changes under other discretization conventions, for which equal-time contractions such as $\Theta(0)$ take different values. A related consequence of the It\^o convention is that equal-time response contractions vanish. Thus the zero-source one-point law \eqref{eq:sec4-current-balance} reduces to $0=0$ for $\cO\equiv 1$, and the content of the zero-source projection lies in its inserted versions below.

\paragraph{Standing assumptions used below.}
The per-sample loss and symmetry maps are assumed as smooth as needed for the displayed derivatives, with higher regularity used only for small-step expansions. Mini-batches are sampled i.i.d. from a fixed data law and are conditionally independent across steps. All observables in the exact discrete theory are measurable and integrable whenever they appear. The ordinary-observable hierarchy uses the following dominated-differentiation envelope. For every $\theta_0\in U$, there exist a neighborhood $V\ni\theta_0$ and an integrable envelope $G(B)$ with
\begin{equation}
\begin{gathered}
\sup_{\theta\in V}\big\|DF_B(\theta)^\top\nabla H\big(F_B(\theta)\big)\big\|\le G(B),
\quad
\E_B\,G(B)<\infty,
\end{gathered}
\label{eq:sec3-envelope}
\end{equation}
together with joint measurability of $(\theta,B)\mapsto g(\theta,B)$. This licenses $\nabla_\theta\,\E_B=\E_B\,\nabla_\theta$ by the mean-value theorem and dominated convergence. For multi-step statements the envelope is assumed for each iterate $T_\eta^rH$ in place of $H$. When the data law is a finite empirical distribution and mini-batches are sampled from it, $\E_B$ is a finite average and \eqref{eq:sec3-envelope} holds automatically. This is the regime of all experiments in this paper. The local cumulant expansions assume analyticity, nonvanishing, and termwise differentiability on the local chart where $\Psi_\eta$ is used, with the analyticity radius locally uniform in $\theta$. Diffusion-level path-space manipulations are taken in the same formal convention as the \msr{} representation itself.

\section{Detailed Ward identities and rigorous ordinary-observable hierarchy}
\label{suppsec:ward-hierarchies}
\subsection{Source-dependent broken Ward identity}

\begin{defn}[Source insertion induced by the localized symmetry]
\label{def:source-breaking-density}
For fixed external sources $\cJ,\cK$ and localized symmetry parameter $\varepsilon$, define
\begin{equation}
\mathfrak s^{\cJ,\cK}_{X}(t)
=
\cJ_t\cdot X(\theta_t)
-
\cK_t\cdot \nabla X(\theta_t)^\top\hat\theta_t.
\label{eq:sec4-source-density}
\end{equation}
Equivalently,
\begin{equation}
\delta_{\varepsilon,X}\int_0^T \dd t\,\big(\cJ_t\cdot\theta_t+\cK_t\cdot\hat\theta_t\big)
=
\int_0^T \dd t\,\varepsilon(t)\,\mathfrak s^{\cJ,\cK}_{X}(t).
\label{eq:sec4-source-variation}
\end{equation}
\end{defn}

\begin{fstatement}[Diffusion-level broken Ward identity]
\label{thm:formal-broken-wti}
Let $X$ be a continuous parameter-symmetry generator of the per-sample loss in the sense of Definition \ref{def:cont-parameter-symmetry}. Let $\cO[\theta,\hat\theta]$ be a trajectory observable for which all source-dependent expectations below are well defined, and let $\varepsilon\in C_c^1((0,T))$. Then
\begin{align}
0
={}&
\big\langle \delta_{\varepsilon,X}\cO\big\rangle_{\cJ,\cK}
-
\Big\langle \cO\int_0^T \dd t\,\dot\varepsilon(t)\,\cQ_X(t)\Big\rangle_{\cJ,\cK}
\notag\\
&+
\Big\langle \cO\int_0^T \dd t\,\varepsilon(t)\,\mathfrak b_X^{\mathrm{diff}}(t)\Big\rangle_{\cJ,\cK}
\notag\\
&+
\Big\langle \cO\int_0^T \dd t\,\varepsilon(t)\,\mathfrak s_X^{\cJ,\cK}(t)\Big\rangle_{\cJ,\cK}.
\label{eq:sec4-master-ward}
\end{align}
At zero sources this reduces to
\begin{equation}
\begin{split}
\big\langle \delta_{\varepsilon,X}\cO\big\rangle
&-
\Big\langle \cO\int_0^T \dd t\,\dot\varepsilon(t)\,\cQ_X(t)\Big\rangle\\
&+
\Big\langle \cO\int_0^T \dd t\,\varepsilon(t)\,\mathfrak b_X^{\mathrm{diff}}(t)\Big\rangle
=0.
\end{split}
\label{eq:sec4-master-ward-zero-source}
\end{equation}
\end{fstatement}

\paragraph{Proof.} Write
\begin{multline}
\langle F\rangle_{\cJ,\cK}
=
\frac{1}{\cZ[\cJ,\cK]}
\int \mathcal D\theta\,\mathcal D\hat\theta\,
F[\theta,\hat\theta]\\
\times\exp\Big(-S_{\mathrm{MSR}}[\theta,\hat\theta]
+\int_0^T \dd t\,\big[\cJ_t\cdot\theta_t+\cK_t\cdot\hat\theta_t\big]\Big).
\end{multline}
By invariance of the functional measure under the localized change of variables,
\begin{equation}
0=
\int \mathcal D\theta\,\mathcal D\hat\theta\,
\delta_{\varepsilon,X}
\Big(
\cO\,e^{-S_{\mathrm{MSR}}+\int_0^T \dd t\,(\cJ\cdot\theta+\cK\cdot\hat\theta)}
\Big).
\label{eq:sec4-proof-total-variation}
\end{equation}
Expanding the variation gives
\begin{align}
0
={}&
\int \mathcal D\theta\,\mathcal D\hat\theta\,
\Big(
\delta_{\varepsilon,X}\cO
-
\cO\,\delta_{\varepsilon,X}S_{\mathrm{MSR}}
\notag\\
&\qquad
+
\cO\,\delta_{\varepsilon,X}\int_0^T \dd t\,(\cJ\cdot\theta+\cK\cdot\hat\theta)
\Big)
\notag\\
&\quad\times
\exp\Big(-S_{\mathrm{MSR}}+\int_0^T \dd t\,(\cJ\cdot\theta+\cK\cdot\hat\theta)\Big).
\label{eq:sec4-proof-expanded-variation}
\end{align}
Proposition \ref{prop:localized-action-variation} yields
\begin{equation}
\delta_{\varepsilon,X}S_{\mathrm{MSR}}
=
\int_0^T \dd t\,\dot\varepsilon(t)\,\cQ_X(t)
-
\int_0^T \dd t\,\varepsilon(t)\,\mathfrak b_X^{\mathrm{diff}}(t),
\end{equation}
while Definition \ref{def:source-breaking-density} gives
\begin{equation}
\delta_{\varepsilon,X}\int_0^T \dd t\,(\cJ\cdot\theta+\cK\cdot\hat\theta)
=
\int_0^T \dd t\,\varepsilon(t)\,\mathfrak s_X^{\cJ,\cK}(t).
\end{equation}
Substituting these into \eqref{eq:sec4-proof-expanded-variation} and dividing by $\cZ[\cJ,\cK]$ gives \eqref{eq:sec4-master-ward}. Setting $\cJ=\cK=0$ yields \eqref{eq:sec4-master-ward-zero-source}.

\subsection{Zero-source local consequences}

Compact support of $\varepsilon$ yields local distributional consequences.

\begin{prop}[Current-balance law]
\label{prop:sec4-current-balance}
Under the assumptions of Formal Statement \ref{thm:formal-broken-wti},
\begin{equation}
\frac{\dd}{\dd t}\,\langle \cQ_X(t)\rangle
=
-\langle \mathfrak b_X^{\mathrm{diff}}(t)\rangle
\label{eq:sec4-current-balance}
\end{equation}
in the sense of distributions on $(0,T)$.
\end{prop}

\paragraph{Proof.} Choose $\cO\equiv 1$ in \eqref{eq:sec4-master-ward-zero-source}. Since $\delta_{\varepsilon,X}1=0$,
\begin{equation}
\begin{split}
-\int_0^T \dd t\,\dot\varepsilon(t)\,\langle \cQ_X(t)\rangle
+
\int_0^T \dd t\,\varepsilon(t)\,\langle \mathfrak b_X^{\mathrm{diff}}(t)\rangle
&=0.
\end{split}
\label{eq:sec4-current-balance-weak}
\end{equation}
Because $\varepsilon\in C_c^1((0,T))$, integration by parts gives
\begin{equation}
\begin{split}
\int_0^T \dd t\,\varepsilon(t)\,\frac{\dd}{\dd t}\langle \cQ_X(t)\rangle
+
\int_0^T \dd t\,\varepsilon(t)\,\langle \mathfrak b_X^{\mathrm{diff}}(t)\rangle
&=0.
\end{split}
\end{equation}
Since this holds for every compactly supported $\varepsilon$, \eqref{eq:sec4-current-balance} follows.

\begin{prop}[Single-field insertion identities]
\label{prop:sec4-single-field-identity}
Fix $t_1\in(0,T)$ and an index $a\in\{1,\dots,d\}$. Then the zero-source Ward identity implies
\begin{equation}
\begin{split}
\frac{\dd}{\dd t}\,\langle \cQ_X(t)\,\theta_{t_1}^a\rangle
={}&
-\langle \mathfrak b_X^{\mathrm{diff}}(t)\,\theta_{t_1}^a\rangle\\
&-\delta(t-t_1)\,\big\langle X^a(\theta_{t_1})\big\rangle,
\end{split}
\label{eq:sec4-theta-insertion-identity}
\end{equation}
and
\begin{equation}
\begin{split}
\frac{\dd}{\dd t}\,\langle \cQ_X(t)\,\hat\theta_{t_1}^a\rangle
={}&
-\langle \mathfrak b_X^{\mathrm{diff}}(t)\,\hat\theta_{t_1}^a\rangle\\
&+\delta(t-t_1)\,\big\langle (\nabla X(\theta_{t_1})^\top\hat\theta_{t_1})^a\big\rangle,
\end{split}
\label{eq:sec4-hat-insertion-identity}
\end{equation}
in the sense of distributions on $(0,T)$.
\end{prop}

\paragraph{Proof.} First choose $\cO=\theta_{t_1}^a$ in \eqref{eq:sec4-master-ward-zero-source}. By Definition \ref{def:lifted-localized-variation},
\begin{equation}
\delta_{\varepsilon,X}\theta_{t_1}^a
=
\varepsilon(t_1)\,X^a(\theta_{t_1}).
\end{equation}
Therefore
\begin{equation}
\begin{split}
\varepsilon(t_1)\,\big\langle X^a(\theta_{t_1})\big\rangle
&-
\int_0^T \dd t\,\dot\varepsilon(t)\,\langle \cQ_X(t)\theta_{t_1}^a\rangle\\
&+
\int_0^T \dd t\,\varepsilon(t)\,\langle \mathfrak b_X^{\mathrm{diff}}(t)\theta_{t_1}^a\rangle
=0.
\end{split}
\end{equation}
Integrating by parts in the second term and rewriting the point evaluation as
\begin{equation}
\varepsilon(t_1)\,\big\langle X^a(\theta_{t_1})\big\rangle
=
\int_0^T \dd t\,\varepsilon(t)\,\delta(t-t_1)\,\big\langle X^a(\theta_{t_1})\big\rangle,
\end{equation}
this yields \eqref{eq:sec4-theta-insertion-identity}. The proof of \eqref{eq:sec4-hat-insertion-identity} is identical, except that
\begin{equation}
\delta_{\varepsilon,X}\hat\theta_{t_1}^a
=
-\varepsilon(t_1)\,(\nabla X(\theta_{t_1})^\top\hat\theta_{t_1})^a,
\end{equation}
which changes the sign of the contact term.

\subsection{How the breaking density specializes for SGD symmetries}

The diffusion-level breaking density depends on $[X,\nabla L]$ and $\cL_X\Sigma$.

\begin{prop}[Transformation of gradients and covariance under per-sample symmetry]
\label{prop:sec4-covariance-transform}
Assume Definition~\ref{def:cont-parameter-symmetry}, and let $\Phi_\rho$ denote the corresponding local flow. Then for every $z\in Z$ and every sufficiently small $\rho$,
\begin{equation}
\nabla_\theta \ell\big(\Phi_\rho(\theta),z\big)
=
D\Phi_\rho(\theta)^{-\top}\,\nabla_\theta \ell(\theta,z).
\label{eq:sec4-gradient-transform}
\end{equation}
Consequently,
\begin{equation}
\nabla L\big(\Phi_\rho(\theta)\big)
=
D\Phi_\rho(\theta)^{-\top}\,\nabla L(\theta)
\label{eq:sec4-risk-gradient-transform}
\end{equation}
and
\begin{equation}
\Sigma\big(\Phi_\rho(\theta)\big)
=
D\Phi_\rho(\theta)^{-\top}\,\Sigma(\theta)\,D\Phi_\rho(\theta)^{-1}.
\label{eq:sec4-sigma-transform}
\end{equation}
Differentiating at $\rho=0$ yields
\begin{equation}
X(\theta)\cdot\nabla\Sigma(\theta)
+
\nabla X(\theta)^\top\Sigma(\theta)
+
\Sigma(\theta)\nabla X(\theta)
=0.
\label{eq:sec4-sigma-infinitesimal}
\end{equation}
\end{prop}

\paragraph{Proof.} Differentiate $\ell(\Phi_\rho(\theta),z)=\ell(\theta,z)$ with respect to $\theta$ to obtain
\[
D\Phi_\rho(\theta)^\top\nabla_\theta \ell\big(\Phi_\rho(\theta),z\big)=\nabla_\theta\ell(\theta,z),
\]
which gives \eqref{eq:sec4-gradient-transform}. Averaging over $z$ yields \eqref{eq:sec4-risk-gradient-transform}. Substituting \eqref{eq:sec4-gradient-transform} into \eqref{eq:sec3-sigma} gives \eqref{eq:sec4-sigma-transform}. Differentiating \eqref{eq:sec4-sigma-transform} at $\rho=0$, using $\frac{\dd}{\dd\rho}D\Phi_\rho|_{\rho=0}=\nabla X$ and $\frac{\dd}{\dd\rho}D\Phi_\rho^{-1}|_{\rho=0}=-\nabla X$, yields \eqref{eq:sec4-sigma-infinitesimal}.

\begin{prop}[Orthogonal linear symmetries are diffusion-level exact]
\label{prop:sec4-orthogonal-exact}
Assume that $X(\theta)=A\theta$ with $A^\top=-A$ generates a per-sample symmetry in the sense of Definition~\ref{def:cont-parameter-symmetry}. Then
\begin{equation}
[X,\nabla L]=0,
\qquad
\cL_X\Sigma=0.
\label{eq:sec4-orthogonal-bracket-lie-zero}
\end{equation}
Therefore
\begin{equation}
\mathfrak b_X^{\mathrm{diff}}(t)=-\mathfrak b_X^{\mathrm{Jac}}(t),
\label{eq:sec4-orthogonal-breaking}
\end{equation}
which vanishes identically in the It\^o convention by \eqref{eq:sec3-jac-ito-zero}. Here $\tr(\nabla X)=\tr A=0$, so the Jacobian density vanishes in any standard convention.
\end{prop}

\paragraph{Proof.} Lemma~\ref{prop:symmetry-first-second-order} gives $\nabla^2L(\theta)X(\theta)+A^\top\nabla L(\theta)=0$. Since $A^\top=-A$,
\[
[X,\nabla L]=\nabla^2L\,X-A\nabla L=\nabla^2L\,X+A^\top\nabla L=0.
\]
Equation~\eqref{eq:sec4-sigma-infinitesimal} gives $X\cdot\nabla\Sigma=A\Sigma-\Sigma A$, hence
\[
\cL_X\Sigma=(A\Sigma-\Sigma A)-A\Sigma+\Sigma A=0.
\]
Equation~\eqref{eq:sec4-orthogonal-breaking} then follows from Proposition~\ref{prop:localized-action-variation}.

\begin{prop}[Explicit breaking formula for exponential symmetries]
\label{prop:sec4-exponential-breaking}
Assume the symmetry is exponential in the sense of Definition~\ref{def:exponential-symmetry}, so that $X(\theta)=A\theta$ with $A^\top=A$. Then
\begin{equation}
[X,\nabla L](\theta)=-2A\nabla L(\theta)
\label{eq:sec4-exponential-bracket}
\end{equation}
and
\begin{equation}
\cL_X\Sigma(\theta)=-2\big(A\Sigma(\theta)+\Sigma(\theta)A\big).
\label{eq:sec4-exponential-lie}
\end{equation}
Consequently,
\begin{equation}
\begin{split}
\mathfrak b_X^{\mathrm{diff}}(t)
={}&
2\hat\theta_t^\top A\nabla L(\theta_t)\\
&-2\sigma^2\hat\theta_t^\top\big(A\Sigma(\theta_t)+\Sigma(\theta_t)A\big)\hat\theta_t
-\mathfrak b_X^{\mathrm{Jac}}(t).
\end{split}
\label{eq:sec4-exponential-breaking-density}
\end{equation}
\end{prop}

\paragraph{Proof.} Lemma~\ref{prop:symmetry-first-second-order} gives $\nabla^2L(\theta)X(\theta)+A\nabla L(\theta)=0$, so
\[
[X,\nabla L]=\nabla^2L\,X-A\nabla L=-2A\nabla L.
\]
Equation~\eqref{eq:sec4-sigma-infinitesimal} gives $X\cdot\nabla\Sigma=-A\Sigma-\Sigma A$, hence
\[
\cL_X\Sigma=(X\cdot\nabla\Sigma)-A\Sigma-\Sigma A=-2(A\Sigma+\Sigma A).
\]
Substituting these relations into \eqref{eq:sec3-diff-breaking-density} yields \eqref{eq:sec4-exponential-breaking-density}.

\begin{prop}[Rescaling-symmetry specialization]
\label{prop:sec4-rescaling-breaking}
Let $\theta=(a,b)$ and let $X(a,b)=(a,-b)$, so that $A=\diag(I_a,-I_b)$. Write
\begin{equation}
\Sigma(\theta)=
\begin{pmatrix}
\Sigma_{aa}(\theta) & \Sigma_{ab}(\theta) \\
\Sigma_{ba}(\theta) & \Sigma_{bb}(\theta)
\end{pmatrix}.
\label{eq:sec4-rescaling-block-sigma}
\end{equation}
Then
\begin{equation}
A\Sigma(\theta)+\Sigma(\theta)A
=
\begin{pmatrix}
2\Sigma_{aa}(\theta) & 0 \\
0 & -2\Sigma_{bb}(\theta)
\end{pmatrix},
\label{eq:sec4-rescaling-anticommutator}
\end{equation}
and therefore
\begin{align}
\mathfrak b_X^{\mathrm{diff}}(t)
={}&
2\big(\hat a_t^\top\nabla_a L(\theta_t)-\hat b_t^\top\nabla_b L(\theta_t)\big)
\notag\\
&-4\sigma^2\big(\hat a_t^\top\Sigma_{aa}(\theta_t)\hat a_t-\hat b_t^\top\Sigma_{bb}(\theta_t)\hat b_t\big)
-\mathfrak b_X^{\mathrm{Jac}}(t).
\label{eq:sec4-rescaling-breaking-density}
\end{align}
\end{prop}

\paragraph{Proof.} Multiplying \eqref{eq:sec4-rescaling-block-sigma} by $A=\diag(I_a,-I_b)$ on both sides gives \eqref{eq:sec4-rescaling-anticommutator}. Substituting this into \eqref{eq:sec4-exponential-breaking-density} yields \eqref{eq:sec4-rescaling-breaking-density}.

\subsection{What the Ward identity says about Noether potentials}

The Noether potential enters the Ward hierarchy through the inserted identity below.

\begin{prop}[Noether-potential insertion identity]
\label{prop:sec4-noether-potential-insertion}
Assume that $C$ is a Noether potential for $X$ in the sense of Definition \ref{def:noether-potential}. Fix $\tau\in(0,T)$. Then
\begin{equation}
\begin{split}
\frac{\dd}{\dd t}\,\langle \cQ_X(t)\,C(\theta_\tau)\rangle
={}&
-\langle \mathfrak b_X^{\mathrm{diff}}(t)\,C(\theta_\tau)\rangle\\
&-\delta(t-\tau)\,\big\langle \|X(\theta_\tau)\|^2\big\rangle
\end{split}
\label{eq:sec4-noether-potential-insertion}
\end{equation}
in the sense of distributions on $(0,T)$.
\end{prop}

\paragraph{Proof.} Choose $\cO=C(\theta_\tau)$ in \eqref{eq:sec4-master-ward-zero-source}. Because $C$ is a Noether potential,
\begin{equation}
\delta_{\varepsilon,X}C(\theta_\tau)
=
\varepsilon(\tau)\,\nabla C(\theta_\tau)\cdot X(\theta_\tau)
=
\varepsilon(\tau)\,\|X(\theta_\tau)\|^2.
\end{equation}
Substituting this into \eqref{eq:sec4-master-ward-zero-source} gives
\begin{equation}
\begin{split}
\varepsilon(\tau)\,\big\langle \|X(\theta_\tau)\|^2\big\rangle
&-
\int_0^T \dd t\,\dot\varepsilon(t)\,\langle \cQ_X(t)C(\theta_\tau)\rangle\\
&+
\int_0^T \dd t\,\varepsilon(t)\,\langle \mathfrak b_X^{\mathrm{diff}}(t)C(\theta_\tau)\rangle
=0.
\end{split}
\end{equation}
Integrating by parts in the second term and rewriting the point evaluation as a delta insertion yields \eqref{eq:sec4-noether-potential-insertion}.

Equation \eqref{eq:sec4-noether-potential-insertion} supplies the mixed current-potential relation used in the main text.

\subsection{Measuring the source-dependent response current}
\label{suppsubsec:source-response-current}

The main-text mixed identity~\eqref{eq:main-mixed-noether-identity} is a statement about the \msr{} Ward current $\cQ_X(t)=\hat\theta_t^\top X(\theta_t)$, which carries the response field $\hat\theta$ and is therefore not a trajectory observable. We measure its two-time correlator with the Noether potential directly, using the force--response dictionary $\langle\hat\theta_{k,a}\cO\rangle=-\partial\langle\cO\rangle/\partial h_{k,a}$: an insertion of $\hat\theta_k$ equals minus the linear response to a force added to the SGD update at step $k$. Freezing $v=X(\theta_{k+1})$, adding $\pm\epsilon v$ to the update at step $k$, and propagating on a fresh probe stream to time $\tau$ gives, per realization, $\langle\cQ_X(k)C(\theta_\tau)\rangle=-\nabla C(\theta_\tau)^\top M_{\tau,k+1}X(\theta_{k+1})$, with $M_{\tau,k+1}=\prod DF_B$ the trained Jacobian product; the It\^o equal-time contraction is automatically absent because $\theta_{\le k}$ is untouched, and the divergence contact vanishes since $\nabla\!\cdot\!X=\tr(A)=0$.

On the two-block benchmark ($\NumSrcEnsemble$ seeds, kick step $\NumSrcKick$, $\NumSrcProbes$ disjoint probes per side, $\tau\in\{\NumSrcTaus\}$) the current is estimated two structurally different ways with disjoint randomness: a Richardson force--response through real perturbed SGD (stream A) and the analytic adjoint $-w_{k+1}\!\cdot\!X(\theta_{k+1})$ with $w$ propagated by $DF^\top$ (stream B). Under common random numbers the two estimators telescope to at most $\NumSrcCrnResid$, which validates the implementation, with the dynamical content carried by the disjoint-randomness comparison and the conserved-reference rejection below. On disjoint streams the force and adjoint currents agree within $|z|\le\NumSrcClosureZ$ (e.g.\ accumulated content $|z|=\NumSrcAccZTauForty$ at $\tau=40$ and $|z|=\NumSrcAccZTauSixty$ at $\tau=60$).

The measured current departs from the conserved (unbroken-symmetry) reference $-\langle\|X(\theta_\tau)\|^2\rangle$ by up to $\NumSrcMaxRelGap$ of its magnitude (absolute gaps $\NumSrcGapTauForty$ at $\tau=40$ and $\NumSrcGapTauSixty$ at $\tau=60$, against contact values $\NumSrcContactTauForty$ and $\NumSrcContactTauSixty$), rejecting conservation of the Ward current with $|z|=\NumSrcConservedZTauForty$ at $\tau=40$ and $|z|=\NumSrcConservedZTauSixty$ at $\tau=60$. This non-conservation is exactly the defect insertion $-\langle\nabla C(\theta_\tau)^\top M_{\tau,k+1}D_X\rangle$ of main-text~\eqref{eq:main-mixed-noether-identity}: the exact discrete identity $G(k,\tau)-G(k-1,\tau)=-\langle\nabla C(\theta_\tau)^\top M_{\tau,k+1}D_X(\theta_k,B_k)\rangle$ closes against the adjoint-stream current differences to $\NumSrcReconResid$ per realization, so the accumulated non-conservation originates in the source-step defect.

Perturbing the \emph{update} rather than displacing the \emph{state} distinguishes this response-field current from the ordinary-observable Lie derivative measured by the multi-step response closure of Supplementary Section~\ref{suppsubsec:response-closure}: the two constructions probe different insertions of the same one-step defect $D_X$, and this measurement exercises the response field on which the Ward--Takahashi framing is built, extending the tested content of the mixed identity from its contact ($t=\tau$) normalization to its previously unmeasured non-contact ($t\neq\tau$) part.

\begin{figure*}[t]
\centering
\includegraphics[width=\textwidth]{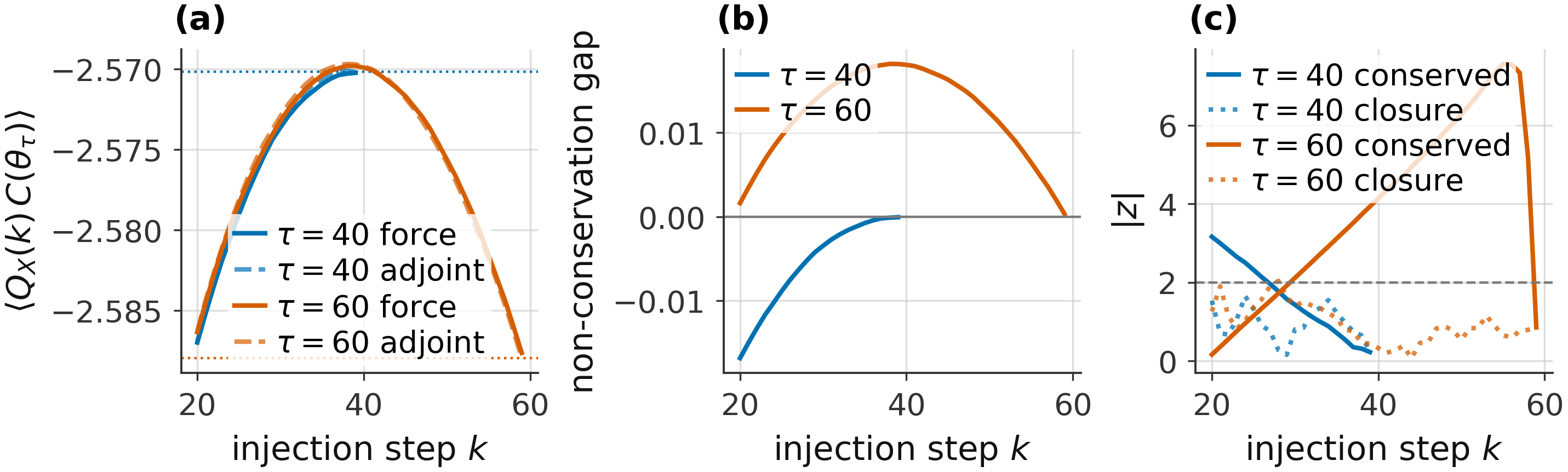}
\caption{The source-dependent \msr{} Ward current $\langle\cQ_X(k)C(\theta_\tau)\rangle$, measured by perturbing the SGD update (not the state) at injection step $k$ and propagating the response to the kick targets $\tau\in\{40,60\}$. Panel (a): the force-response and analytic-adjoint estimators (disjoint randomness) agree, and both meet the contact value (dotted) at $k=\tau-1$. Panel (b): the non-contact non-conservation gap relative to the conserved reference. Panel (c): the standardized gap $|z|$ (solid), rejecting the conserved (unbroken-symmetry) reference at up to $\NumSrcConservedZ$ standard errors, against the two estimators' closure (dotted).}
\label{fig:sm-source-response}
\end{figure*}

The measured current is shown in Figure~\ref{fig:sm-source-response}. The exact discrete identity closes per realization by construction (common-random-number telescoping to $\NumSrcCrnResid$), so the disjoint-randomness agreement between the force and adjoint estimators has the same epistemic status as the paper's other closure checks: it validates two estimators of one expectation and the genericity of a non-trivially non-conserved current. The falsifiable content is the rejection of the conserved reference above. The breaking exhibited here is the same one-step defect $D_X$ that drives the proved ordinary-observable hierarchy elsewhere in the paper---this measurement exhibits the response-field Ward current itself and its non-conservation directly, which no single-time trajectory observable can produce, closing the previously unmeasured non-contact content of the mixed identity on the linear benchmark; a nonlinear-network replication is left open.

\subsection{An exact discrete path-space Ward identity for mini-batch SGD}

This subsection works directly with finite-horizon mini-batch SGD. The formulas are exact in the standard oscillatory/distributional reading of the discrete Fourier representation.

Fix $\eta>0$, $K\in\mathbb N$, i.i.d. mini-batches $B_0,\dots,B_{K-1}$, and the update map
\begin{equation}
F_B(\theta)=\theta-\eta g(\theta,B),
\qquad
\theta_{k+1}=F_{B_k}(\theta_k).
\label{eq:sec4-disc-update-map}
\end{equation}
Let $p_0$ be a smooth initial density on $U$. For sources $\mathbf J=(J_0,\dots,J_K)$ and $\mathbf Y=(Y_0,\dots,Y_{K-1})$ define
\begin{align}
\cZ_{K,\eta}[\mathbf J,\mathbf Y]
={}&
\E_{B_{0:K-1}}\!\int \dd \theta_0\, p_0(\theta_0)
\prod_{k=0}^{K-1}\frac{\dd \hat\theta_k\,\dd \theta_{k+1}}{(2\pi)^d}
\notag\\
&\quad\times
\exp\Bigg(
\sum_{k=0}^{K-1} i\hat\theta_k^\top\big(\theta_{k+1}-F_{B_k}(\theta_k)\big)
\notag\\
&\qquad\qquad
+
\sum_{k=0}^K J_k\cdot\theta_k
+
\sum_{k=0}^{K-1} Y_k\cdot\hat\theta_k
\Bigg).
\label{eq:sec4-discrete-Z}
\end{align}
For $\varepsilon_1,\dots,\varepsilon_{K-1}$ with $\varepsilon_0=\varepsilon_K=0$, define the localized interior variation
\begin{equation}
\delta^{\mathrm{disc}}_{\varepsilon,X}\theta_k=\varepsilon_k X(\theta_k),
\qquad
1\le k\le K-1.
\label{eq:sec4-discrete-local-variation}
\end{equation}

\begin{fstatement}[Formal exact discrete Ward identity on batch-augmented path space]
\label{prop:sec4-discrete-master}
Work under the oscillatory/distributional convention for \eqref{eq:sec4-discrete-Z}, assume $X\in C^2(U;\R^d)$, and assume that the displayed first variations are legitimate in that convention. Define
\begin{equation}
\begin{gathered}
\cQ^{\eta}_{X,k+\frac12}=i\hat\theta_k^\top X(\theta_{k+1}),\\
\mathfrak b^{\eta}_{X,k}=\nabla\!\cdot X(\theta_k)+i\hat\theta_k^\top\Big(X(\theta_{k+1})-DF_{B_k}(\theta_k)X(\theta_k)\Big),
\end{gathered}
\label{eq:sec4-discrete-breaking}
\end{equation}
and
\begin{equation}
\mathfrak s^{\mathbf J}_{X,k}=J_k\cdot X(\theta_k).
\label{eq:sec4-discrete-source-insertion}
\end{equation}
Then for every observable $\cO$ and every interior test sequence $\varepsilon$,
\begin{equation}
\begin{split}
&\big\langle \delta^{\mathrm{disc}}_{\varepsilon,X}\cO\big\rangle_{\mathbf J,\mathbf Y}\\
&+
\sum_{k=1}^{K-1}\varepsilon_k
\Big\langle
\cO\Big(
\cQ^{\eta}_{X,k-\frac12}\!-\!\cQ^{\eta}_{X,k+\frac12}\!+\!\mathfrak b^{\eta}_{X,k}\!+\!\mathfrak s^{\mathbf J}_{X,k}
\Big)
\Big\rangle_{\mathbf J,\mathbf Y}
\!=0.
\end{split}
\label{eq:sec4-discrete-master}
\end{equation}
Equivalently,
\begin{equation}
\begin{split}
&\big\langle \delta^{\mathrm{disc}}_{k,X}\cO\big\rangle_{\mathbf J,\mathbf Y}\\
&+
\Big\langle
\cO\Big(
\cQ^{\eta}_{X,k-\frac12}-\cQ^{\eta}_{X,k+\frac12}+\mathfrak b^{\eta}_{X,k}+\mathfrak s^{\mathbf J}_{X,k}
\Big)
\Big\rangle_{\mathbf J,\mathbf Y}
=0
\end{split}
\label{eq:sec4-discrete-local-master}
\end{equation}
for each interior time $1\le k\le K-1$.
\end{fstatement}

\paragraph{Proof.} Apply the formal change of variables $\theta_k\mapsto\theta_k+\varepsilon_kX(\theta_k)$ for $1\le k\le K-1$ to \eqref{eq:sec4-discrete-Z}. The Jacobian contributes
\[
\prod_{k=1}^{K-1}\det\big(I+\varepsilon_k\nabla X(\theta_k)\big)
=
1+\sum_{k=1}^{K-1}\varepsilon_k\,\nabla\!\cdot X(\theta_k)+O(\varepsilon^2).
\]
The source term contributes $\sum_{k=1}^{K-1}\varepsilon_k J_k\cdot X(\theta_k)$. The constraint term gives
\begin{align*}
&\delta\big(i\hat\theta_k^\top(\theta_{k+1}-F_{B_k}(\theta_k))\big)\\
&\quad=i\hat\theta_k^\top\Big(\varepsilon_{k+1}X(\theta_{k+1})-\varepsilon_k DF_{B_k}(\theta_k)X(\theta_k)\Big),
\end{align*}
which splits into a telescoping current difference and the local defect term. Using $\varepsilon_0=\varepsilon_K=0$ yields \eqref{eq:sec4-discrete-master}, hence \eqref{eq:sec4-discrete-local-master}.

\paragraph{On-map form and the one-step defect.}
The insertion $\mathfrak b^{\eta}_{X,k}$ carries $X(\theta_{k+1})$ with $\theta_{k+1}$ off the constraint surface. On the surface $\theta_{k+1}=F_{B_k}(\theta_k)$ the bracket $X(\theta_{k+1})-DF_{B_k}(\theta_k)X(\theta_k)$ is the one-step defect $D_X^{\eta}(\theta_k,B_k)$. Substituting $X(\theta_{k+1})\to X(F_{B_k}(\theta_k))$ inside the response-field-weighted insertion is not free, however: since $i\hat\theta_k$ acts as $\partial_{\theta_{k+1}}$ on the constraint weight, a single-slice contraction against a smooth $h(\theta_{k+1})$ gives
\begin{multline}
\int\!\dd y\,\frac{\dd\hat y}{(2\pi)^d}\,h(y)\,i\hat y^\top\big[X(F)-X(y)\big]e^{i\hat y^\top(y-F)}\\
=h(F)\,\nabla\!\cdot X(F),
\label{eq:sec4-onmap-contact}
\end{multline}
with $y=\theta_{k+1}$, $F=F_{B_k}(\theta_k)$. Hence, as distributions, the off-shell insertion reduces on the constraint surface to $\mathfrak b^{\eta}_{X,k}\equiv i\hat\theta_k^\top D_X^{\eta}(\theta_k,B_k)+\nabla\!\cdot X(\theta_k)-\nabla\!\cdot X(F_{B_k}(\theta_k))$: relative to the pure defect insertion $i\hat\theta_k^\top D_X^{\eta}$ it carries the divergence contact term $\nabla\!\cdot X(\theta_k)-\nabla\!\cdot X(F_{B_k}(\theta_k))$. This vanishes whenever $\nabla\!\cdot X$ is constant, in particular for every affine generator $X(\theta)=A\theta$, which covers all generators used in the numerical tests (the rescaling generator has $\nabla\!\cdot X=0$, and the nonlinear generators $X_\beta$ of Section~\ref{suppsubsec:defect-remainder} are exercised only through the ordinary-observable defect $\Delta_X^\eta$ of Theorem~\ref{prop:sec4-markov-defect}, not through this path-space identity). For non-affine generators the contact term is retained. The load-bearing, empirically tested statement is thus the ordinary-observable hierarchy below, which carries $D_X^{\eta}$ exactly under elementary hypotheses.

\begin{fstatement}[Formal exact discrete inserted identity]
\label{cor:sec4-discrete-inserted}
Under the oscillatory/distributional convention of Formal Statement~\ref{prop:sec4-discrete-master}, set $\mathbf J=\mathbf 0$ and $\mathbf Y=\mathbf 0$. Let $H:U\to\R$ be $C^1$ and fix interior times $1\le m,k\le K-1$. Then
\begin{equation}
\begin{split}
&\delta_{km}\,\big\langle \nabla H(\theta_m)\cdot X(\theta_m)\big\rangle\\
&+
\Big\langle
H(\theta_m)
\Big(
\cQ^{\eta}_{X,k-\frac12}-\cQ^{\eta}_{X,k+\frac12}+\mathfrak b^{\eta}_{X,k}
\Big)
\Big\rangle
=0.
\end{split}
\label{eq:sec4-discrete-inserted-H}
\end{equation}
If $C$ is a Noether potential for $X$, this becomes
\begin{equation}
\begin{split}
&\delta_{km}\,\big\langle \|X(\theta_m)\|^2\big\rangle\\
&+
\Big\langle
C(\theta_m)
\Big(
\cQ^{\eta}_{X,k-\frac12}-\cQ^{\eta}_{X,k+\frac12}+\mathfrak b^{\eta}_{X,k}
\Big)
\Big\rangle
=0.
\end{split}
\label{eq:sec4-discrete-inserted-noether}
\end{equation}
\end{fstatement}

\paragraph{Proof.} Apply \eqref{eq:sec4-discrete-local-master} formally with $\mathbf J=\mathbf Y=0$ and $\cO=H(\theta_m)$. Since only $\theta_m$ varies,
\[
\delta^{\mathrm{disc}}_{k,X}H(\theta_m)=\delta_{km}\,\nabla H(\theta_m)\cdot X(\theta_m).
\]
Substitution gives \eqref{eq:sec4-discrete-inserted-H}. The Noether case follows from $\nabla C=X$.

\subsection{Exact averaged response-only hierarchy}

Integrating out the i.i.d. mini-batches yields an exact response-only representation on $(\theta,\hat\theta)$ path space.

\begin{defn}[Exact one-step characteristic kernel and local log-cumulant]
\label{def:sec4-discrete-cumulant-kernel}
Define
\begin{equation}
M_\eta(\theta,\hat\theta)=\E_B\exp\big(i\eta\,\hat\theta^\top g(\theta,B)\big).
\label{eq:sec4-discrete-characteristic-kernel}
\end{equation}
Whenever $M_\eta(\theta,\hat\theta)\neq 0$ on an open set and a branch of the logarithm is fixed there, write
\begin{equation}
\Psi_\eta(\theta,\hat\theta)=\log M_\eta(\theta,\hat\theta).
\label{eq:sec4-discrete-cumulant-kernel}
\end{equation}
\end{defn}

\begin{fstatement}[Formal exact response-only discrete generating functional]
\label{prop:sec4-discrete-averaged-representation}
Under the oscillatory/distributional convention of Formal Statement~\ref{prop:sec4-discrete-master}, the generating functional \eqref{eq:sec4-discrete-Z} admits the exact representation
\begin{align}
\cZ_{K,\eta}[\mathbf J,\mathbf Y]
={}&
\int \dd \theta_0\, p_0(\theta_0)
\prod_{k=0}^{K-1}\frac{\dd \hat\theta_k\,\dd \theta_{k+1}}{(2\pi)^d}
\notag\\
&\quad\times
\prod_{k=0}^{K-1} M_\eta(\theta_k,\hat\theta_k)
\notag\\
&\quad\times
\exp\Bigg(
\sum_{k=0}^{K-1} i\hat\theta_k^\top(\theta_{k+1}-\theta_k)
\notag\\
&\qquad\qquad
+
\sum_{k=0}^K J_k\cdot\theta_k
+
\sum_{k=0}^{K-1} Y_k\cdot\hat\theta_k
\Bigg).
\label{eq:sec4-discrete-averaged-Z}
\end{align}
On any open set where $M_\eta\neq 0$ and a branch of $\Psi_\eta$ is fixed, this is equivalently
\begin{align}
\cZ_{K,\eta}[\mathbf J,\mathbf Y]
={}&
\int \dd \theta_0\, p_0(\theta_0)
\prod_{k=0}^{K-1}\frac{\dd \hat\theta_k\,\dd \theta_{k+1}}{(2\pi)^d}
\notag\\
&\times
\exp\!\Bigg(
\sum_{k=0}^{K-1}\Big[i\hat\theta_k^\top(\theta_{k+1}\!-\!\theta_k)\!+\!\Psi_\eta(\theta_k,\hat\theta_k)\Big]
\notag\\
&\qquad\qquad
+
\sum_{k=0}^K J_k\cdot\theta_k
+
\sum_{k=0}^{K-1} Y_k\cdot\hat\theta_k
\Bigg).
\label{eq:sec4-discrete-averaged-Z-log}
\end{align}
\end{fstatement}

\paragraph{Proof.} In \eqref{eq:sec4-discrete-Z} the batch dependence appears only through
\[
\exp\Big(i\eta\sum_{k=0}^{K-1}\hat\theta_k^\top g(\theta_k,B_k)\Big).
\]
Because the batches are i.i.d., the expectation factorizes:
\begin{align*}
&\E_{B_{0:K-1}}\exp\Big(i\eta\sum_{k=0}^{K-1}\hat\theta_k^\top g(\theta_k,B_k)\Big)\\
&\quad=
\prod_{k=0}^{K-1}\E_B\exp\big(i\eta\hat\theta_k^\top g(\theta_k,B)\big)
=
\prod_{k=0}^{K-1}M_\eta(\theta_k,\hat\theta_k).
\end{align*}
Substituting this into \eqref{eq:sec4-discrete-Z} gives \eqref{eq:sec4-discrete-averaged-Z}. The local log form follows on any chart where $M_\eta\neq 0$.

\begin{defn}[Response-only discrete current and defect]
\label{def:sec4-discrete-averaged-defect}
For each interior time $1\le k\le K-1$ define
\begin{equation}
\widetilde{\cQ}^{\eta,-}_{X,k}=i\hat\theta_{k-1}^\top X(\theta_k),
\qquad
\widetilde{\cQ}^{\eta,+}_{X,k}=i\hat\theta_k^\top X(\theta_k),
\label{eq:sec4-discrete-averaged-currents}
\end{equation}
and
\begin{equation}
\widetilde{\mathfrak b}^{\eta}_{X,k}
=
\nabla\!\cdot X(\theta_k)
+
X(\theta_k)\cdot \nabla_\theta \Psi_\eta(\theta_k,\hat\theta_k).
\label{eq:sec4-discrete-averaged-defect}
\end{equation}
\end{defn}

\begin{fstatement}[Formal exact averaged discrete Ward identity]
\label{prop:sec4-discrete-averaged-master}
On any open set where $\Psi_\eta$ is defined, for every observable $\cO$ and every interior test sequence $\varepsilon$,
\begin{equation}
\begin{split}
&\big\langle \delta^{\mathrm{disc}}_{\varepsilon,X}\cO \big\rangle_{\mathbf J,\mathbf Y}\\
&+
\sum_{k=1}^{K-1}\varepsilon_k
\Big\langle
\cO\Big(
\widetilde{\cQ}^{\eta,-}_{X,k}-\widetilde{\cQ}^{\eta,+}_{X,k}+\widetilde{\mathfrak b}^{\eta}_{X,k}+\mathfrak s^{\mathbf J}_{X,k}
\Big)
\Big\rangle_{\mathbf J,\mathbf Y}
=0.
\end{split}
\label{eq:sec4-discrete-averaged-master}
\end{equation}
Equivalently,
\begin{equation}
\big\langle \delta^{\mathrm{disc}}_{k,X}\cO \big\rangle_{\mathbf J,\mathbf Y}
+
\Big\langle
\cO\Big(
\widetilde{\cQ}^{\eta,-}_{X,k}-\widetilde{\cQ}^{\eta,+}_{X,k}+\widetilde{\mathfrak b}^{\eta}_{X,k}+\mathfrak s^{\mathbf J}_{X,k}
\Big)
\Big\rangle_{\mathbf J,\mathbf Y}
=0
\label{eq:sec4-discrete-averaged-local-master}
\end{equation}
for each interior time $1\le k\le K-1$.
\end{fstatement}

\paragraph{Proof.} Apply the change of variables $\theta_k\mapsto\theta_k+\varepsilon_kX(\theta_k)$ to \eqref{eq:sec4-discrete-averaged-Z-log}. The Jacobian contributes $\sum_{k=1}^{K-1}\varepsilon_k\nabla\!\cdot X(\theta_k)$. The kinetic term contributes
\[
\sum_{k=1}^{K-1}\varepsilon_k\big(i\hat\theta_{k-1}^\top X(\theta_k)-i\hat\theta_k^\top X(\theta_k)\big),
\]
while the local log kernel contributes $\sum_{k=1}^{K-1}\varepsilon_k X(\theta_k)\cdot\nabla_\theta\Psi_\eta(\theta_k,\hat\theta_k)$ and the source term contributes $\sum_{k=1}^{K-1}\varepsilon_k J_k\cdot X(\theta_k)$. Collecting these terms with the observable variation gives \eqref{eq:sec4-discrete-averaged-master}, hence \eqref{eq:sec4-discrete-averaged-local-master}.

\begin{fstatement}[Formal exact averaged inserted identity]
\label{cor:sec4-discrete-averaged-inserted}
Under the local log-cumulant convention of Formal Statement~\ref{prop:sec4-discrete-averaged-master}, set $\mathbf J=\mathbf 0$ and $\mathbf Y=\mathbf 0$. Let $H:U\to\R$ be $C^1$ and fix interior times $1\le m,k\le K-1$. Then
\begin{equation}
\begin{split}
&\delta_{km}\,\big\langle \nabla H(\theta_m)\cdot X(\theta_m)\big\rangle\\
&+
\Big\langle
H(\theta_m)
\Big(
\widetilde{\cQ}^{\eta,-}_{X,k}-\widetilde{\cQ}^{\eta,+}_{X,k}+\widetilde{\mathfrak b}^{\eta}_{X,k}
\Big)
\Big\rangle
=0.
\end{split}
\label{eq:sec4-discrete-averaged-inserted-H}
\end{equation}
If $C$ is a Noether potential for $X$, this becomes
\begin{equation}
\delta_{km}\,\big\langle \|X(\theta_m)\|^2\big\rangle
+
\Big\langle
C(\theta_m)
\Big(
\widetilde{\cQ}^{\eta,-}_{X,k}-\widetilde{\cQ}^{\eta,+}_{X,k}+\widetilde{\mathfrak b}^{\eta}_{X,k}
\Big)
\Big\rangle
=0.
\label{eq:sec4-discrete-averaged-inserted-noether}
\end{equation}
\end{fstatement}

\paragraph{Proof.} Apply \eqref{eq:sec4-discrete-averaged-local-master} formally with $\mathbf J=\mathbf Y=0$ and $\cO=H(\theta_m)$. Since only $\theta_m$ varies,
\[
\delta^{\mathrm{disc}}_{k,X}H(\theta_m)=\delta_{km}\,\nabla H(\theta_m)\cdot X(\theta_m).
\]
Substitution gives \eqref{eq:sec4-discrete-averaged-inserted-H}. The Noether case follows from $\nabla C=X$.

\begin{lem}[Local cumulant expansion of the exact averaged hierarchy]
\label{prop:sec4-discrete-cumulant-expansion}
Fix $(\theta,\hat\theta)$ and assume that there exists $R_{\theta,\hat\theta}>|\eta|$ such that
\begin{equation}
M_{\theta,\hat\theta}(\lambda)
=
\E_B\exp\big(\lambda\,\hat\theta^\top g(\theta,B)\big)
\end{equation}
is nonvanishing and analytic on $|\lambda|<R_{\theta,\hat\theta}$. Define
\begin{equation}
\Lambda_{\theta,\hat\theta}(\lambda)=\log M_{\theta,\hat\theta}(\lambda),
\label{eq:sec4-scalar-cgf}
\end{equation}
and let $\kappa_n(\theta,\hat\theta)$ denote the $n$th scalar cumulant of $\hat\theta^\top g(\theta,B)$. Then
\begin{equation}
\Psi_\eta(\theta,\hat\theta)
=
\sum_{n=1}^{\infty}\frac{(i\eta)^n}{n!}\,\kappa_n(\theta,\hat\theta),
\label{eq:sec4-cumulant-series}
\end{equation}
and therefore
\begin{equation}
\widetilde{\mathfrak b}^{\eta}_{X,k}
=
\nabla\!\cdot X(\theta_k)
+
\sum_{n=1}^{\infty}\frac{(i\eta)^n}{n!}
X(\theta_k)\cdot\nabla_\theta \kappa_n(\theta_k,\hat\theta_k).
\label{eq:sec4-discrete-averaged-defect-series}
\end{equation}
In particular, writing $\bar g(\theta)=\E_B g(\theta,B)$ and $\Sigma_g(\theta)=\Cov_B(g(\theta,B))$,
\begin{equation}
\begin{split}
\widetilde{\mathfrak b}^{\eta}_{X,k}
={}&
\nabla\!\cdot X(\theta_k)
+
 i\eta\,\hat\theta_k^\top \nabla \bar g(\theta_k)X(\theta_k)\\
&-
 \frac{\eta^2}{2}
 X(\theta_k)\cdot\nabla_\theta\big(\hat\theta_k^\top\Sigma_g(\theta_k)\hat\theta_k\big)
+
O(\eta^3)
\end{split}
\label{eq:sec4-discrete-averaged-defect-leading}
\end{equation}
whenever the third cumulant term is finite, on the zero-free chart where $M_{\theta,\hat\theta}$ is analytic with analyticity radius locally uniform in $\theta$, so that the $\theta$-gradient may be taken termwise.
\end{lem}

\paragraph{Proof.} By construction $\Psi_\eta(\theta,\hat\theta)=\Lambda_{\theta,\hat\theta}(i\eta)$ on the chosen chart. Analyticity gives the Taylor expansion \eqref{eq:sec4-cumulant-series}. Termwise differentiation gives \eqref{eq:sec4-discrete-averaged-defect-series}. The first two cumulants are $\kappa_1(\theta,\hat\theta)=\hat\theta^\top\bar g(\theta)$ and $\kappa_2(\theta,\hat\theta)=\hat\theta^\top\Sigma_g(\theta)\hat\theta$, which yield \eqref{eq:sec4-discrete-averaged-defect-leading}.

\begin{lem}[Small-step expansion of the one-step symmetry defect]
\label{prop:sec4-discrete-small-step}
Assume in addition that $X\in C^2(U;\R^d)$ and that each batch gradient field $g_B$ is $C^1$. Then
\begin{equation}
X\big(F_B(\theta)\big)-DF_B(\theta)X(\theta)
=
\eta\,[X,g_B](\theta)
+
R^{\eta}_{X,B}(\theta),
\label{eq:sec4-discrete-defect-expansion}
\end{equation}
where
\begin{equation}
\|R^{\eta}_{X,B}(\theta)\|
\le
\frac{\eta^2}{2}
\sup_{0\le s\le 1}\big\|\nabla^2 X\big(\theta-s\eta g_B(\theta)\big)\big\|\,\|g_B(\theta)\|^2.
\label{eq:sec4-discrete-defect-remainder}
\end{equation}
Consequently,
\begin{equation}
\begin{split}
\mathfrak b^{\eta}_{X,k}
\equiv{}&
\nabla\!\cdot X(\theta_k)-\nabla\!\cdot X(F_{B_k}(\theta_k))\\
&+
 i\eta\hat\theta_k^\top [X,g_{B_k}](\theta_k)
+
 i\hat\theta_k^\top R^{\eta}_{X,B_k}(\theta_k).
\end{split}
\label{eq:sec4-discrete-breaking-expanded}
\end{equation}
\end{lem}

\paragraph{Proof.} Since $F_B(\theta)=\theta-\eta g_B(\theta)$, $DF_B(\theta)=I-\eta\nabla g_B(\theta)$. A second-order Taylor expansion of $X$ along $\theta-s\eta g_B(\theta)$ gives
\[
X\big(F_B(\theta)\big)=X(\theta)-\eta\nabla X(\theta)g_B(\theta)+R^{\eta}_{X,B}(\theta),
\]
with remainder bounded by \eqref{eq:sec4-discrete-defect-remainder}. Subtracting $DF_B(\theta)X(\theta)=X(\theta)-\eta\nabla g_B(\theta)X(\theta)$ gives $\eta(\nabla g_B\,X-\nabla X\,g_B)=\eta[X,g_B]$ up to the remainder, that is, \eqref{eq:sec4-discrete-defect-expansion}, and substitution into \eqref{eq:sec4-discrete-breaking}, with the on-map contraction \eqref{eq:sec4-onmap-contact} supplying the $-\nabla\!\cdot X(F_{B_k}(\theta_k))$ contact term, gives \eqref{eq:sec4-discrete-breaking-expanded}.

\begin{prop}[Even-order structure of per-sample-orthogonal channels]
\label{prop:sec4-even-order}
Let $u_1,\dots,u_m$ be quadratic invariants with the per-sample orthogonality $\nabla u_j(\theta)\cdot\nabla\ell(\theta,z)=0$ for every sample $z$ (as holds for the per-neuron rescaling invariants of every benchmark in this paper), and let $C=\sum_j\varphi_j(u_j)$ with $\varphi_j\in C^\infty$. Then for one SGD step $\theta'=\theta-\eta\,\bar g_B$ with any mini-batch $B$,
\begin{equation}
u_j(\theta')
=u_j(\theta)+\eta^2\,\kappa_j(\theta,B),
\qquad
\kappa_j=\tfrac12\,\bar g_B^\top\nabla^2u_j\,\bar g_B,
\label{eq:sec4-even-order-u}
\end{equation}
exactly: the invariant moves by an exactly-$O(\eta^2)$ amount, so $\Delta C$ is a function of $\eta^2$ alone---its odd-order Taylor coefficients vanish---and the normalized drift $\Delta C/\eta$ therefore contains only odd powers of $\eta$, with vanishing $O(\eta^2)$ coefficient, so its first correction beyond $O(\eta)$ is $O(\eta^3)$. In particular the exact conditional drift agrees with the second-order continuum prediction---the implicit-regularization correction plus the diffusion noise term---through $O(\eta^2)$, and for quartic $\varphi_j(u)=\tfrac{u}{2}+\tfrac{\beta}{8}u^2$ the exact law has precisely two terms,
\begin{equation}
\frac{1}{\eta}\,\E\big[\Delta C\mid\theta\big]
=\eta\sum_j\E_B\big[\kappa_j\,\varphi_j'(u_j)\big]
+\eta^{3}\,\frac{\beta}{8}\sum_j\E_B\big[\kappa_j^2\big],
\label{eq:sec4-even-order-drift}
\end{equation}
the second being the exact discreteness correction beyond the second-order continuum level.
\end{prop}

\paragraph{Proof.} Since $u_j$ is quadratic, $u_j(\theta-\eta\bar g)=u_j(\theta)-\eta\,\nabla u_j\cdot\bar g+\tfrac{\eta^2}{2}\bar g^\top\nabla^2u_j\,\bar g$ with no remainder. Averaging the per-sample orthogonality over the batch gives $\nabla u_j\cdot\bar g_B=0$ for every realized batch, which is \eqref{eq:sec4-even-order-u}. Hence $\Delta C=\sum_j[\varphi_j(u_j+\eta^2\kappa_j)-\varphi_j(u_j)]$ depends on $\eta$ only through $\eta^2\kappa_j$; expanding $\varphi_j$ (exactly, for polynomial $\varphi_j$) and taking the batch expectation gives \eqref{eq:sec4-even-order-drift} for the quartic case, whose $O(\eta)$ term is the batch expectation of the second-order continuum drift and whose $O(\eta^3)$ term is the stated correction. For the rescaling invariants, $\kappa_j$ reduces per coordinate (or per neuron) to $\bar g_{a,j}^2-\bar g_{b,j}^2$.

\paragraph{Field dictionary between the discrete and continuum layers.}
Matching the discrete kinetic weight $\exp(i\hat\theta_k^\top(\theta_{k+1}-\theta_k))$ to the continuum weight $\exp(-\hat\theta_t^\top\dot\theta_t\,\dd t)$ gives the identification $i\hat\theta_k \leftrightarrow -\hat\theta_t$ together with $\eta\leftrightarrow\dd t$ and $\bar g\leftrightarrow\nabla L$. Under this dictionary, the batch average of the expanded defect term in \eqref{eq:sec4-discrete-breaking-expanded}, $i\eta\hat\theta_k^\top[X,\bar g]$, maps to $-\hat\theta_t^\top[X,\nabla L]\,\dd t$ and reproduces the drift part of the diffusion breaking density \eqref{eq:sec3-diff-breaking-density}. The $n=2$ cumulant term of \eqref{eq:sec4-discrete-averaged-defect-leading} maps to the transport part $X\cdot\nabla\Sigma$ of $\sigma^2\hat\theta^\top(\cL_X\Sigma)\hat\theta$ under $\sigma^2\Sigma=(\eta/2)\Sigma_g$. The remaining pieces $-\nabla X\,\Sigma-\Sigma\,\nabla X^\top$ of the Lie derivative originate in the continuum from the cotangent-lift variation of $\hat\theta$. The theta-only discrete variation omits that variation, and the discrete Jacobian term $\nabla\cdot X$ correspondingly has a distinct convention status in the It\^o setting, where $\mathfrak b_X^{\mathrm{Jac}}\equiv 0$ by \eqref{eq:sec3-jac-ito-zero}. The two breaking densities therefore agree in their drift parts, with remaining bookkeeping terms attached to the choice of variation and cancelled inside the respective identities.

\subsection{A closed ordinary-observable hierarchy via the SGD Markov operator}

A closed consequence also exists entirely on ordinary observables of the SGD chain. Define the one-step Markov operator
\begin{equation}
(T_\eta H)(\theta)=\E_B\,H(F_B(\theta))
\label{eq:sec4-markov-operator}
\end{equation}
for every smooth test function $H:U\to\R$, and write
\begin{equation}
\cL_X H = X\cdot \nabla H
\label{eq:sec4-generator-ordinary}
\end{equation}
for the first-order differential operator generated by the symmetry field $X$.

\begin{thm}[Exact one-step symmetry-defect operator on ordinary observables]
\label{prop:sec4-markov-defect}
Under the standing assumptions stated above for ordinary-observable finite-step identities, assume that $H\in C^1(U)$, that $g_B\in C^1(U;\R^d)$ for every batch $B$, and that the dominated-differentiation envelope holds for the map $\theta\mapsto H(F_B(\theta))$. Define
\begin{equation}
(\Delta^\eta_X H)(\theta)
=
(\cL_X T_\eta H)(\theta)- (T_\eta\cL_X H)(\theta).
\label{eq:sec4-markov-defect-definition}
\end{equation}
Then
\begin{multline}
(\Delta^\eta_X H)(\theta)
=\\
-\E_B\Big[
\big(X(F_B(\theta))-DF_B(\theta)X(\theta)\big)\cdot \nabla H(F_B(\theta))
\Big].
\label{eq:sec4-markov-defect-exact}
\end{multline}
In particular, the exact ordinary-observable defect is governed by the same one-step symmetry defect that appears in Proposition~\ref{prop:sec4-discrete-master}.
\end{thm}

\paragraph{Proof.} By the chain rule and the standing dominated-differentiation assumption,
\begin{equation}
\begin{split}
(\cL_X T_\eta H)(\theta)
&=
X(\theta)\cdot \nabla_\theta \E_B H(F_B(\theta))\\
&=
\E_B\big[\nabla H(F_B(\theta))\cdot DF_B(\theta)X(\theta)\big].
\end{split}
\end{equation}
On the other hand,
\begin{equation}
\begin{split}
(T_\eta\cL_X H)(\theta)
&=
\E_B\big[(X\cdot \nabla H)(F_B(\theta))\big]\\
&=
\E_B\big[X(F_B(\theta))\cdot \nabla H(F_B(\theta))\big].
\end{split}
\end{equation}
Subtracting the two expressions gives \eqref{eq:sec4-markov-defect-exact}.

\begin{cor}[Exact discrete hierarchy on ordinary observables]
\label{cor:sec4-markov-hierarchy}
Assume that Theorem~\ref{prop:sec4-markov-defect} applies to $H$ and to each iterate $T_\eta^rH$ for $r\le m-1$, that is, $T_\eta^rH\in C^1(U)$ with the envelope \eqref{eq:sec3-envelope} holding for $T_\eta^rH$ in place of $H$. Then for every integer $m\ge 1$ and every such $H\in C^1(U)$,
\begin{equation}
[\cL_X,T_\eta^m]H
=
\sum_{r=0}^{m-1} T_\eta^r\,\Delta^\eta_X\,T_\eta^{m-1-r}H.
\label{eq:sec4-markov-hierarchy}
\end{equation}
Equivalently, for any initial law $\mu_0$ and any terminal observable $H$,
\begin{multline}
\mu_0\big((\cL_X T_\eta^m)H\big)-\mu_0\big(T_\eta^m\cL_X H\big)
=\\
\sum_{r=0}^{m-1}\mu_0\big(T_\eta^r\,\Delta^\eta_X\,T_\eta^{m-1-r}H\big).
\label{eq:sec4-markov-hierarchy-expectation}
\end{multline}
\end{cor}

\paragraph{Proof.} The operator identity
\begin{equation}
[A,B^m]=\sum_{r=0}^{m-1}B^r[A,B]B^{m-1-r}
\end{equation}
holds for any linear operators $A$ and $B$ for which the compositions are defined. Applying it with $A=\cL_X$, $B=T_\eta$, and $[A,B]=\Delta^\eta_X$ gives \eqref{eq:sec4-markov-hierarchy}. Equation \eqref{eq:sec4-markov-hierarchy-expectation} follows by acting on the initial law $\mu_0$ from the left.

\begin{cor}[Exact discrete Noether-potential identity on ordinary observables]
\label{cor:sec4-markov-noether}
Assume in addition that $C$ is a Noether potential for $X$, so that $\nabla C=X$. Then
\begin{equation}
(\cL_X T_\eta C)(\theta)
=
(T_\eta\|X\|^2)(\theta)
+
(\Delta^\eta_X C)(\theta),
\label{eq:sec4-markov-noether-one-step}
\end{equation}
and hence, for every $m\ge 1$,
\begin{equation}
(\cL_X T_\eta^m C)
=
T_\eta^m\|X\|^2
+
\sum_{r=0}^{m-1} T_\eta^r\,\Delta^\eta_X\,T_\eta^{m-1-r}C.
\label{eq:sec4-markov-noether-mstep}
\end{equation}
For $m=1$, \eqref{eq:sec4-markov-noether-one-step} can be written explicitly as
\begin{multline}
(\cL_X T_\eta C)(\theta)- (T_\eta\|X\|^2)(\theta)
=\\
-\E_B\Big[
\big(X(F_B(\theta))-DF_B(\theta)X(\theta)\big)\cdot X(F_B(\theta))
\Big].
\label{eq:sec4-markov-noether-explicit}
\end{multline}
\end{cor}

\paragraph{Proof.} Since $\cL_X C = X\cdot \nabla C = \|X\|^2$, equation \eqref{eq:sec4-markov-noether-one-step} is just the definition of $\Delta_X^\eta$ applied to $H=C$. Equation \eqref{eq:sec4-markov-noether-mstep} follows by setting $H=C$ in Corollary~\ref{cor:sec4-markov-hierarchy}. The explicit formula \eqref{eq:sec4-markov-noether-explicit} is obtained by combining \eqref{eq:sec4-markov-noether-one-step} with Theorem~\ref{prop:sec4-markov-defect}.

For the ordinary-observable layer, the quantity
\begin{multline}
\delta^{(m)}_{X,H}(\mu_0):=\mu_0((\cL_X T_\eta^m)H)-\mu_0(T_\eta^m\cL_X H)\\
-\sum_{r=0}^{m-1}\mu_0(T_\eta^r\,\Delta_X^\eta\,T_\eta^{m-1-r}H)
\label{eq:sec4-observable-defect-test}
\end{multline}
vanishes identically by Corollary~\ref{cor:sec4-markov-hierarchy}, and the underlying one-step identity even holds for each batch realization. A numerical evaluation of \eqref{eq:sec4-observable-defect-test} therefore validates estimators and implementations. Two estimator designs make such a validation informative. First, the two sides can be estimated with disjoint randomness and structurally different estimators, so that agreement is a statistical event with a predictable error scale. Second, replacing $\Delta_X^\eta$ by its leading expansion $-\eta\,\E_B\big[[X,g_B]\cdot\nabla H(F_B)\big]$ turns \eqref{eq:sec4-observable-defect-test} into a quantity with a definite step-size scaling that separates the reported defect formula from an opposite-sign alternative. Both designs are used in main-text Section~\ref{sec:main-numerics}.

\section{Numerical protocols and estimators}
\label{suppsec:numerical-details}

This section records the benchmark, the protocols, and the estimator constructions for the tests of main-text Section~\ref{sec:main-numerics}. Statistical calibration is performed within lane, by the procedure listed for each comparison in Table~\ref{tab:sm-confirmatory}: sign-flip permutation over seeds where a seed ensemble carries the statistic, inverse-variance combination across probes per $\eta$ for the one-step exactness lane, and disjoint-stream ensemble mean/SEM for the source-response current. No inference pools statistics across lanes, and headline claims rest on the within-lane values.

\subsection{Consolidated confirmatory statistics}
\label{suppsubsec:confirmatory-table}

Table~\ref{tab:sm-confirmatory} collects every confirmatory (falsifiable) comparison reported in the paper in one place, with its seed count, calibration method, and outcome; estimator-calibration checks that hold per realization by construction (e.g.\ common-random-number closure residuals) are excluded, since they validate implementation. All values reproduce macros defined elsewhere in this supplement and the main text; this table adds no new numbers.

\begin{table*}[t]
\centering
\footnotesize
\setlength{\tabcolsep}{4.5pt}
\begin{tabular}{p{3.5cm}p{1.5cm}p{3.1cm}p{7.3cm}}
\toprule
Comparison & Sampling unit / N & Calibration & Outcome \\
\midrule
Bridge per-seed wins, linear (main-text Fig.~\ref{fig:sec5-discrete-bridge}) & $\NumBridgeSeedTotal$ & Wilson $95\%$ CI on win count & full prediction wins $\NumBridgeSeedFullWins/\NumBridgeSeedTotal$, CI $\NumBridgeSeedFullWinsCI$ \\
Multi-step closure vs.\ conserved reference, linear (Suppl.\ Fig.~\ref{fig:sm-response-closure}) & $\NumClosureEnsemble$ & sign-flip permutation over seeds & closure $|z|\le\NumClosureMaxAbsZ$; conserved reference rejected at $|z|$ up to $\NumClosureConservedZMax$ ($p\NumClosureConservedPermP$) \\
Multi-step closure vs.\ conserved reference, ReLU (Suppl.\ Sec.~\ref{suppsec:nonlinear-validation}) & $\NumMlpClosureEnsemble$ & sign-flip permutation over seeds & closure $|z|\le\NumMlpClosureMaxAbsZ$ ($p=\NumMlpClosureMaxZPermP$); conserved reference rejected at $|z|=\NumMlpClosureConservedZEarly$ ($p\NumMlpClosureConservedPermP$) \\
Step-size scan, sign test (main-text Fig.~\ref{fig:sec5-observable-defect}c) & $10$ etas & fitted-slope sign comparison & reported-sign slope $\NumEtaSlopeCorrect$ vs.\ opposite-sign slope $\NumEtaSlopeWrong$, ratio $\NumEtaWrongOverCorrectBase\times$ at the training step size \\
One-step exactness test, quartic channel (main-text Sec.~\ref{subsec:main-exactness}) & $\NumExactOneStepSeeds$ states $\times\NumExactProbes$ probes & combined $|z|$ per $\eta$ & second-order level rejected from $\eta=\NumExactEtaResolved$, combined $|z|$ up to $\NumExactZSecondMax$ at $\eta=\NumExactEtaMax$; exact law $|z|\le\NumExactZExactMaxAbs$ throughout \\
Fashion-MNIST bridge per-seed wins (main-text Sec.~\ref{subsec:main-realdata}) & $\NumFashionEnsemble$ & Wilson $95\%$ CI on win count & full prediction wins $\NumFashionSeedFullWins/\NumFashionEnsemble$, CI $\NumFashionSeedFullWinsCI$; observed net drift null ($|t|=\NumFashionObsEndT$) vs.\ noise-only resolved ($|t|=\NumFashionNoiseEndT$) \\
Fashion-MNIST epoch-shuffle bridge per-seed wins (Suppl.\ Sec.~\ref{suppsubsec:epoch-shuffle}) & $\NumShuffleEnsemble$ & Wilson $95\%$ CI on win count & full prediction wins $\NumShuffleSeedFullWins/\NumShuffleEnsemble$, CI $\NumShuffleSeedFullWinsCI$ \\
CIFAR-10 bridge per-seed wins, $C_1$/$C_2$ (Suppl.\ Sec.~\ref{suppsec:cifar-validation}) & $\NumCifarEnsemble$ & Wilson $95\%$ CI ($C_1$) & $C_1$: $\NumCifarCOneWins/\NumCifarEnsemble$, CI $\NumCifarCOneWinsCI$; $C_2$: $\NumCifarCTwoWins/\NumCifarEnsemble$ \\
Multi-step closure vs.\ conserved reference, Fashion-MNIST (Suppl.\ Sec.~\ref{suppsubsec:fashion-response-closure}) & $\NumFashionClosureEnsemble$ & sign-flip permutation over seeds & closure $|z|\le\NumFashionClosureMaxAbsZ$ ($p=\NumFashionClosureMaxZPermP$); conserved reference rejected at $|z|$ up to $\NumFashionClosureConservedZEarly$ ($p\NumFashionClosureConservedPermP$) \\
Source-response current vs.\ conserved reference (Suppl.\ Sec.~\ref{suppsubsec:source-response-current}) & $\NumSrcEnsemble$ & disjoint-stream ensemble mean/SEM $z$ & force-vs-adjoint closure $|z|\le\NumSrcClosureZ$; conserved reference rejected at $|z|$ up to $\NumSrcConservedZ$ \\
\bottomrule
\end{tabular}
\caption{Consolidated confirmatory-statistics table. Every row is a comparison against a defect-free or opposite-sign alternative that the data could in principle reject, with the sampling unit and count it is computed over and the calibration procedure used; all entries cite macros defined elsewhere in the paper.}
\label{tab:sm-confirmatory}
\end{table*}

\subsection{Benchmark and protocol parameters}

The benchmark is the diagonal two-block linear model with per-sample loss $\ell(a,b;x,y)=\tfrac12(x^\top(a\odot b)-y)^2$, parameters $\theta=(a,b)$ with $a,b\in\R^{32}$, rescaling symmetry $(a,b)\mapsto(e^\rho a,e^{-\rho}b)$, generator $X(a,b)=(a,-b)$, and Noether potential $C=\tfrac12(\|a\|^2-\|b\|^2)$. Two-block linear models of this type are standard in analyses of layerwise alignment and balance \citep{ji2018align}. Inputs are standard Gaussian, targets are generated by a fixed teacher, and mini-batches are drawn i.i.d.\ with replacement, matching the i.i.d.-batch assumption of the theory. Table~\ref{tab:sm-protocols} lists the protocol parameters of all experiments. Each run stores its configuration and derived summary statistics alongside the data.

\begin{table*}[t]
\centering
\small
\setlength{\tabcolsep}{4.5pt}
\begin{tabular}{lcccccc}
\toprule
Experiment & block dim & train size & steps & batch & $\eta$ & ensemble \\
\midrule
Bridge (main-text Fig.~\ref{fig:sec5-discrete-bridge}) & 32 & 4096 & 220 & 64 & 0.025 & 100 \\
Kick response (Fig.~\ref{fig:sm-mixed-response}) & 32 & 4096 & 180 & 64 & 0.025 & 20 \\
Response closure (Fig.~\ref{fig:sm-response-closure}) & 32 & 4096 & 180 & 64 & 0.025 & 16 \\
Defect closure (main-text Fig.~\ref{fig:sec5-observable-defect}) & 32 & 4096 & 180 & 64 & 0.025 & 10 \\
Remainder scan (Fig.~\ref{fig:sm-defect-remainder}) & 32 & 4096 & 180 & 64 & grid & 10 \\
Restoring (Fig.~\ref{fig:sm-balance-selection}) & 32 & 4096 & 720 & 16 & 0.025 & 12 \\
Control (Table~\ref{tab:sec6-dwc-summary}) & 32 & 4096 & 640 & 32 & 0.025 & 12 \\
Scale geometry (Sec.~\ref{suppsec:scale-specialization}) & 48 & 4096 & 960 & 24 & 0.045 & 64 \\
\bottomrule
\end{tabular}
\caption{Protocol parameters. Block dim is the dimension of each of the two parameter blocks, so the total parameter count is twice this value. Initialization scales are $0.20$ for the diagonal-benchmark experiments and $0.18$ for the scale-geometry runs. The kick sizes, orbit offsets, checkpoint grids, and sweep grids are given in the text.}
\label{tab:sm-protocols}
\end{table*}

\subsection{Bridge estimators}

The observed drift is $\Delta C_k/\eta$ along stored trajectories. The full prediction evaluates, at each visited $\theta_k$, the exact conditional expectation
\begin{equation}
\begin{split}
\frac{1}{\eta}\,\E\big[\Delta C_k\mid\theta_k\big]
={}&\frac{\eta}{2}\big(\|\nabla_aL\|^2-\|\nabla_bL\|^2\big)\\
&+\frac{\eta}{2S}\big(\tr\Sigma_{aa}-\tr\Sigma_{bb}\big),
\end{split}
\label{eq:sm-bridge-exact}
\end{equation}
which is exact for this model because the per-sample gradient is orthogonal to the symmetry tangent, $\theta^\top A\,g=0$ for every sample, so the $O(\eta)$ term of $\Delta C_k$ vanishes identically per batch and the remaining term is quadratic. The covariance traces use the population normalization $1/n$ over the training set, which is the exact law for sampling with replacement. The noise-only diffusion prediction keeps only the second term of \eqref{eq:sm-bridge-exact}. Because \eqref{eq:sm-bridge-exact} is exact, the raw-step residual between observed and predicted drift measures mini-batch sampling noise, and the informative comparisons are the two prediction levels and the ensemble-level cumulative agreement.

\subsection{Kick-response estimators}

At each kick step $k_0$ the stored state is displaced along the exact orbit by $\pm h$, and the response is the common-random-number central difference of the propagated Noether potential over a window of subsequent steps. The same-time value is measured before any SGD step, so it equals $\|X(\theta_{k_0})\|^2$ plus the deterministic truncation $\tfrac{2}{3}h^2\|X(\theta_{k_0})\|^2+O(h^4)$ per realization. The kick-size sweep verifies this truncation law. The lagged window carries the dynamical response.

\begin{figure*}[t]
\centering
\includegraphics[width=\textwidth]{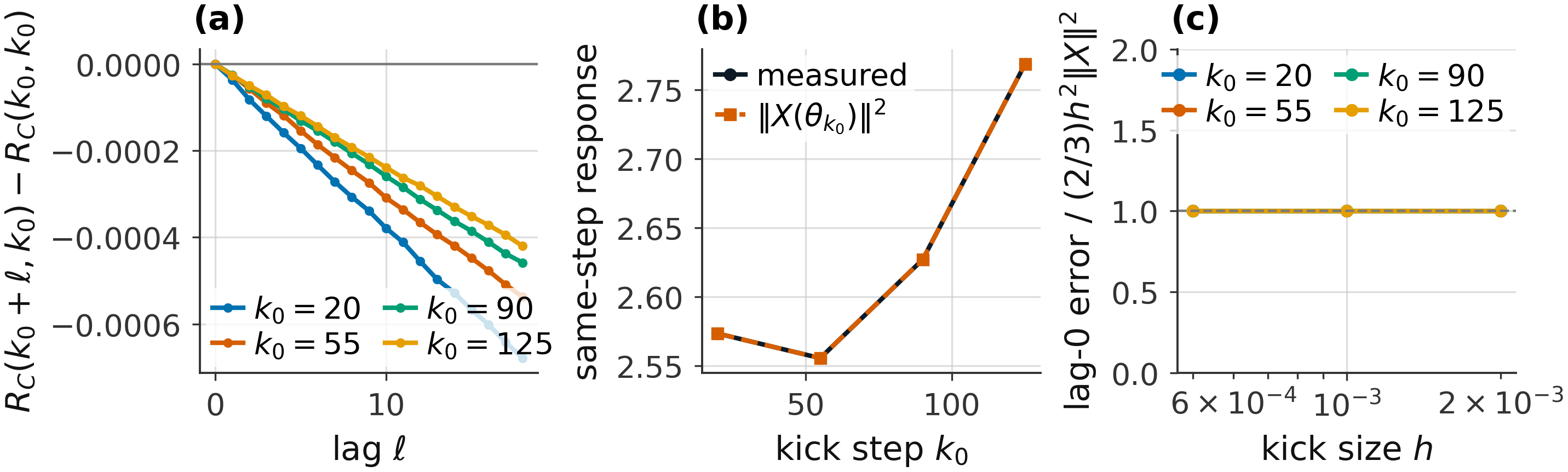}
\caption{The contact term of the mixed insertion identity follows the predicted $h^2$ truncation law, and a small propagation follows the kick. Panel (a) shows the lagged response relative to the same-time value for four kick steps. Panel (b) shows the same-time response against the contact prediction $\|X(\theta_{k_0})\|^2$, which lies between $\NumMixedContactMin$ and $\NumMixedContactMax$. Panel (c) shows the same-time error divided by the predicted truncation for three kick sizes, with the ratio equal to one within $\NumMixedMaxRatioDev$.}
\label{fig:sm-mixed-response}
\end{figure*}

\subsection{Defect-closure estimators and step-size scan}

The left side of main-text~\eqref{eq:main-ordinary-observable-test} is estimated as a Richardson-extrapolated central difference along the exact orbit, combining kick sizes $h$ and $h/2$ as $(4D_{h/2}-D_h)/3$ so that the $O(h^2)$ truncation bias cancels and the estimator is unbiased to $O(h^4)$. The right side is reconstructed from main-text~\eqref{eq:main-markov-defect}. For each probe batch, the defect $D_X^\eta(\theta,B)=X(F_B(\theta))-DF_B(\theta)X(\theta)$ is evaluated in closed form through the analytic Jacobian-vector product of the update map, which for this model reduces to first-order data contractions. The two sides use disjoint probe-batch streams of $256$ batches each, per checkpoint and seed. The reported statistic is the seed-level residual divided by its standard error over the $10$ seeds, so the reference distribution is Student's $t$ with $9$ degrees of freedom. The protocol is run for $H=C$ and for $H=\|\theta\|^2/2$.

The step-size scan fixes the checkpoint state, draws a fixed set of $256$ probe batches, and evaluates $\Delta_X^\eta C=-\E_B[D_X^\eta\cdot X(F_B\theta)]$ exactly on this set for $\eta$ on a geometric grid spanning a factor of $32$. The leading prediction $-\eta\,\E_B[[X,g_B]\cdot X]$ uses the exact bracket on the same batches. Lemma~\ref{prop:sec4-discrete-small-step} predicts an $\eta^2$ residual against the reported-sign prediction. The opposite-sign alternative leaves the $O(\eta)$ residual $2\eta|\E_B[[X,g_B]\cdot X]|$. Fitted log-log slopes are reported in the main text.

\subsection{Multi-step response-closure estimators}
\label{suppsubsec:response-closure}

The response-closure test measures both sides of the $m$-step hierarchy applied to the Noether potential,
\begin{multline}
(\cL_XT_\eta^mC)(\theta_{k_0})
=(T_\eta^m\|X\|^2)(\theta_{k_0})\\
+\sum_{r=0}^{m-1}\big(T_\eta^r\,\Delta_X^{\eta}\,T_\eta^{m-1-r}C\big)(\theta_{k_0}),
\label{eq:sm-response-closure}
\end{multline}
at every lag $m\le 40$ from kick steps $k_0\in\{20,60,120\}$ of a shared trajectory.

The left side is the kick response: for each of $48$ probe batch streams (stream A), the checkpoint state is displaced along the exact orbit by $\pm h$ and $\pm h/2$ with $h=10^{-3}$, all four branches are propagated with the same stream, and the Richardson combination $(4D_{h/2}-D_h)/3$ of the central differences removes the $O(h^2)$ truncation. The right side is reconstructed on $48$ disjoint streams (stream B). For each probe trajectory $\theta_0,\dots,\theta_m$ with batches $B_0,\dots,B_{m-1}$, the estimator is
\begin{equation}
\begin{gathered}
\|X(\theta_m)\|^2-\sum_{r=0}^{m-1} D_X^{\eta}(\theta_r,B_r)\cdot w_{r+1},\\
w_{r+1}=DF_{B_{r+1}}(\theta_{r+1})^{\!\top}\!\cdots DF_{B_{m-1}}(\theta_{m-1})^{\!\top} X(\theta_m),
\end{gathered}
\label{eq:sm-response-closure-estimator}
\end{equation}
computed by an adjoint pass with the analytic Jacobian-vector product; each factor is an unbiased single sample of the corresponding batch expectation because the batches are i.i.d. Deleting the defect sum in \eqref{eq:sm-response-closure-estimator} gives the unbroken-symmetry (conserved-transport) reference. Seed-level residuals between the stream-A and stream-B estimates are combined across $16$ seeds exactly as in the defect-closure protocol. Under common random numbers the identity telescopes per realization,
\begin{multline}
X(\theta_m)=\Big(\textstyle\prod_{j=m-1}^{0}DF_{B_j}(\theta_j)\Big)X(\theta_0)\\
+\sum_{r=0}^{m-1}\Big(\textstyle\prod_{j=m-1}^{r+1}DF_{B_j}(\theta_j)\Big)D_X^{\eta}(\theta_r,B_r),
\label{eq:sm-response-telescoping}
\end{multline}
so a shared-stream control run must agree to finite-difference truncation; the measured maximal relative deviation is $\NumClosureCrnResid$. This separates estimator validation (common randomness, deterministic) from the statistical closure (disjoint randomness, falsifiable).

\begin{figure*}[t]
\centering
\includegraphics[width=\textwidth]{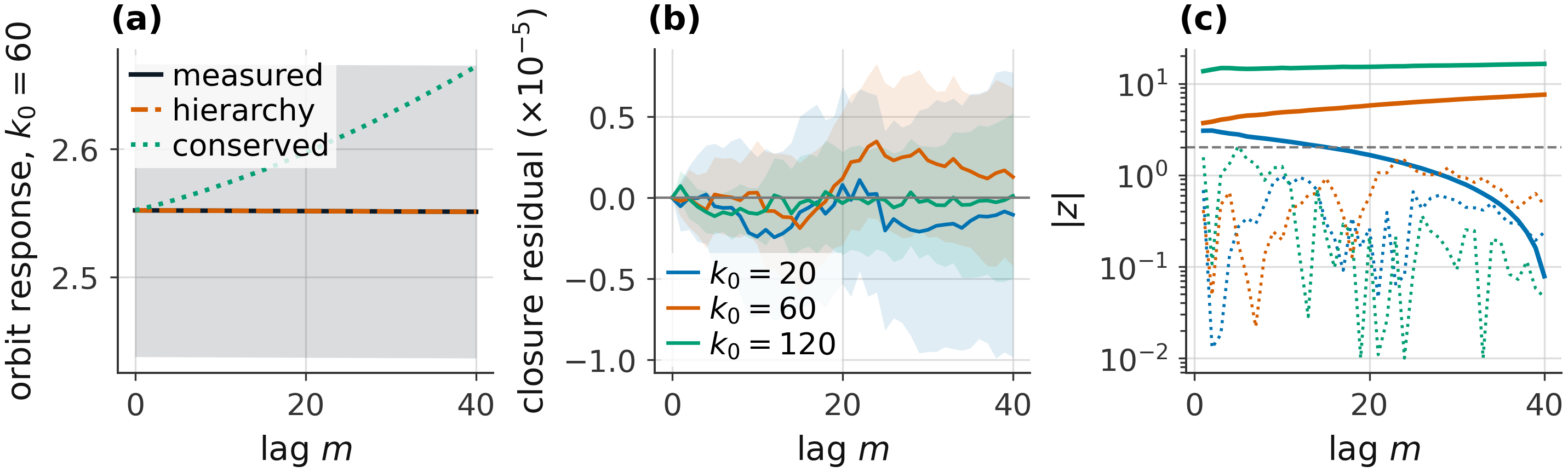}
\caption{The defect-corrected hierarchy predicts the lagged orbit response, and the unbroken-symmetry reference fails where breaking has accumulated. Panel (a) shows the measured response, the hierarchy prediction, and the conserved-transport reference at $k_0=\NumClosureMidKick$. Panel (b) shows the closure residual with $\pm 2$ SEM bands for all kick steps. Panel (c) shows $|z|$ of the conserved-reference gap (solid) against the closure $|z|$ (dotted) on a log scale; the dashed line marks $|z|=2$.}
\label{fig:sm-response-closure}
\end{figure*}

Figure~\ref{fig:sm-response-closure} reports the outcome. The closure residual stays within $|z|\le\NumClosureMaxAbsZ$ over all positive lags and kick steps. Because the $120$ standardized statistics are correlated across lags, the maximum is calibrated by a sign-flip permutation of the per-seed residual vectors (which preserves the within-seed lag and kick-step correlation): the null $95$th percentile of $\max|z|$ is $\NumClosureMaxZPermNinetyFive$ and the observed maximum has $p=\NumClosureMaxZPermP$, so the closure is comfortably consistent with the identity. The conserved reference is rejected at $|z|$ up to $\NumClosureConservedZMax$ at $k_0=\NumClosureLateKick$, where the accumulated defect insertions carry $\NumClosureConservedRelGapMax$ of the measured response; at $k_0=20$ the insertions carry under $0.1\%$ of the response and the final-lag conserved gap is $|z|=\NumClosureEarlyConservedZ$, so the rejection strength tracks the accumulated breaking.

\subsection{Nonlinear-generator remainder lane}
\label{suppsubsec:defect-remainder}

For the linear rescaling generator, $\nabla^2X\equiv 0$ and the defect expansion of Lemma~\ref{prop:sec4-discrete-small-step} truncates exactly, $D_X^\eta=\eta[X,g_B]$; the $\eta$-scan of the main text therefore tests sign and implementation for that generator. The remainder lane probes the genuine Taylor remainder with a family of nonlinear per-sample generators on the same benchmark,
\begin{equation}
X_\beta(a,b)=\big(w\odot a,\;-w\odot b\big),
\qquad
w_i=1+\tfrac{\beta}{2}\big(a_i^2-b_i^2\big).
\label{eq:sm-nonlinear-generator}
\end{equation}

\begin{prop}[Nonlinear per-sample symmetry generators]
\label{prop:sm-nonlinear-generator}
For every $\beta\in\R$ and every smooth $w$ of the form above, the flow of $X_\beta$ preserves each per-sample loss of the diagonal benchmark, so $X_\beta$ is a per-sample parameter symmetry generator in the sense of Definition~\ref{def:cont-parameter-symmetry}, and $\nabla^2X_\beta\neq 0$ for $\beta\neq 0$.
\end{prop}

\paragraph{Proof.} The per-sample loss depends on $(a,b)$ only through $u=a\odot b$. Along the flow of $X_\beta$, each coordinate satisfies $\frac{\dd}{\dd\rho}(a_ib_i)=w_ia_ib_i-w_ia_ib_i=0$, so $u$ is constant along every flow line and the loss is exactly invariant for every sample. The entries of $X_\beta$ are cubic polynomials, so $\nabla^2X_\beta$ is linear in $(a,b)$ and nonzero for $\beta\neq 0$.

\begin{figure*}[t]
\centering
\includegraphics[width=\textwidth]{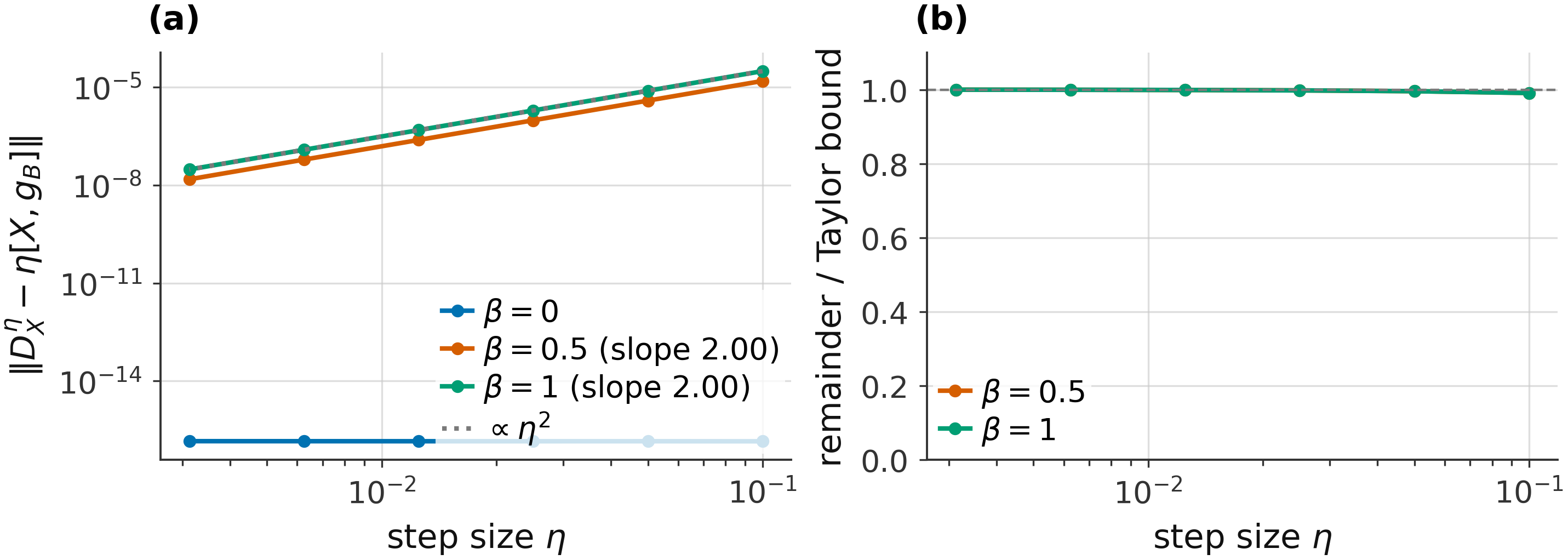}
\caption{The defect expansion truncates exactly for the linear generator and has a genuine second-order remainder for the nonlinear generators. Panel (a) shows the measured remainder norm against $\eta$ for $\beta\in\{0,0.5,1\}$ with an $\eta^2$ guide. Panel (b) shows the ratio of the measured remainder to the pathwise Taylor bound of Lemma~\ref{prop:sec4-discrete-small-step}.}
\label{fig:sm-defect-remainder}
\end{figure*}

The lane evaluates the exact defect $D_{X_\beta}^\eta=X_\beta(F_B\theta)-DF_B\,X_\beta(\theta)$ and the exact bracket $[X_\beta,g_B]$ in closed form on $256$ probe batches at the step-$60$ checkpoint, for $\beta\in\{0,0.5,1\}$ and $\eta$ on the geometric grid of the main-text scan, and compares the measured remainder norm $\|D_{X_\beta}^\eta-\eta[X_\beta,g_B]\|$ with the pathwise Taylor bound $\tfrac{\eta^2}{2}\sup_{s\in[0,1]}\|(\nabla^2X_\beta)(\theta-s\eta g_B)[g_B,g_B]\|$, whose directional Hessian is available in closed form. Because each $X_\beta$ is a cubic polynomial in $\theta$, $\nabla^2X_\beta$ is affine in $\theta$; along $s\mapsto\theta-s\eta g_B$ the directional Hessian is affine in $s$, so its norm is convex and the supremum over $s\in[0,1]$ is attained at an endpoint $s\in\{0,1\}$, both on the evaluation grid, which therefore captures the exact supremum rather than a lower bound. Figure~\ref{fig:sm-defect-remainder} shows the result: the $\beta=0$ remainder sits at the numerical floor ($\le\NumRemainderLinearFloor$), the $\beta\neq 0$ remainders scale with fitted slopes $\NumRemainderSlopeMin$--$\NumRemainderSlopeMax$, and the measured remainder never exceeds the bound, reaching at most $\NumRemainderMaxBoundRatio$ of it.

\subsection{Isolating the discreteness correction on the quartic channel}
\label{suppsubsec:exactness}

The generators $X_\beta$ of Section~\ref{suppsubsec:defect-remainder} are gradient fields, $X_\beta=\nabla C_\beta$, with the quartic Noether potential $C_\beta=\sum_i[\tfrac12(a_i^2-b_i^2)+\tfrac{\beta}{8}(a_i^2-b_i^2)^2]$, so Proposition~\ref{prop:sec4-even-order} applies with $\varphi(u)=u/2+\beta u^2/8$: the exact drift law has exactly two terms, the second-order continuum term $\eta\,\E_B[\kappa\,\varphi'(u)]$ and the discreteness correction $(\eta^3\beta/8)\,\E_B[\kappa^2]$ with $\kappa_i=\bar g_{a,i}^2-\bar g_{b,i}^2$. Three prediction levels are evaluated in closed form at every visited state: the noise-only diffusion term $(\eta/2S)\,\tr(\Sigma\,\nabla^2C_\beta)$; the second-order continuum level $(\eta/2)\,\E_B[\bar g^\top\nabla^2C_\beta\,\bar g]$, which combines the implicit-regularization and noise contributions; and the exact law. The batch-mean moments $\E_B[\bar g_{a,i}^r\bar g_{b,i}^s]$ with $r+s\le4$ follow from per-sample raw moments over the training set through the exact set-partition formulas for means of $S$ i.i.d.\ draws; the implementation is validated against $2\times10^5$-batch Monte Carlo (all moment patterns within $|z|\le2.4$), the realized per-step increment agrees with its exact quartic Taylor form to a maximal relative residual of $\NumExactIdentResidMax$ along every trajectory, and at $\beta=0$ the exact and second-order levels coincide identically, a built-in control.

\begin{figure*}[t]
\centering
\includegraphics[width=\textwidth]{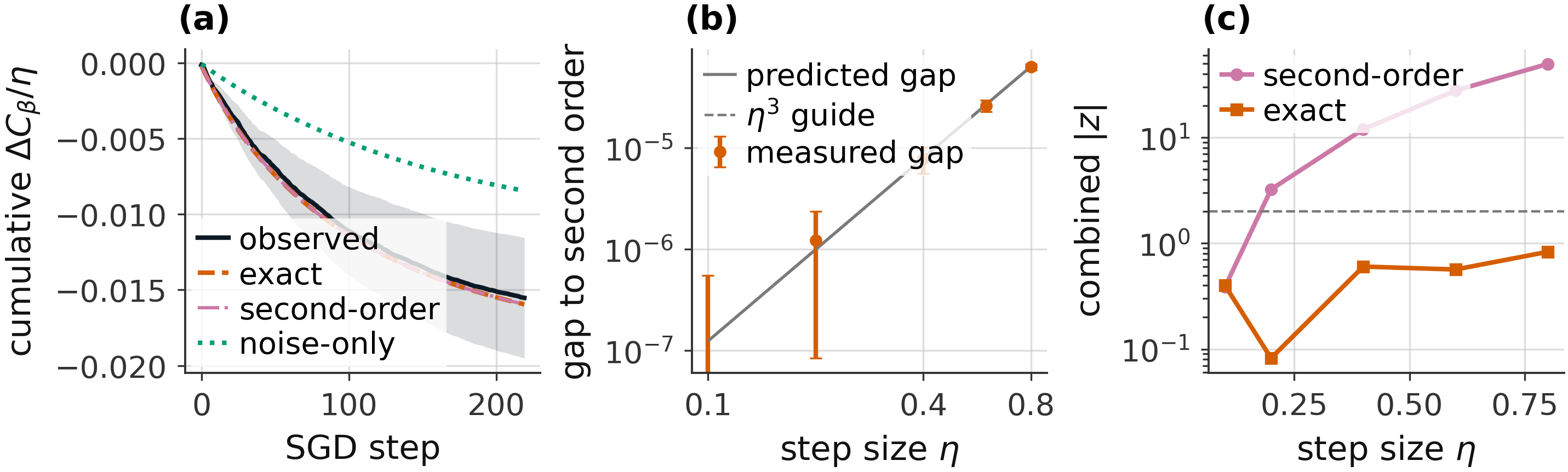}
\caption{Three prediction levels on the quartic Noether potential $C_\beta$. Panel (a): at a training step size the observed cumulative drift is tracked by the exact and second-order-continuum predictions, which coincide (Proposition~\ref{prop:sec4-even-order}), while the noise-only diffusion term fails. Panel (b): the one-step conditional-mean gap between measurement and the second-order level matches the predicted discreteness coefficient $(\eta^3\beta/8)\,\mathrm{E}[\kappa^2]$ and its $\eta^3$ scaling. Panel (c): inverse-variance-combined $|z|$ of the one-step residual; the second-order level is rejected with $|z|$ growing to $\NumExactZSecondMax$ while the exact law remains consistent throughout.}
\label{fig:sm-exactness}
\end{figure*}

Two lanes are run at $\beta=\NumExactBeta$ on the diagonal benchmark. The trajectory lane ($\NumExactTrajSeeds$ seeds, $220$ steps, $\eta=\NumExactTrajEta$) shows the coincidence and the noise-only failure at training step sizes: the exact and second-order cumulative predictions agree to $\NumExactTrajSecGapRel$ relative while the noise-only term falls $\NumExactTrajNoiseShort$ short of the observed drift (Fig.~\ref{fig:sm-exactness}a). The one-step lane isolates the discreteness correction: at frozen mid-training states (reached by $20$ warm steps at $\eta=0.05$), the conditional mean $\E[\Delta C_\beta\mid\theta]/\eta$ is estimated over $\NumExactProbes$ fresh probe batches per state and compared with the level predictions across $\eta\in[\NumExactEtaMin,\NumExactEtaMax]$---admissible at any step size, since no trajectory is propagated. Over $\NumExactOneStepSeeds$ seeds, the second-order level is rejected from $\eta=\NumExactEtaResolved$ onward with inverse-variance-combined $|z|$ growing to $\NumExactZSecondMax$ at $\eta=\NumExactEtaMax$, while the exact law stays within combined $|z|\le\NumExactZExactMaxAbs$ at every $\eta$; the measured gap between the conditional mean and the second-order level matches the predicted coefficient $(\eta^3\beta/8)\E_B[\kappa^2]$ with measured-to-predicted ratios $\NumExactGapRatioMin$--$\NumExactGapRatioMax$ where the gap is resolved, and follows the $\eta^3$ scaling over the grid (Fig.~\ref{fig:sm-exactness}b,c). The discreteness content of the exact law beyond the second-order continuum level is therefore isolated, quantified, and verified, while Proposition~\ref{prop:sec4-even-order} explains why trajectory-level comparisons at training step sizes cannot separate the two levels on per-sample-orthogonal channels.

\subsection{Restoring-tendency estimators}

Five initial orbit offsets $\rho_0\in\{-1.2,-0.6,0,0.6,1.2\}$ are applied to a shared initialization. For each seed and offset the contraction $1-|C_T/C_0|$ is recorded, and the across-seed mean, standard error, and $t$ statistic are reported per offset. The restoring score is the sign-folded full-dataset noise-imbalance score $-\mathrm{sgn}(C_0)(\tr\Sigma_{aa}-\tr\Sigma_{bb})$, and the predicted restoring drift is the sign-folded version of \eqref{eq:sm-bridge-exact}.

\begin{figure*}[t]
\centering
\includegraphics[width=\textwidth]{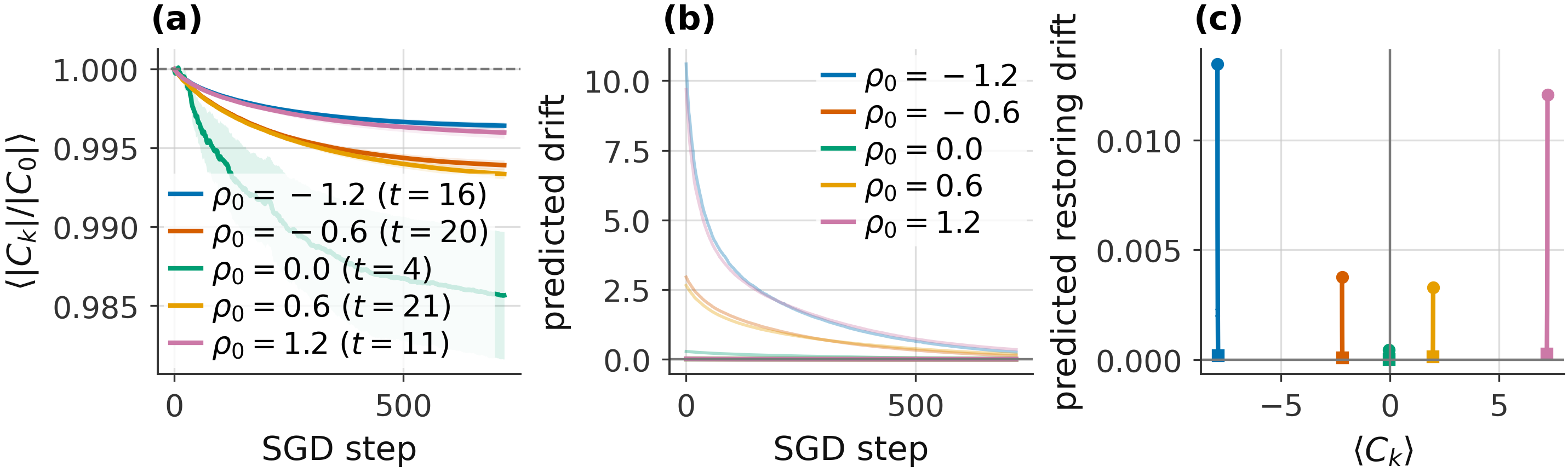}
\caption{The symmetry coordinate contracts toward the balance locus by a small but seed-resolved amount, and the measured restoring score tracks the predicted restoring drift. Panel (a) shows the per-run contraction $\langle|C_k|/|C_0|\rangle$ for five initial orbit offsets with per-offset $t$ statistics. Panel (b) shows the sign-folded restoring score together with the predicted restoring drift. Panel (c) shows the predicted drift against the mean symmetry coordinate, with circles marking initial states and squares final states.}
\label{fig:sm-balance-selection}
\end{figure*}

\section{Detailed control constructions and paired benchmark evidence}
\label{suppsec:control-details}
\subsection{Hierarchy, structured drift, and exact orbit control}

The control law follows from the diffusion-level Noether drift. Let $A_1,\dots,A_q$ be symmetric matrices generating exponential symmetries, and define
\begin{equation}
\begin{gathered}
X_r(\theta)=A_r\theta,
\qquad
C_r(\theta)=\frac12\theta^\top A_r\theta,\\
s_r(\theta)=\tr\!\big(\Sigma(\theta)A_r\big),
\qquad r=1,\dots,q.
\end{gathered}
\label{eq:sec6-score-definitions}
\end{equation}
Write $\mathbf C=(C_1,\dots,C_q)^\top$ and $s=(s_1,\dots,s_q)^\top$. Define also the Gram matrix
\begin{equation}
G_{rs}(\theta)=X_r(\theta)\cdot X_s(\theta)=\theta^\top A_rA_s\theta,
\qquad r,s=1,\dots,q.
\label{eq:sec6-gram}
\end{equation}

\begin{prop}[Coupled controlled Noether drift]
\label{prop:sec6-coupled-controlled-noether}
Consider the controlled diffusion
\begin{multline}
d\theta_t=
\Big(-\nabla L(\theta_t)-\sum_{r=1}^q u_r(\theta_t)X_r(\theta_t)\Big)dt\\
+\sqrt{2\sigma^2}\,\Sigma(\theta_t)^{1/2}dW_t,
\label{eq:sec6-coupled-controlled-diffusion}
\end{multline}
where $u=(u_1,\dots,u_q)^\top$ is a measurable control field such that the expectations below are finite. Then, for every $j\in\{1,\dots,q\}$,
\begin{equation}
\frac{d}{dt}\E\big[C_j(\theta_t)\big]
=
\sigma^2\E\big[s_j(\theta_t)\big]
-\sum_{r=1}^q \E\big[G_{jr}(\theta_t)u_r(\theta_t)\big].
\label{eq:sec6-coupled-controlled-noether}
\end{equation}
Equivalently,
\begin{equation}
\frac{d}{dt}\E\big[\mathbf C(\theta_t)\big]
=
\sigma^2\E\big[s(\theta_t)\big]-\E\big[G(\theta_t)u(\theta_t)\big].
\label{eq:sec6-coupled-controlled-vector}
\end{equation}
\end{prop}

\paragraph{Proof.} Apply Proposition~\ref{prop:ito-generator} to \eqref{eq:sec6-coupled-controlled-diffusion} with test function $C_j$. Since $\nabla C_j=X_j$ and $\nabla^2 C_j=A_j$, one obtains
\begin{align}
\frac{d}{dt}\E\big[C_j(\theta_t)\big]
={}&
\E\Big[-\nabla L(\theta_t)\cdot X_j(\theta_t)
\notag\\
&\quad
-\sum_{r=1}^q u_r(\theta_t)X_r(\theta_t)\cdot X_j(\theta_t)
\notag\\
&\quad
+\sigma^2\tr\!\big(\Sigma(\theta_t)A_j\big)\Big].
\end{align}
Because the symmetry is imposed on the per-sample loss, Lemma~\ref{prop:symmetry-first-second-order} gives $\nabla L(\theta)\cdot X_j(\theta)=0$. Using the definitions of $s_j$ and $G_{jr}$ yields \eqref{eq:sec6-coupled-controlled-noether}, and stacking the $q$ component identities gives \eqref{eq:sec6-coupled-controlled-vector}.

The normalization is set by the Gram matrix $G(\theta)$.

\begin{cor}[Regularized coupled drift attenuation]
\label{cor:sec6-regularized-coupled-cancel}
Under the assumptions of Proposition~\ref{prop:sec6-coupled-controlled-noether}, choose
\begin{equation}
u(\theta)=\sigma^2\big(G(\theta)+\varepsilon I_q\big)^{-1}s(\theta)
\qquad\text{with }\varepsilon>0.
\label{eq:sec6-regularized-coupled-u}
\end{equation}
Then the controlled diffusion \eqref{eq:sec6-coupled-controlled-diffusion} satisfies
\begin{equation}
\frac{d}{dt}\E\big[\mathbf C(\theta_t)\big]
=
\sigma^2\E\Big[\varepsilon\big(G(\theta_t)+\varepsilon I_q\big)^{-1}s(\theta_t)\Big].
\label{eq:sec6-regularized-coupled-cancel}
\end{equation}
In particular, if $\varepsilon=0$ and $G(\theta)$ is invertible on the visited region, then $u(\theta)=\sigma^2G(\theta)^{-1}s(\theta)$ gives
\begin{equation}
\frac{d}{dt}\E\big[\mathbf C(\theta_t)\big]=0.
\label{eq:sec6-exact-coupled-cancel}
\end{equation}
\end{cor}

\paragraph{Proof.} Substitute \eqref{eq:sec6-regularized-coupled-u} into \eqref{eq:sec6-coupled-controlled-vector} and use
\begin{equation}
I_q-G\big(G+\varepsilon I_q\big)^{-1}=\varepsilon\big(G+\varepsilon I_q\big)^{-1}.
\end{equation}
The single-generator case is recovered by taking $q=1$, which yields
\begin{equation}
u(\theta)=\frac{\sigma^2 s_A(\theta)}{\|X_A(\theta)\|^2+\varepsilon}.
\label{eq:sec6-single-generator-u}
\end{equation}

\subsection{From exact control law to the rWBC prototype}

A minimal finite-step proxy uses a mini-batch gradient
\begin{equation}
\bar g_k=\frac{1}{|B_k|}\sum_{z\in B_k}\nabla \ell(\theta_k,z)
\label{eq:sec6-batch-gradient-v10}
\end{equation}
and the sample-covariance proxy
\begin{equation}
\widehat\Sigma_k=
\frac{1}{|B_k|-1}\sum_{z\in B_k}
\big(\nabla \ell(\theta_k,z)-\bar g_k\big)
\big(\nabla \ell(\theta_k,z)-\bar g_k\big)^\top.
\label{eq:sec6-batch-covariance-v10}
\end{equation}
Define
\begin{equation}
\widehat s_{r,k}=\tr(\widehat\Sigma_k A_r),
\qquad
\widehat G_{rs,k}=\langle A_r\theta_k,A_s\theta_k\rangle.
\label{eq:sec6-batch-score-v10}
\end{equation}
The regularized discrete controller is
\begin{align}
\widetilde s_k&=\beta\widetilde s_{k-1}+(1-\beta)\widehat s_k,
\qquad 0\le \beta<1,
\label{eq:sec6-ema-score-v10}\\
u_k&=\alpha\sigma^2\big(\widehat G_k+\varepsilon I_q\big)^{-1}\widetilde s_k,
\label{eq:sec6-discrete-controller-v10}\\
\theta_{k+1}&=\theta_k-\eta\bar g_k-\eta\sum_{r=1}^q (u_k)_rA_r\theta_k,
\label{eq:sec6-rwbc-update}
\end{align}
This controller is regularized Ward-balance control (rWBC), a heuristic discretization of the exact diffusion-level controller with the same score $s$, tangent subspace, and Gram coupling $G$.

For a single rescaling symmetry with $A=\diag(I_a,-I_b)$ one has
\begin{equation}
\begin{gathered}
X_A(a,b)=(a,-b),
\qquad
G(a,b)=\|a\|^2+\|b\|^2,\\
\widehat s_k=\tr(\widehat\Sigma_{aa,k})-\tr(\widehat\Sigma_{bb,k}).
\end{gathered}
\label{eq:sec6-rescaling-score-v10}
\end{equation}
The corresponding update, with scalar gain $u_k=\alpha\sigma^2\widetilde s_k/(\|a_k\|^2+\|b_k\|^2+\varepsilon)$, is
\begin{align}
a_{k+1}&=a_k-\eta\bar g_{a,k}-\eta\,u_k\,a_k,
\label{eq:sec6-rwbc-a}\\
b_{k+1}&=b_k-\eta\bar g_{b,k}+\eta\,u_k\,b_k.
\label{eq:sec6-rwbc-b}
\end{align}

Relative to Path-SGD, G-SGD, batch-normalization effects, or explicit symmetry-removal methods \citep{neyshabur2015path,meng2019gsgd,arora2019bn,ziyin2025remove}, rWBC leaves the geometry and the symmetry intact. It feeds an online symmetry-specific covariance estimate back along the symmetry orbit.

\subsection{Paired benchmark evidence for the controller family}

Four controller variants are evaluated on the same diagonal rescaling model used in the main experiments. The variants are the theory-derived rWBC and three defect Ward controllers (DWC): the drift-feedback DWC-F, the adaptive-gain DWC-A, and the observable-normalized DWC-O. The comparison is strictly paired. For each seed, SGD and every controller share the same dataset, initialization, mini-batch sequence, learning rate, batch size, and step budget, and the controller gain $\alpha$ is swept over $\{0.25,0.5,0.75,1\}$. The primary metrics are the orbit excursion $|C_k-C_0|$ (summarized over training by its time-averaged area under the curve, AUC), the mean absolute raw symmetry drift $|\Delta C_k|/\eta$, and the full-dataset score magnitude $|s_k^{\rm full}|$. Full-dataset loss is retained as the loss metric.

Table~\ref{tab:sec6-dwc-summary} reports the full sweep. The variants separate into three behaviors. rWBC uses the theory-side noise-trace score and attenuates the excursion monotonically in $\alpha$ down to a ratio of $\NumRwbcAuc$ at $\alpha=1$. The drift-feedback variants feed back the measured drift itself. DWC-F reaches $\NumDwcFAuc$ at $\alpha=1$, and DWC-A reaches $\NumDwcAAuc$ at its intermediate optimum $\alpha=0.75$ before overshooting at $\alpha=1$. For all three stable variants, the final loss gap stays of order $10^{-5}$ and the final full-dataset score ratio stays marginally above one. Thus the controllers act along the orbit while preserving the noise imbalance that drives the drift. DWC-O normalizes the drift signal by the observable sensitivity $2C$. Near the balance locus, the sensitivity crosses zero, the normalized gain saturates the clip bound, and the excursion ratio grows to $\NumDwcOAucMax$ at $\alpha=1$ with a raw-drift ratio of $\NumDwcODriftMax$ and a positive loss gap of $\NumDwcOLossGapMax$. DWC-O is therefore reported as a bounded instability case for sensitivity-normalized feedback on a signed observable.

\begin{table*}[t]
\centering
\footnotesize
\setlength{\tabcolsep}{4pt}
\begin{tabular}{llcccc}
\toprule
Method & $\alpha$ & AUC $|C_k-C_0|$ ratio & mean $|\Delta C|/\eta$ ratio & final loss gap & final $|s^{\rm full}|$ ratio \\
\midrule
rWBC & $0.25$ & $0.817$ & $0.804$ & $-2.1\times 10^{-6}$ & $1.000$ \\
rWBC & $0.50$ & $0.634$ & $0.619$ & $-4.1\times 10^{-6}$ & $1.001$ \\
rWBC & $0.75$ & $0.451$ & $0.482$ & $-6.2\times 10^{-6}$ & $1.001$ \\
rWBC & $1.00$ & $0.268$ & $0.420$ & $-8.3\times 10^{-6}$ & $1.002$ \\
DWC-F & $0.25$ & $0.755$ & $0.751$ & $-3.0\times 10^{-6}$ & $1.001$ \\
DWC-F & $0.50$ & $0.510$ & $0.527$ & $-6.1\times 10^{-6}$ & $1.001$ \\
DWC-F & $0.75$ & $0.264$ & $0.395$ & $-9.1\times 10^{-6}$ & $1.002$ \\
DWC-F & $1.00$ & $0.019$ & $0.388$ & $-1.2\times 10^{-5}$ & $1.002$ \\
DWC-A & $0.25$ & $0.684$ & $0.691$ & $-4.3\times 10^{-6}$ & $1.001$ \\
DWC-A & $0.50$ & $0.368$ & $0.426$ & $-8.7\times 10^{-6}$ & $1.001$ \\
DWC-A & $0.75$ & $0.063$ & $0.357$ & $-1.3\times 10^{-5}$ & $1.002$ \\
DWC-A & $1.00$ & $0.265$ & $0.455$ & $-1.7\times 10^{-5}$ & $1.003$ \\
DWC-O & $0.25$ & $32.3$ & $46.6$ & $+2.1\times 10^{-4}$ & $0.881$ \\
DWC-O & $0.50$ & $65.8$ & $101$ & $+3.8\times 10^{-4}$ & $0.730$ \\
DWC-O & $0.75$ & $100$ & $230$ & $+7.0\times 10^{-4}$ & $0.602$ \\
DWC-O & $1.00$ & $138$ & $429$ & $+1.2\times 10^{-3}$ & $0.498$ \\
\bottomrule
\end{tabular}
\caption{Paired metrics for the full controller sweep on the diagonal rescaling benchmark. Ratios are computed seedwise against the paired SGD baseline and then averaged over $12$ seeds. All rows are generated directly from the shipped run data. The DWC-O rows document a bounded instability of sensitivity-normalized feedback near the balance locus.}
\label{tab:sec6-dwc-summary}
\end{table*}

\begin{figure*}[t]
\centering
\includegraphics[width=\textwidth]{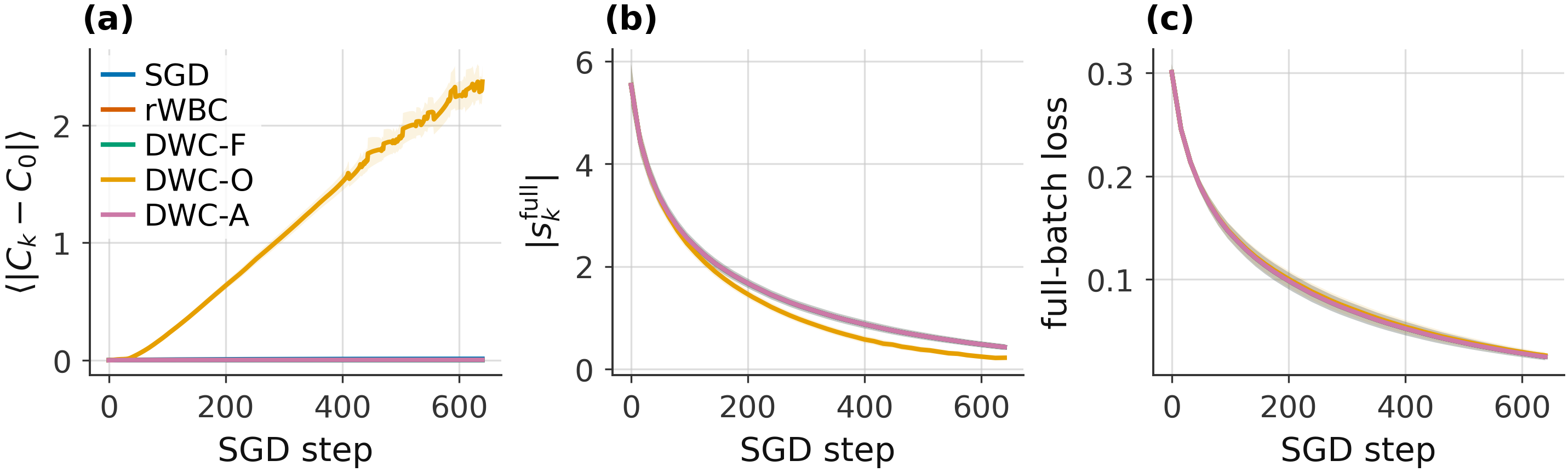}
\caption{Drift feedback along the symmetry orbit suppresses the orbit excursion with a small loss change. Paired control trajectories on the diagonal rescaling benchmark, with every variant shown at gain $\alpha=1$. The best operating point of DWC-A in Table~\ref{tab:sec6-dwc-summary} is $\alpha=0.75$. Panel (a) shows the orbit excursion $\langle |C_k-C_0|\rangle$. Panel (b) shows the full-dataset noise-imbalance score magnitude $\langle |s_k^{\mathrm{full}}|\rangle$. Panel (c) shows the full-batch loss.}
\label{fig:sec6-dwc-trajectories}
\end{figure*}

\begin{figure*}[t]
\centering
\includegraphics[width=\textwidth]{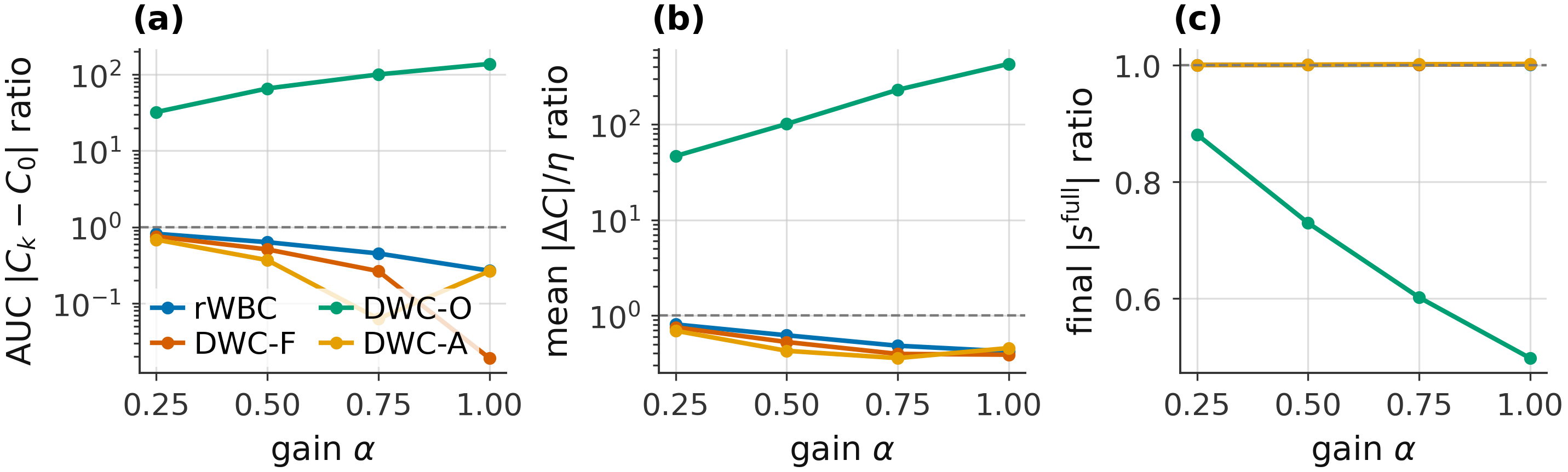}
\caption{Gain sweep of the paired control metrics. Panel (a) shows the paired AUC excursion ratio. Panel (b) shows the paired mean absolute raw-drift ratio. Panel (c) shows the paired final full-dataset score ratio, which stays close to one for the stable variants. This is consistent with drift cancellation along the symmetry channel and preservation of the underlying noise imbalance.}
\label{fig:sec6-dwc-summary}
\end{figure*}

\subsection{Independence of the drift signal from the stepping mini-batch}

DWC-F measures its drift signal on the same mini-batch that drives the step. A variant DWC-F-ind measures the drift on an independent mini-batch drawn separately at each step, then applies the same feedback. At $\alpha=1$ DWC-F-ind attenuates the paired orbit excursion to $\NumDwcFIndAuc$ of the SGD baseline, against $\NumDwcFAuc$ for DWC-F, with raw-drift ratio $\NumDwcFIndDrift$ against $\NumDwcFDrift$. The independent-batch signal is therefore as effective as the same-batch signal. This identifies the control signal with the state-dependent conditional drift $\E[\Delta C_k\mid\theta_k]/\eta$. The independent-batch variant separates this mechanism from cancellation of the stepping batch. The feedback is also insensitive to the smoothing coefficient: sweeping the EMA parameter $\beta$ over $[0,\NumBetaGridMax]$ under the same paired protocol keeps the DWC-F excursion ratio between $\NumBetaAucZero$ (no smoothing) and $\NumBetaAucMax$, increasing monotonically with $\beta$ as the smoothed signal lags the state, with the manuscript setting $\beta=0.9$ at $\NumDwcFAuc$; the dependence on $\beta$ is smooth.

\subsection{Controller definitions and fair evaluation protocol}

The stable variants share the orbit-tangent update direction and Gram normalization of main-text~\eqref{eq:main-control-law} and differ in the control signal; Figure~\ref{fig:sec6-dwc-summary} sweeps the gain across the family and Figure~\ref{fig:sec6-dwc-trajectories} shows the controlled trajectories. rWBC uses the mini-batch noise-trace score \eqref{eq:sec6-batch-score-v10}. DWC-F replaces it by an exponential moving average of the measured one-step symmetry drift $\widehat d_k=\Delta C_k^{\rm SGD}/\eta$, evaluated on the hypothetical uncontrolled step, so that the controller cancels the drift it measures. DWC-A keeps the drift signal and makes the gain a bounded function of its instantaneous-to-averaged magnitude ratio.

\begin{algobox}{Drift-feedback orbit controller (DWC-F)}{alg:drwbc}
\item Fix the same dataset, initialization, mini-batch sequence, learning rate, batch size, clipping rule, and step budget as in the paired SGD baseline.
\item At step $k$, compute the mini-batch gradient $\bar g_k$ and the measured one-step symmetry drift $\widehat d_k=(C(\theta_k-\eta\bar g_k)-C(\theta_k))/\eta$ per generator.
\item Update a smoothed drift signal $\widetilde d_k\gets \beta\widetilde d_{k-1}+(1-\beta)\widehat d_k$.
\item Form the tangent Gram matrix $\widehat G_k=((A_r\theta_k)\cdot(A_s\theta_k))_{r,s}$.
\item Set control coefficients $u_k\gets \alpha(\widehat G_k+\varepsilon I_q)^{-1}\widetilde d_k$.
\item Update $\theta_{k+1}\gets \theta_k-\eta\bar g_k-\eta\sum_{r=1}^q (u_k)_rA_r\theta_k$.
\end{algobox}

\begin{algobox}{Adaptive-gain orbit controller (DWC-A)}{alg:awbc}
\item Fix the paired SGD protocol and choose a gain cap $\alpha_{\max}$.
\item At step $k$, compute the mini-batch gradient $\bar g_k$ and the measured one-step symmetry drift $\widehat d_k$ as in DWC-F, together with a running average of $|\widehat d_k|$.
\item Set $\alpha_k=\alpha\min\{\alpha_{\max},|\widehat d_k|/(\overline{|\widehat d|}_k+\varepsilon)\}$.
\item Form $\widehat G_k=((A_r\theta_k)\cdot(A_s\theta_k))_{r,s}$ and control coefficients $u_k\gets \alpha_k(\widehat G_k+\varepsilon I_q)^{-1}\widehat d_k$.
\item Update $\theta_{k+1}\gets \theta_k-\eta\bar g_k-\eta\sum_{r=1}^q (u_k)_rA_r\theta_k$.
\end{algobox}

All comparisons within this family use a strictly paired design. Baseline and controller variants share dataset, initialization, mini-batch sequence, learning rate, batch size, weight decay, clipping rule, and total step budget, with variation only in controller-specific hyperparameters. Full trajectories are stored so that ordinary-observable defect checks such as \eqref{eq:sec4-observable-defect-test} can be recomputed offline.

\subsection{Scope of the control results}

This section establishes an intervention-level result on the benchmark model. The diffusion-level theory identifies a canonical orbit-tangent controller, and its regularized finite-step proxy attenuates symmetry-channel wandering with negligible material loss change. Broader optimization claims and validation on realistic deep architectures remain outside the present scope.

\section{Nonlinear validation: a two-layer ReLU network with per-neuron rescaling symmetry}
\label{suppsec:nonlinear-validation}

\subsection{Model, symmetry, and protocol}

The nonlinear benchmark is the two-layer network $f(x)=v^\top\sigma(Wx)$ with ReLU activation $\sigma$, first-layer weights $W\in\R^{m\times d}$, output weights $v\in\R^m$, and per-sample loss $\ell(W,v;x,y)=\tfrac12(f(x)-y)^2$. Positive homogeneity of the ReLU gives $\sigma(e^{\rho}Wx)=e^{\rho}\sigma(Wx)$ for every input, including at the kink, so the per-sample loss is exactly invariant under the rescaling $(W,v)\mapsto(e^{\rho}W,e^{-\rho}v)$. Hence $X=(W,-v)$ is a per-sample parameter symmetry in the sense of Definition~\ref{def:cont-parameter-symmetry}, with Noether potential $C=\tfrac12(\|W\|_F^2-\|v\|^2)$. The per-sample orthogonality $\langle\nabla_W\ell,W\rangle-\langle\nabla_v\ell,v\rangle=0$ holds for every input, since $\mathrm{pre}_i\,\mathbf 1[\mathrm{pre}_i>0]=\sigma(\mathrm{pre}_i)$ identically. The active-set convention takes $\sigma^{\prime}(0)=0$. The preceding algebraic orthogonality holds at each update, including at a kink. For response derivatives we use the smooth activation branch at each visited state, under the differentiability and domination conditions of the ordinary-observable hierarchy. Consequently the exact one-step decomposition $\Delta C_k/\eta=(\eta/2)\big(\|g_{W,k}\|_F^2-\|g_{v,k}\|^2\big)$ and the conditional expectation \eqref{eq:sm-bridge-exact} carry over verbatim to this nonconvex model with data-dependent activation patterns. The benchmark excludes batch normalization because batch statistics require a batch-level extension of the per-sample symmetry assumption. The ReLU network realizes the same rescaling symmetry class nonlinearly within the per-sample structure.

The protocol uses hidden width $m=32$, input dimension $d=16$, a fixed random ReLU teacher with $8$ hidden units, training-set size $2048$, mini-batch size $32$, learning rate $\eta=0.05$, horizon $400$ steps, and initialization scale $0.30$ per entry. The bridge lane uses $\NumMlpBridgeEnsemble$ seeds, and the offset and control lanes use $12$ seeds each. All runs remain finite. Because $W$ carries $md$ parameters against $m$ for $v$, an entrywise-balanced initialization has $\|W\|_F^2\gg\|v\|^2$. The initial Noether potential is therefore positive, and the balance locus of the noise traces can sit away from $C=0$. The offset lane probes this point. Initial orbit offsets $\rho_0\in\{-0.6,0,0.6\}$ are applied along the exact orbit, and the control lane compares paired SGD, rWBC, and DWC-F at gain $\alpha=1$ under the protocol of Supplementary Section~\ref{suppsec:control-details}.

\begin{figure*}[t]
\centering
\includegraphics[width=\textwidth]{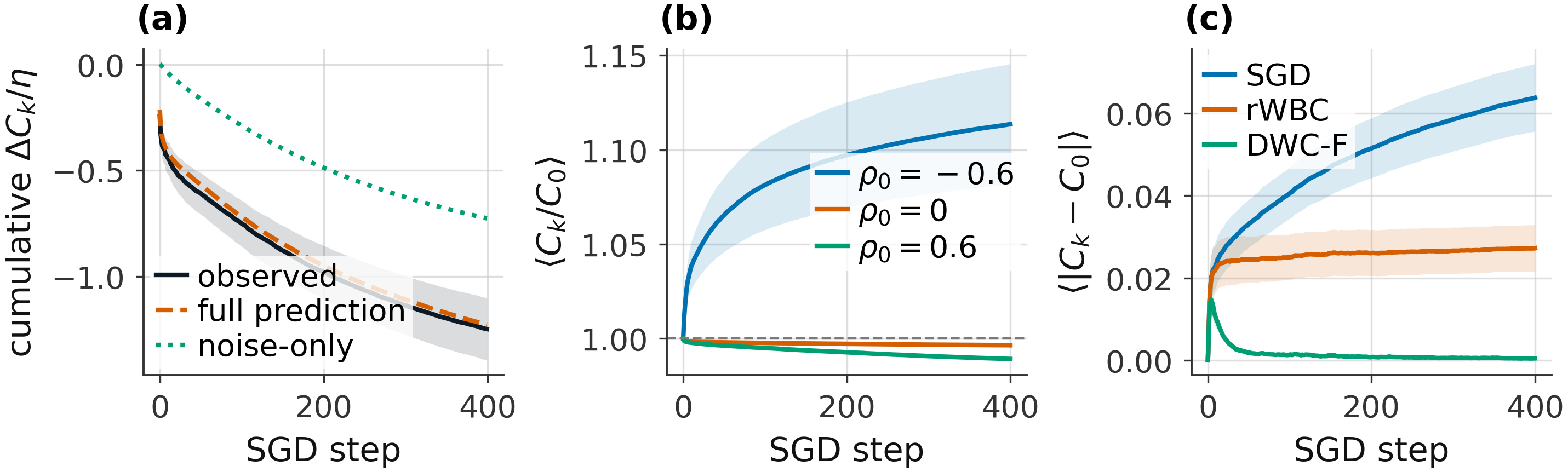}
\caption{The finite-step drift bookkeeping, the offset response, and the orbit controller transfer to the nonlinear ReLU benchmark. Panel (a) shows the cumulative observed symmetry drift against the full finite-step prediction and the noise-only diffusion term over $\NumMlpBridgeEnsemble$ seeds. Bands are ensemble standard errors. Panel (b) shows the normalized symmetry coordinate $\langle C_k/C_0\rangle$ for three initial orbit offsets. The drift direction reverses between $\rho_0=-0.6$ and $\rho_0=0$. Panel (c) shows the paired orbit excursion for SGD, rWBC, and DWC-F at $\alpha=1$.}
\label{fig:sm-nonlinear-mlp}
\end{figure*}

\subsection{Results}

Figure~\ref{fig:sm-nonlinear-mlp} summarizes the three lanes. On the bridge lane, the cumulative observed drift ends at $\NumMlpBridgeCumObs$ against a full finite-step prediction of $\NumMlpBridgeCumPred$, a relative root-mean-square deviation of $\NumMlpRelCum$ with correlation $\NumMlpCorrCum$ along the trajectory. The noise-only diffusion term ends at $\NumMlpBridgeCumDiff$, giving a shortfall factor of about $\NumMlpDiffShortfall$ and relative deviation $\NumMlpRelCumDiff$. The finite-step bookkeeping therefore retains its quantitative accuracy, and the diffusion-level term retains its shortfall, on a benchmark where the risk and gradient-noise covariance are unavailable in closed form.

On the offset lane, the net symmetry drift over the horizon, equal to $(C_T-C_0)/\eta$, is $+\NumMlpNetDriftNeg$ at $\rho_0=-0.6$ (seed-level $t=\NumMlpNetDriftNegT$), $\NumMlpNetDriftZero$ at $\rho_0=0$ ($t=\NumMlpNetDriftZeroT$), and $\NumMlpNetDriftPos$ at $\rho_0=0.6$ ($t=\NumMlpNetDriftPosT$). The drift reverses sign between $\rho_0=-0.6$ and $\rho_0=0$, locating a balance locus in the interior of the probed orbit range at positive $C$. On this architecture the symmetry channel is driven toward the state where the one-step finite-step drift vanishes. The ensemble-mean drift tracks the full finite-step prediction of \eqref{eq:sm-bridge-exact} with correlation at least $\NumMlpDriftPredCorrMin$ per offset. Consistent with the bridge lane, the diffusion noise term alone gives a smaller-amplitude response and lower stepwise agreement at the balanced offset. The full finite-step prediction, including the squared-gradient correction, captures the offset response.

On the control lane, rWBC at $\alpha=1$ attenuates the paired orbit-excursion AUC to $\NumMlpRwbcAuc$ of the SGD baseline and DWC-F to $\NumMlpDwcFAuc$, with mean raw-drift ratios $\NumMlpRwbcDrift$ and $\NumMlpDwcFDrift$ and final full-dataset loss gaps $\NumMlpRwbcLossGap$ and $\NumMlpDwcFLossGap$ at a final loss of about $0.05$. The drift-feedback controller therefore remains effective, and the loss cost remains negligible, on the nonlinear benchmark.

The bridge and control lanes are repeated at hidden width $\NumMlpWideHidden$. Table~\ref{tab:sm-mlp-width} reports both widths. The full finite-step prediction tracks the cumulative drift at relative deviation $\NumMlpRelCum$ and $\NumMlpWideRelCum$ with correlation $\NumMlpCorrCum$, the noise-only diffusion term has shortfall factors $\NumMlpDiffShortfall$ and $\NumMlpWideDiffShortfall$, and DWC-F holds the orbit excursion to $\NumMlpDwcFAuc$ and $\NumMlpWideDwcFAuc$ of the paired SGD baseline. The transfer persists across hidden widths.

\begin{table*}[t]
\centering
\small
\setlength{\tabcolsep}{5pt}
\begin{tabular}{cccccc}
\toprule
Width $m$ & Bridge dev. & Corr. & Diff.\ shortfall & rWBC AUC & DWC-F AUC \\
\midrule
$32$ & $\NumMlpRelCum$ & $\NumMlpCorrCum$ & $\NumMlpDiffShortfall$ & $\NumMlpRwbcAuc$ & $\NumMlpDwcFAuc$ \\
$\NumMlpWideHidden$ & $\NumMlpWideRelCum$ & $\NumMlpWideCorrCum$ & $\NumMlpWideDiffShortfall$ & $\NumMlpWideRwbcAuc$ & $\NumMlpWideDwcFAuc$ \\
\bottomrule
\end{tabular}
\caption{The bridge accuracy, the diffusion shortfall, and the controller attenuation transfer across two hidden widths of the ReLU network. Bridge deviation and correlation are the cumulative-drift statistics of the full finite-step prediction, the diffusion shortfall is the cumulative shortfall factor of the noise-only diffusion term, and the AUC ratios are the paired orbit-excursion attenuations at $\alpha=1$.}
\label{tab:sm-mlp-width}
\end{table*}

\subsection{Multi-step response closure on the ReLU benchmark}
\label{suppsubsec:mlp-response-closure}

The response-closure protocol of Supplementary Section~\ref{suppsubsec:response-closure} is repeated on this benchmark with two ReLU-specific ingredients. The directional derivative of the SGD map is evaluated through the analytic Jacobian-vector product under the active-set convention; the fixed-pattern batch Hessian is symmetric, so the same routine implements the transpose action needed by the adjoint pass. The one-step defect is evaluated from its definition $D_X^\eta=X(F_B\theta)-DF_B\,X(\theta)$, so the common-random-number telescoping is definitional and validates the implementation per realization: the residual sits at machine truncation (median $\NumMlpClosureCrnMedian$) in $\NumMlpClosureCrnClean$ of $\NumMlpClosureCrnTotal$ probes, and the remaining probes straddle an activation boundary within the finite-difference branches, reaching at most $\NumMlpClosureCrnResid$. The orbit kick itself never changes activation patterns, because pre-activations scale by the positive factor $e^{\rho}$; the finite-difference branches can cross an activation boundary during propagation. At the chosen kick $h=10^{-5}$ the telescoping residual records this effect per run.

\begin{figure*}[t]
\centering
\includegraphics[width=\textwidth]{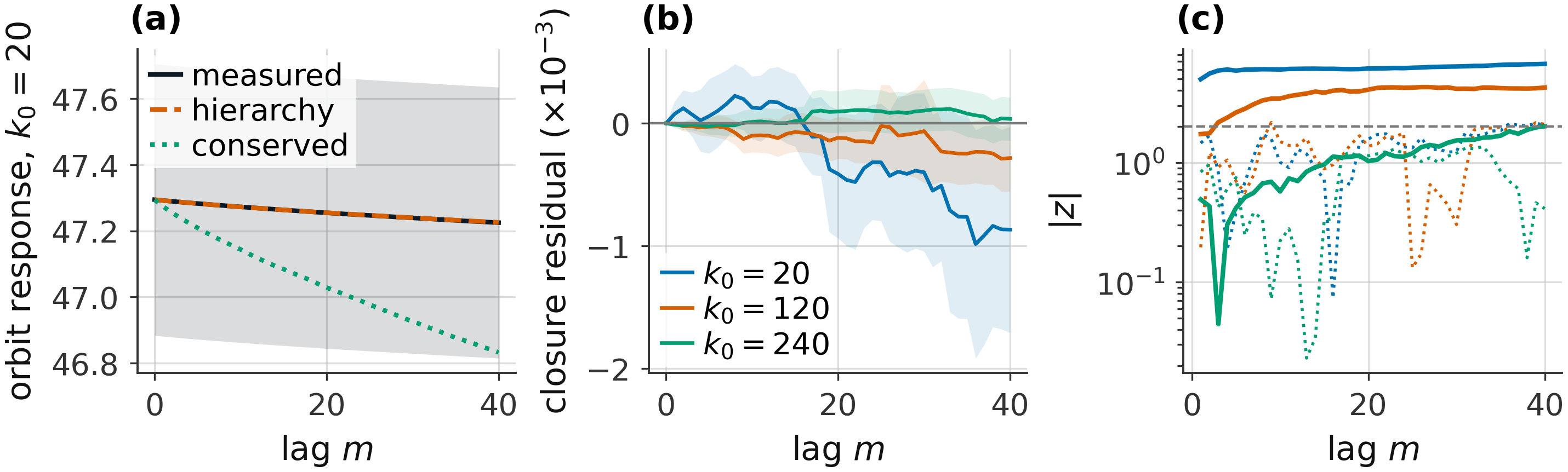}
\caption{The defect-corrected hierarchy predicts the lagged orbit response on the nonlinear ReLU benchmark, and the unbroken-symmetry reference fails where the breaking has accumulated---on this converging benchmark, at the early kick. Panel (a) shows the measured response, the hierarchy prediction, and the conserved-transport reference at $k_0=\NumMlpClosureEarlyKick$. Panel (b) shows the closure residual with $\pm 2$ SEM bands for all kick steps. Panel (c) shows $|z|$ of the conserved-reference gap (solid) against the closure $|z|$ (dotted); the dashed line marks $|z|=2$.}
\label{fig:sm-mlp-response-closure}
\end{figure*}

Over $\NumMlpClosureEnsemble$ seeds, kick steps $k_0\in\{\NumMlpClosureKicks\}$ spanning early, mid, and late training on the $400$-step horizon, and lags up to $\NumMlpClosureMaxLag$, the positive-lag closure residual stays within $|z|\le\NumMlpClosureMaxAbsZ$, calibrated by the sign-flip permutation of Supplementary Section~\ref{suppsubsec:response-closure} to $p=\NumMlpClosureMaxZPermP$ (null $95$th percentile $\NumMlpClosureMaxZPermNinetyFive$). The conserved reference is rejected at $|z|=\NumMlpClosureConservedZEarly$ at the early kick $k_0=\NumMlpClosureEarlyKick$, where the defect insertions carry $\NumMlpClosureConservedGapEarly$ of the measured response, and weakens to $|z|=\NumMlpClosureConservedZLate$ at the late kick $k_0=\NumMlpClosureLateKick$ (sign-flip permutation $p\NumMlpClosureConservedPermP$ for the maximum over kicks). On this teacher--student benchmark the gradients, and with them the accumulated breaking, are largest early in training, so the rejection strength again tracks the accumulated breaking---with the opposite time profile to the linear benchmark, whose drift keeps accumulating over its horizon. Figure~\ref{fig:sm-mlp-response-closure} shows the measured response, the hierarchy prediction, and the conserved reference.

\section{Scale-sensitive specialization with an exact drift decomposition}
\label{suppsec:scale-specialization}
\subsection{Setup and exact decomposition of the symmetry drift}

Scale-sensitive quantities such as effective learning rates, layer-norm ratios, and their interaction with weight decay and normalization organize much of the training phenomenology of scale-invariant networks \citep{vanlaarhoven2017l2bn,arora2019bn,heo2021adamp,li2022robust,yun2022angular,lobacheva2021periodic,kodryan2022sphere}. This section specializes the finite-step symmetry drift to scale-sensitive observables, layer norms, relative-scale coordinates, symmetry-tangent increments, effective-step proxies, and clipping-activation indicators on a common finite-step footing. The construction separates the explicit and stochastic contributions to the drift exactly.

The benchmark is the two-block rescaling model with blocks of dimension $48$, so $96$ parameters in total, training-set size $4096$, horizon $960$ SGD steps, mini-batch size $24$, and ensemble size $64$. The base configuration uses initialization scale $0.18$, target scale $0.8$, initial orbit offset $\rho_0=1.15$, base learning rate $0.045$, zero weight decay, and inactive clipping. Three one-parameter sweeps vary the learning rate $\eta\in\{0.02,0.04,0.08,0.12\}$, the weight decay $\lambda\in\{0,2\times 10^{-4},8\times 10^{-4},2\times 10^{-3}\}$, and the clipping threshold $c\in\{\infty,1,0.5,0.25\}$.

With weight decay and clipping, the update is $\theta_{k+1}=\theta_k-\eta(\hat g_k+\lambda\theta_k)$, where $\hat g_k$ is the clipped mini-batch gradient. Because the per-sample gradient of this model is exactly orthogonal to the symmetry tangent, $\theta^\top A\,\hat g=0$ for every batch and any scalar clipping, the one-step symmetry drift decomposes exactly, per step and per batch, as
\begin{equation}
\frac{\Delta C_k}{\eta}
=\underbrace{-\lambda(2-\eta\lambda)\,C_k}_{\text{explicit breaking}}
+\underbrace{\frac{\eta}{2}\big(\|\hat g_{a,k}\|^2-\|\hat g_{b,k}\|^2\big)}_{\text{stochastic finite-step part}} ,
\label{eq:sm-scale-decomposition}
\end{equation}
with zero cross term. The first piece is the deterministic restoring force exerted by the regularizer, which breaks the per-sample symmetry explicitly. The second piece is the stochastic finite-step part of \eqref{eq:sm-bridge-exact} evaluated on the realized batch. The decomposition holds to machine precision along every recorded trajectory. Integrated over training at $\lambda>0$ and without clipping, it recovers the modified-flow result of \citet{kunin2021neural} for rescaling symmetry, an exponentially decaying memory of the initial imbalance plus a learning-rate-weighted integral of squared-gradient differences; the per-step, per-batch form used here is exact at finite $\eta$, covers scalar clipping, and its conditional expectation supplies the gradient-noise term as well. The same orthogonality implies that the symmetry-tangent rate of the update vanishes identically at $\lambda=0$. On this benchmark, first-order motion along the symmetry tangent is entirely explicit breaking.

Every $12$ steps, the trajectories record the total drift magnitude $|\Delta C_k/\eta|$, its two components from \eqref{eq:sm-scale-decomposition}, an effective learning-rate proxy, the symmetry-tangent rate, the absolute log-norm-ratio drift rate, the layerwise radial fraction, the clipping-activation rate, and the end-of-run excursions. On the same trajectories, a four-fold seed-blocked out-of-sample test compares baseline scalar summaries against the same summaries augmented by a drift feature, run once with the total drift and once with the stochastic component only.

\begin{figure*}[t]
\centering
\includegraphics[width=.90\textwidth]{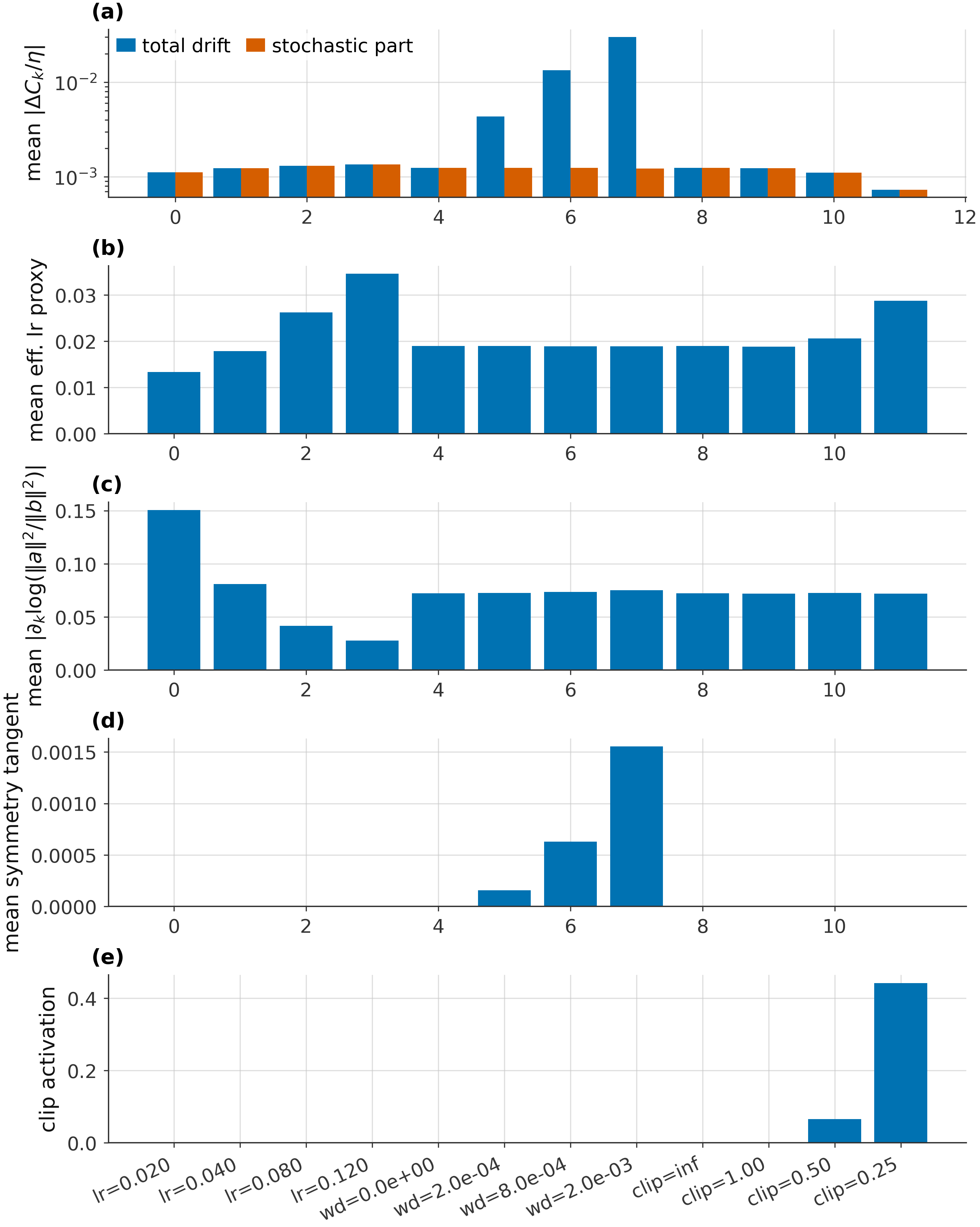}
\caption{The weight-decay axis is dominated by explicit symmetry breaking, while on the learning-rate and clipping axes the stochastic finite-step part carries the whole drift. On the weight-decay axis the stochastic part stays flat as the explicit term grows. Columns correspond to the learning-rate, weight-decay, and clipping sweeps. Panel (a) shows the mean total drift magnitude next to its stochastic component on a log scale. Panels (b)--(e) show the effective learning-rate proxy, the log-norm-ratio drift, the symmetry-tangent rate, and the clipping activation.}
\label{fig:imp-scale-summary}
\end{figure*}

\begin{figure*}[t]
\centering
\includegraphics[width=\textwidth]{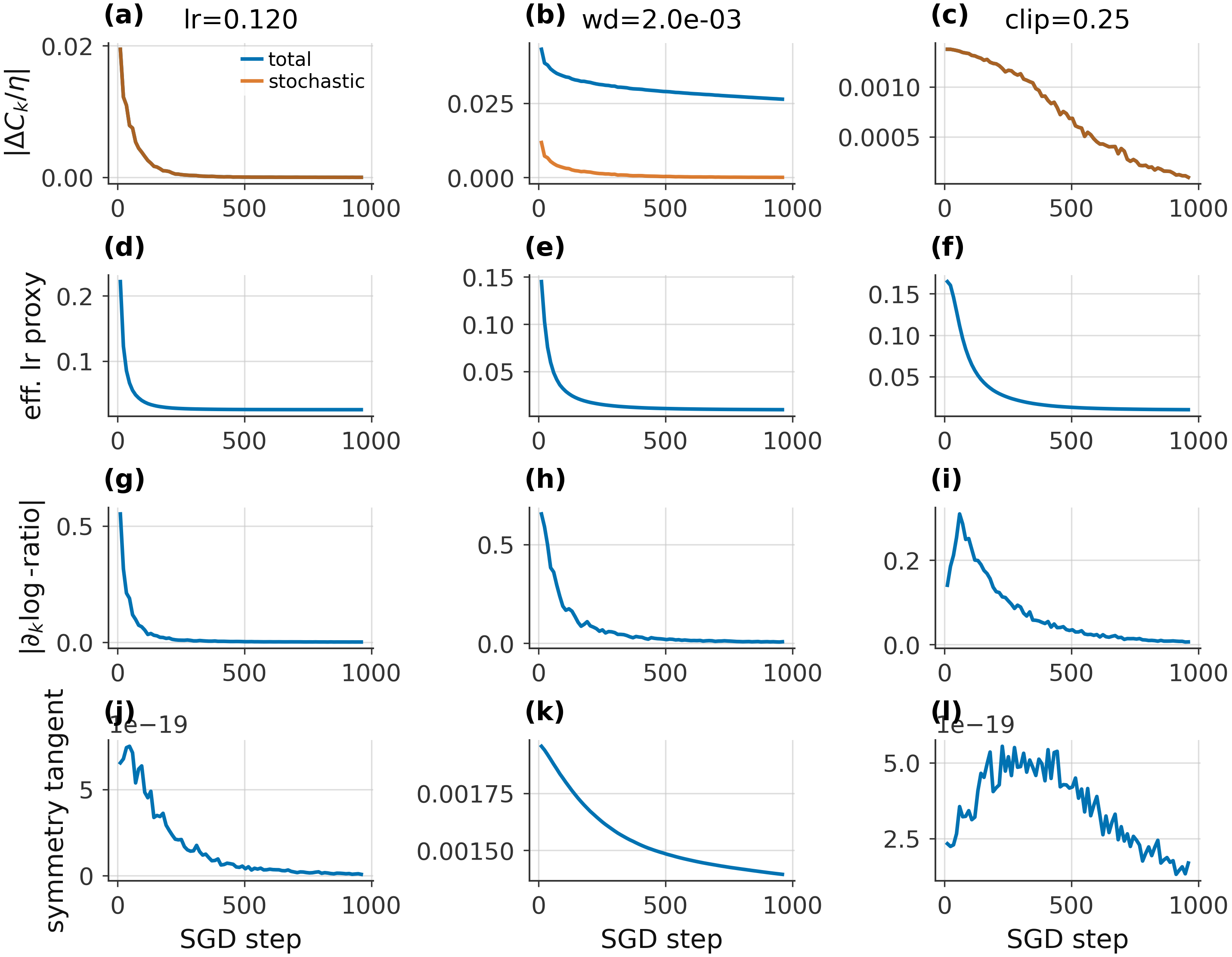}
\caption{Trajectory-level view of the drift decomposition under the strongest setting of each sweep. The total drift and its stochastic component coincide on the learning-rate and clipping columns and separate on the weight-decay column, where the explicit term dominates. Rows show the drift magnitudes, the effective-step proxy, the log-ratio drift rate, and the symmetry-tangent rate.}
\label{fig:imp-scale-traces}
\end{figure*}

\begin{figure*}[t]
\centering
\includegraphics[width=\textwidth]{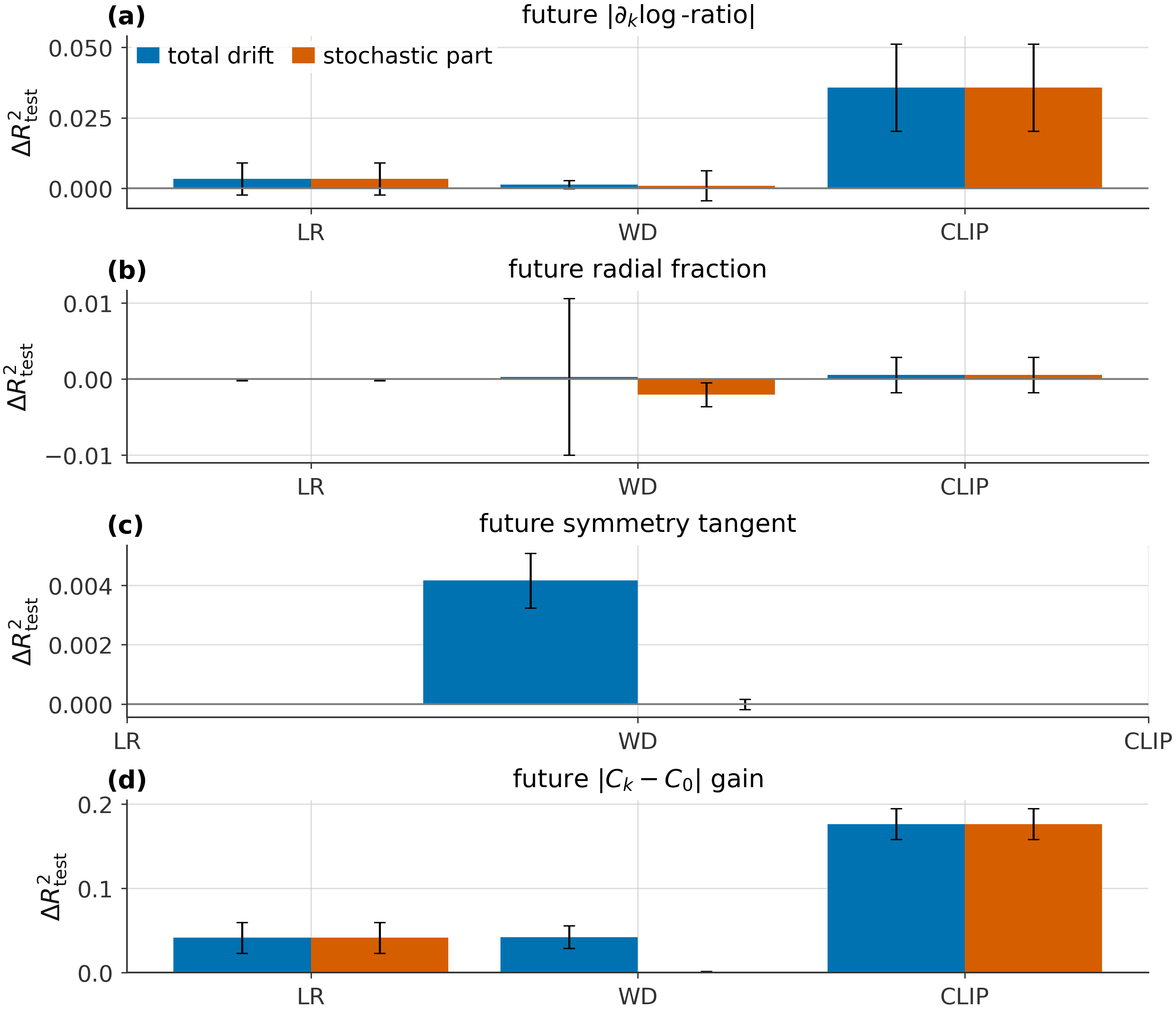}
\caption{Out-of-sample predictive value of the drift signal and its source. For each sweep axis and future target, the baseline predictor uses the sweep coordinate and compact scalar summaries, and the augmented predictor adds either the total drift magnitude or its stochastic component. Bars show the test-set improvement $\Delta R^2_{\mathrm{test}}$ under four-fold seed blocking, with error bars giving the standard deviation across folds. On the weight-decay axis the uplift for future excursion gain comes from the explicit component, since the stochastic feature alone contributes $\NumUpliftWdExcurStoch$. On the learning-rate and clipping axes the two features coincide.}
\label{fig:imp-scale-predictive}
\end{figure*}

\subsection{Results across the three sweeps}

The weight-decay axis is explicit-breaking dominated (Figure~\ref{fig:imp-scale-summary}; trajectory-level views of the strongest setting on each axis in Figure~\ref{fig:imp-scale-traces}). As $\lambda$ increases from $0$ to $2\times 10^{-3}$, the mean total drift magnitude rises from $\NumScaleWdZeroDefect$ to $\NumScaleWdMaxDefect$ and the final orbit excursion rises from $\NumScaleWdZeroExcur$ to $\NumScaleWdMaxExcur$, while the stochastic component stays flat, moving only from $\NumScaleWdZeroStoch$ to $\NumScaleWdMaxStoch$. At the largest weight decay the explicit component averages $\NumScaleWdMaxExplicit$ and accounts for the whole signal to within the reported precision. The correlations between total drift and the symmetry-tangent rate on the three positive-weight-decay settings, $\NumScaleWdTangentCorrA$, $\NumScaleWdTangentCorrB$, and $\NumScaleWdTangentCorrC$, reflect the same explicit term on both sides of the correlation, since the tangent rate itself vanishes at $\lambda=0$ by \eqref{eq:sm-scale-decomposition}.

The learning-rate and clipping axes probe the stochastic component directly, since the explicit term vanishes there and the two drift features coincide. Along the learning-rate sweep the mean drift rises from $\NumScaleLrMinDefect$ to $\NumScaleLrMaxDefect$, the effective-step proxy from $\NumScaleLrMinEff$ to $\NumScaleLrMaxEff$, and the final excursion from $\NumScaleLrMinExcur$ to $\NumScaleLrMaxExcur$. Tightening the clipping threshold to $c=0.25$ activates clipping on a fraction $\NumScaleClipRate$ of steps and suppresses the mean drift from $\NumScaleClipDefectOpen$ to $\NumScaleClipDefectTight$ and the final excursion from $\NumScaleClipExcurOpen$ to $\NumScaleClipExcurTight$, while the effective-step proxy increases from $\NumScaleClipEffOpen$ to $\NumScaleClipEffTight$. Clipping therefore damps the stochastic drift while reshaping the surrounding scale geometry, a pattern beyond scalar step-size reduction. Across all scenarios the stochastic component correlates with the effective-step proxy in the range $\NumScaleStochEffCorrMin$ to $\NumScaleStochEffCorrMax$.

The seed-blocked out-of-sample test in Figure~\ref{fig:imp-scale-predictive} localizes the predictive association of the drift signal within this benchmark. For future excursion gain, the total drift raises the test-set $R^2$ by $\NumUpliftClipExcur\pm\NumUpliftClipExcurStd$ on the clipping sweep, $\NumUpliftLrExcur\pm\NumUpliftLrExcurStd$ on the learning-rate sweep, and $\NumUpliftWdExcur\pm\NumUpliftWdExcurStd$ on the weight-decay sweep, where the uncertainties are standard deviations across the four seed-blocked folds. On the weight-decay axis the stochastic feature alone contributes $\NumUpliftWdExcurStoch\pm\NumUpliftWdExcurStochStd$, so the weight-decay uplift is carried by the explicit component, while on the learning-rate and clipping axes the uplift is carried by the stochastic finite-step part. The future log-ratio target gains $\NumUpliftClipLogRatio$ on the clipping sweep and near-zero gains elsewhere. Radial-fraction targets stay near zero, and the symmetry-tangent target is degenerate away from the weight-decay axis because the tangent rate is identically zero there. This uplift analysis is exploratory: the baseline omits the current excursion and symmetry coordinate, and the drift feature is autocorrelated with the future-excursion increment, so the reported $\Delta R^2$ measures a benchmark-internal predictive association rather than a causal or transferable effect.

The specialization supports a benchmark-internal conclusion. Within this diagonal model the one-step symmetry drift is a seed-blocked predictor of future excursion-type quantities, and the exact decomposition \eqref{eq:sm-scale-decomposition} attributes that association to the explicit regularization term where one is present and to the stochastic finite-step term under learning-rate and clipping variation. Validation across architectures remains open.

\subsection{Downstream utility of the drift-feedback controller}
\label{suppsubsec:downstream-utility}

The controllers of main-text Section~\ref{sec:main-control} are intervention-level tests: they show that the measured drift is the correct control signal, but do not by themselves establish a downstream consequence of suppressing it. This section tests one: whether controlling the rescaling channel $C=\tfrac12(\|a\|^2-\|b\|^2)$ stabilizes a quantity of independent interest---the per-block effective step size $\eta_{\mathrm{eff}}=\tfrac{\eta}{2}(\|a\|^{-2}+\|b\|^{-2})$ and the log-norm ratio $\log(\|a\|^2/\|b\|^2)$---on the diagonal two-block benchmark of Section~\ref{suppsec:scale-specialization} trained with SGD and weight decay $\lambda\in\{2\times10^{-4},8\times10^{-4},2\times10^{-3}\}$.

Over $\NumDwuEnsemble$ paired seeds (identical data, batch stream, and initialization for SGD+wd and SGD+wd+DWC-F), DWC-F reduces the late-training (final-quartile) standard deviation of $\eta_{\mathrm{eff}}$ by $\NumDwuEffLrRedLow$, $\NumDwuEffLrRedMid$, and $\NumDwuEffLrRedHigh$, and of $\log(\|a\|^2/\|b\|^2)$ by $\NumDwuLogRatioRedLow$, $\NumDwuLogRatioRedMid$, and $\NumDwuLogRatioRedHigh$, at the three weight-decay values respectively (paired sign test and Wilcoxon test $p\le\NumDwuMaxP$ at every setting and metric; at least a $\NumDwuFracLowerHigh$ fraction of seeds individually show the reduction at every $\lambda$). The effect strengthens monotonically with $\lambda$, tracking the magnitude of the explicit symmetry-breaking term $-\lambda(2-\eta\lambda)C$ that DWC-F is designed to cancel.

This stabilization is not free. Final training loss under DWC-F is higher than plain SGD+wd by $\NumDwuLossIncLow$ (absolute gap $\NumDwuLossGapAbsLow$ against a base loss of $\NumDwuLossBaseLow$), $\NumDwuLossIncMid$ ($\NumDwuLossGapAbsMid$ against $\NumDwuLossBaseMid$), and $\NumDwuLossIncHigh$ ($\NumDwuLossGapAbsHigh$ against $\NumDwuLossBaseHigh$) at the same three $\lambda$ values, again at $p\le\NumDwuMaxP$, with the increase present in nearly every seed. A control ablation applies the identical measured control signal via the exact multiplicative rescaling map $a\to a\,e^{-\eta u}$, $b\to b\,e^{+\eta u}$---which preserves the product $a\odot b$, and hence the per-sample loss, exactly---instead of DWC-F's linearized additive update; the two variants agree on the final-loss gap to within $\NumDwuExactMapMaxDiff$ at every $\lambda$ ($\NumDwuExactMapDiverged/\NumDwuExactMapRuns$ runs diverged), showing that the cost is intrinsic to altering the optimization trajectory to suppress the drift.

The tradeoff is tunable. At the largest weight decay $\lambda=2\times10^{-3}$, the $\eta_{\mathrm{eff}}$-std and log-ratio-std ratios are $\NumDwuAlphaLowEffLr$/$\NumDwuAlphaLowLogRatio$ at gain $\alpha=0.5$ (loss cost $\NumDwuAlphaLowLossIncPct$, roughly half of the $\alpha=1$ cost while retaining a sizeable fraction of the stabilization), $\NumDwuAlphaPrimaryEffLr$/$\NumDwuAlphaPrimaryLogRatio$ at the primary gain $\alpha=1$ (loss cost $\NumDwuAlphaPrimaryLossIncPct$), and $\NumDwuAlphaHighEffLr$/$\NumDwuAlphaHighLogRatio$ at $\alpha=2$ (loss cost $\NumDwuAlphaHighLossIncPct$, worse than $\alpha=1$ on both stabilization axes and on cost). Doubling the gain past $\alpha=1$ is therefore strictly counterproductive, indicating a tunable operating point.

We report this as the net effect on these two proxies: DWC-F measurably and significantly stabilizes the effective-learning-rate and layer-scale-ratio proxies under weight decay, at a quantified, gain-controllable loss cost that is small in the mild-weight-decay regime to which the paper otherwise limits its claims, and grows at stronger, less realistic weight decay.

\section{Real-data validation: Fashion-MNIST}
\label{suppsec:realdata-validation}

\subsection{Model, symmetry, and protocol}

The real-data benchmark is the multi-output two-layer network $f(x)=V\sigma(Wx)$ with ReLU activation, $W\in\R^{m\times d}$, $V\in\R^{c\times m}$, and per-sample loss $\ell=\tfrac12\|f(x)-y\|^2$ against one-hot targets. Positive homogeneity gives the exact per-neuron rescaling symmetry $(W,V)\mapsto(e^\rho W,e^{-\rho}V)$ with Noether potential $C=\tfrac12(\|W\|_F^2-\|V\|_F^2)$, and the per-sample orthogonality $\langle g_W,W\rangle-\langle g_V,V\rangle=0$ holds pointwise for every input by the same argument as in Section~\ref{suppsec:nonlinear-validation}. The drift identity $\Delta C_k/\eta=(\eta/2)(\|g_{W,k}\|_F^2-\|g_{V,k}\|_F^2)$ and the conditional expectation \eqref{eq:sm-bridge-exact} therefore hold verbatim on the real data distribution; no teacher or noise model is assumed.

Each seed draws its own training subset of $\NumFashionTrainSize$ Fashion-MNIST \citep{xiao2017fashion} examples without replacement, centers the pixels on the subset mean, and trains with hidden width $\NumFashionHidden$, mini-batch size $\NumFashionBatch$ sampled with replacement, learning rate $\eta=\NumFashionLr$, horizon $\NumFashionSteps$ steps, and entrywise initialization scale $0.05$. The bridge lane uses $\NumFashionEnsemble$ seeds; the control lane uses $\NumFashionControlEnsemble$ paired seeds with SGD, rWBC, and DWC-F at gain $\alpha=1$ under the strictly paired protocol of Supplementary Section~\ref{suppsec:control-details}, and additionally records the final full-train loss, test loss, and test accuracy on the untouched $10^4$-example test set.

\subsection{Results}

On the bridge lane the network trains from a squared loss of about $0.66$ to $\NumFashionFinalLoss$ while the symmetry channel sits near its balance point: the cumulative noise term ends at $\NumFashionNoiseCum$ and the cumulative squared-gradient term at $\NumFashionGradCum$, so the ensemble endpoint is an unresolved near-cancellation residue. The failure of the noise-only level is therefore one of sign and resolution: its prediction ends at $\NumFashionCumDiff$, resolved away from zero across seeds at $t=\NumFashionNoiseEndT$, while the observed net drift ($\NumFashionCumObs$, against a full prediction of $\NumFashionCumPred$, whose own endpoint standard error is $\NumFashionPredEndSem$) is statistically consistent with zero ($|t|=\NumFashionObsEndT$). The resolution of that null statement is bounded by the ensemble: with $\NumFashionEnsemble$ seeds the endpoint standard error is $\NumFashionObsEndSem$, so net drifts smaller than about $\NumFashionMinDetect$ in magnitude are undetectable at the $2\sigma$ level---the full prediction's endpoint lies within this resolution, consistent with the near-cancellation reading, while the noise-only prediction lies well outside it. The load-bearing comparison is paired and pathwise, because the per-seed net drift is large against its ensemble mean and state dependent: the full prediction tracks the drift along the trajectory with relative deviation $\NumFashionRelCum$ and correlation $\NumFashionCorrCum$, the noise-only diffusion term deviates by $\NumFashionRelCumDiff$, and per seed the full prediction achieves a lower trajectory error in $\NumFashionSeedFullWins$ of $\NumFashionEnsemble$ seeds (Wilson $95\%$ CI $\NumFashionSeedFullWinsCI$) with a median root-mean-square-error ratio of $\NumFashionSeedRmseRatioMedian$.

On the control lane, rWBC amplifies the paired orbit excursion to $\NumFashionRwbcAuc$ of the SGD baseline (worse than SGD in $\NumFashionRwbcWorseSeeds$ of $\NumFashionControlEnsemble$ seeds; Wilson $95\%$ CI $\NumFashionRwbcWorseCI$), while DWC-F suppresses it to $\NumFashionDwcFAuc$ (better in all $\NumFashionDwcFBetterSeeds$; CI $\NumFashionDwcFBetterCI$). This is the intervention-level image of the bridge decomposition: the rWBC score $\sigma^2\,\widehat{\tr}(\Sigma A)$ estimates only the noise part of the drift, which on this benchmark is nearly cancelled by the squared-gradient part, so cancelling it drives the channel away from its balance; the DWC-F signal is the measured finite-step drift and remains correct. Final training-loss gaps are $\NumFashionRwbcLossGap$ (rWBC) and $\NumFashionDwcFLossGap$ (DWC-F), and final test-accuracy gaps are $\NumFashionRwbcTestAccGap$ and $\NumFashionDwcFTestAccGap$, consistent with motion along a loss-invariant orbit. Main-text Figure~\ref{fig:main-realdata} shows the trajectories.

\subsection{Loss-function and depth variants}

Both variants keep the protocol of the main lane and change one factor at a time.

\paragraph{Cross-entropy.}
The per-neuron rescaling symmetry acts through the network function alone, so replacing the squared loss by cross-entropy changes only the error signal at the logits ($e=\mathrm{softmax}(f)-y$) and leaves the drift identity and the conditional-expectation bookkeeping exact. Over $\NumFashionCeEnsemble$ seeds the network trains to cross-entropy $\NumFashionCeFinalLoss$, and the drift regime changes qualitatively: the noise term dominates the squared-gradient term, the net cumulative drift is positive, and the noise-only diffusion prediction is itself accurate (its cumulative endpoint is $\NumFashionCeShortfall$ of the observed drift, relative deviation $\NumFashionCeRelCumDiffPct$ along the trajectory). The full bookkeeping tracks the drift with relative deviation $\NumFashionCeRelCum$ and correlation $\NumFashionCeCorrCum$ and still wins the per-seed comparison ($\NumFashionCeSeedFullWins$ of $\NumFashionCeEnsemble$, median error ratio $\NumFashionCeRmseRatioMedian$), by the smaller margin expected when the noise-only term is already accurate. The near-cancellation of the main lane is therefore a property of the squared-loss gradient geometry, not of the data; which regime holds is not known in advance, and the finite-step bookkeeping is the prediction that is correct in both.

\paragraph{Depth.}
A three-layer network ($784\to\NumDepthHiddenOne\to\NumDepthHiddenTwo\to 10$, squared loss) carries two aggregate per-layer rescaling channels with Noether potentials $C_1=\tfrac12(\|W_1\|_F^2-\|W_2\|_F^2)$ and $C_2=\tfrac12(\|W_2\|_F^2-\|W_3\|_F^2)$; per-sample gradients remain rank-one per layer, so the exact conditional prediction extends verbatim. Over $\NumDepthEnsemble$ seeds the bookkeeping tracks both channels with relative deviations $\NumDepthCOneRelCum$ ($C_1$) and $\NumDepthCTwoRelCum$ ($C_2$) at correlations above $0.999$, while the noise-only diffusion term underestimates the drift by factors $\NumDepthCOneShortfall$ and $\NumDepthCTwoShortfall$; the full prediction wins the paired per-seed comparison in $\NumDepthCOneWins$ of $\NumDepthEnsemble$ seeds on both channels (median error ratios $\NumDepthCOneRmseRatio$ and $\NumDepthCTwoRmseRatio$). The bookkeeping is therefore not tied to depth two.

\subsection{Batch size as a control on the balance point}
\label{suppsubsec:batchsize}

The gradient-noise contribution carries an explicit $1/(2S)$ factor through $\sigma^2=\eta/2S$, while the squared-gradient contribution does not. The two contributions therefore respond differently to the mini-batch size, and $S$---unlike the loss value---is a quantity the practitioner sets directly. This lane repeats the bridge protocol at $S\in\{\NumBsMin,\dots,\NumBsMax\}$ ($\NumBsCount$ values, $\NumBsEnsemble$ seeds each), holding every other hyper-parameter at the main lane's setting.

Across the $\NumBsMax/\NumBsMin$-fold range the cumulative noise term moves from $\NumBsNoiseMax$ to $\NumBsNoiseMin$, a factor of $\NumBsNoiseSpan$, while the squared-gradient term changes by only a factor of $\NumBsGradSpan$. Because the two terms scale differently, their sum changes sign: the predicted net drift is $\NumBsPredSmall$ at $S=\NumBsMin$ and $\NumBsPredLarge$ at $S=\NumBsMax$, crossing zero near $S\approx\NumBsCrossS$. The main lane's $S=\NumBsShippedS$ sits just beyond that crossing, so the near-cancellation regime studied in this paper is not an isolated configuration but a point on a curve that the batch size traverses. This supplies a diagnostic the loss value does not: at fixed learning rate, decreasing $S$ below roughly $\NumBsCrossS$ moves this network out of the near-cancellation regime and reverses the sign of the net symmetry drift.

The scaling of the noise term is close to, but steeper than, the $1/S$ of the instantaneous formula: a log--log fit over the sweep gives an exponent of $\NumBsSlope$. The $1/S$ factor is exact at a fixed state, whereas the quantity plotted here is accumulated along a trajectory that itself depends on $S$---smaller batches follow a noisier path and therefore visit different gradient-noise covariances---so the trajectory-level exponent is not required to equal $-1$. We report it as a trajectory-level observation rather than as a verification of the instantaneous law.

The exact finite-step prediction wins the paired per-seed comparison in $\NumBsWinsMin$--$\NumBsWinsMax$ of $\NumBsEnsemble$ seeds at every $S$, so the bookkeeping itself is unaffected by batch size over this range.

\subsection{How generic is the near-cancellation, and is the rWBC failure an estimation artifact?}
\label{suppsubsec:genericity}

\paragraph{Genericity sweep.}
The bridge protocol is repeated over a grid of $\NumGenericityConfigs$ configurations ($\NumGenericityEnsemble$ seeds each): learning rates $\{0.02,0.05,0.1\}$ at the base width and initialization, and widths $\{64,128,256\}$ crossed with initialization scales $\{0.03,0.05,0.1\}$ at the base learning rate. Table~\ref{tab:sm-genericity} reports, per configuration, the cumulative noise and squared-gradient contributions, the cancellation index $\kappa_{\mathrm{cancel}}=|{\rm noise}+{\rm grad}|/(|{\rm noise}|+|{\rm grad}|)$, and the endpoint resolution of the observed net drift. Three regimes emerge. Near the balance surface (the base configuration and its doubled learning rate, $\kappa_{\mathrm{cancel}}=\NumGenericityKappaBase$ and $\NumGenericityKappaHiEta$) the two contributions oppose and nearly cancel, and the net drift is unresolved---the regime of the main lane, stable under doubling $\eta$. Smaller initializations give a noise-dominated regime (the squared-gradient term is negligible and the noise-only prediction is adequate, as in the cross-entropy variant), and larger initializations a gradient-dominated regime with strongly resolved drifts that the noise-only term underestimates. Which regime a configuration lands in is not predictable a priori from the loss value; the exact bookkeeping is the prediction that is correct in all three, which is the operational point. Classifying the untrained initial state of all $\NumRegimeInitConfigs$ configurations by the same near-balance/dominance rule (each evaluated over $\NumRegimeInitEnsemble$ seeds, before any SGD update) agrees with the true final regime in only $\NumRegimeInitCorrect$ of $\NumRegimeInitConfigs$ cases (Wilson $95\%$ CI $\NumRegimeInitCorrectCI$, overlapping chance-level agreement); at initialization the noise-trace term is orders of magnitude smaller than the squared-gradient term for every configuration, so the initial state is degenerate for this classification and the regime only emerges from training dynamics.

\begin{table*}[t]
\centering
\footnotesize
\setlength{\tabcolsep}{5pt}
\begin{tabular}{cccrrccl}
\toprule
$\eta$ & width & init & noise & grad & $\kappa_{\mathrm{cancel}}$ & obs.\ $t$ & regime \\
\midrule
$0.02$ & $128$ & $0.05$ & $-0.009$ & $-0.029$ & $1.00$ & $-2.5$ & gradient dominated \\
$0.05$ & $64$ & $0.03$ & $0.252$ & $-0.004$ & $0.97$ & $24.1$ & noise dominated \\
$0.05$ & $64$ & $0.05$ & $0.110$ & $-0.026$ & $0.62$ & $3.5$ & noise dominated \\
$0.05$ & $64$ & $0.1$ & $-1.049$ & $-0.478$ & $1.00$ & $-13.8$ & mixed \\
$0.05$ & $128$ & $0.03$ & $0.269$ & $-0.009$ & $0.94$ & $19.5$ & noise dominated \\
$0.05$ & $128$ & $0.05$ & $0.045$ & $-0.060$ & $0.14$ & $-0.6$ & near balance \\
$0.05$ & $128$ & $0.1$ & $-2.118$ & $-1.453$ & $1.00$ & $-23.0$ & mixed \\
$0.05$ & $256$ & $0.03$ & $0.283$ & $-0.018$ & $0.88$ & $23.0$ & noise dominated \\
$0.05$ & $256$ & $0.05$ & $-0.053$ & $-0.187$ & $1.00$ & $-7.8$ & gradient dominated \\
$0.05$ & $256$ & $0.1$ & $-3.839$ & $-11.739$ & $1.00$ & $-16.7$ & gradient dominated \\
$0.1$ & $128$ & $0.05$ & $0.243$ & $-0.179$ & $0.15$ & $1.4$ & near balance \\
\bottomrule
\end{tabular}
\caption{Near-cancellation genericity sweep on Fashion-MNIST (squared loss). Noise and grad are the cumulative noise-trace and squared-gradient contributions; $\kappa_{\mathrm{cancel}}$ is small when they nearly cancel; obs.\ $t$ is the endpoint $t$ statistic of the observed net drift across seeds.}
\label{tab:sm-genericity}
\end{table*}

\paragraph{Score-estimation ablation.}
On the main lane, the rWBC amplification survives both changes of score estimator. Replacing the batch ddof-1 score by the exact full-dataset population noise trace evaluated at every visited state, an oracle unavailable in practice, yields a paired excursion ratio of $\NumFashionRwbcOracleAuc$, and removing the EMA yields $\NumFashionRwbcNoEmaAuc$, both worse than SGD in $\NumFashionRwbcAblWorse$ of $\NumFashionRwbcAblEnsemble$ seeds and indistinguishable from the standard variant. The failure originates in the noise-only theory level near the balance point, where the score's sign is systematically wrong.

\subsection{Without-replacement (epoch-shuffle) batch sampling}
\label{suppsubsec:epoch-shuffle}

The theory and every experiment above draw mini-batches i.i.d.\ with replacement; standard training instead visits each example once per epoch under a random permutation, so the batch sequence is not i.i.d.\ and the expectation-level bookkeeping is not verbatim exact under it. The per-batch drift identity $\Delta C_k/\eta=(\eta/2)(\|g_{a,k}\|^2-\|g_{b,k}\|^2)$, however, is a per-realization statement that holds for any fixed batch $B_k$ regardless of how it was drawn, so it is unaffected by the sampling schedule; what remains open is whether the ensemble-level tracking degrades under the correlated, without-replacement batch sequence. We repeat the Fashion-MNIST bridge lane with batches drawn by epoch-shuffle sampling (each epoch is a fresh random permutation of the training set, sliced into consecutive batches, re-permuted when exhausted; train size an exact multiple of the batch size so no example is dropped), $\NumShuffleEnsemble$ seeds, otherwise identical protocol. All $\NumShuffleEnsemble$ seeds complete without divergence. The full prediction tracks the cumulative drift at relative deviation $\NumShuffleRelCum$ (correlation $\NumShuffleCorrCum$)---slightly better than the $4.0\%$ relative deviation of the with-replacement lane (difference $\NumShuffleRelCumDiffFromReplacement$)---against a noise-only deviation of $\NumShuffleRelCumDiff$, and wins the paired per-seed comparison in $\NumShuffleSeedFullWins$ of $\NumShuffleEnsemble$ seeds (Wilson $95\%$ CI $\NumShuffleSeedFullWinsCI$, median error ratio $\NumShuffleSeedRmseRatioMedian$), matching or exceeding the $\NumFashionSeedFullWins$ of $\NumFashionEnsemble$ win rate under with-replacement sampling. The cumulative endpoints are $\NumShuffleCumObs$ (observed), $\NumShuffleCumPred$ (full prediction), and $\NumShuffleCumDiff$ (noise-only). The ensemble-level bookkeeping therefore tracks at least as well under without-replacement epoch shuffling as under the i.i.d.-with-replacement batches used elsewhere, with no observed degradation.

\subsection{Multi-step response closure on Fashion-MNIST}
\label{suppsubsec:fashion-response-closure}

The multi-step response-closure protocol of Supplementary Section~\ref{suppsubsec:response-closure} is repeated verbatim on the real-data multi-output Fashion-MNIST benchmark of this section (width $\NumFashionHidden$, $\NumFashionTrainSize$ examples, batch $\NumFashionBatch$, learning rate $\NumFashionLr$, $\NumFashionSteps$ steps), promoting the single-output readout vector to the readout matrix $V\in\R^{c\times m}$ of $f(x)=V\,\mathrm{ReLU}(Wx)$, with generator $X(W,V)=(W,-V)$ and Noether potential $C=\tfrac12(\|W\|_F^2-\|V\|_F^2)$. As on the single-output ReLU benchmark, the directional derivative of the SGD map is evaluated through the analytic Jacobian-vector product under the active-set convention, and the common-random-number telescoping check is definitional: the residual sits at machine truncation (median $\NumFashionClosureCrnMedian$) in $\NumFashionClosureCrnClean$ of $\NumFashionClosureCrnTotal$ probes, reaching at most $\NumFashionClosureCrnResid$ where the finite-difference branches straddle an activation boundary.

Over $\NumFashionClosureEnsemble$ seeds, kick steps $k_0\in\{\NumFashionClosureKicks\}$ spanning early, mid, and late training on the $\NumFashionSteps$-step horizon, and lags up to $\NumFashionClosureMaxLag$, the positive-lag closure residual stays within $|z|\le\NumFashionClosureMaxAbsZ$, which the sign-flip permutation calibrates to $p=\NumFashionClosureMaxZPermP$ (null $95$th percentile $\NumFashionClosureMaxZPermNinetyFive$): the defect-corrected hierarchy is not rejected. The conserved reference, which drops the defect-accumulation term, is rejected at $|z|=\NumFashionClosureConservedZEarly$ at the early kick $k_0=\NumFashionClosureEarlyKick$ (where the defect insertions already resolve the response despite carrying only $\NumFashionClosureConservedGapEarly$ of its magnitude), at $|z|=\NumFashionClosureConservedZMid$ at the mid kick $k_0=\NumFashionClosureMidKick$, and at $|z|=\NumFashionClosureConservedZLate$ at the late kick $k_0=\NumFashionClosureLateKick$ (sign-flip permutation $p\NumFashionClosureConservedPermP$ for the maximum over kicks). Unlike the synthetic linear and teacher--student ReLU benchmarks, whose breaking-accumulation profile is monotone over the training horizon, the real-data rejection strength is non-monotone in $k_0$: strongest at the earliest kick and weakest mid-training, tracking the early-training gradient magnitudes on unstructured pixel data rather than a teacher-imposed curvature scale. The closure identity---not the naive unbroken-symmetry shortcut---is what tracks the multi-step response on real data as well, extending the multi-step test beyond the synthetic lanes.

\section{Real-data validation: CIFAR-10 convolutional network}
\label{suppsec:cifar-validation}

\subsection{Model, symmetries, and protocol}

The convolutional benchmark is the bias-free network $f(x)=W_3\,\mathrm{GAP}(\sigma(\mathrm{conv}_2(\sigma(\mathrm{conv}_1(x)))))$ on CIFAR-10 \citep{krizhevsky2009cifar}, with $\mathrm{conv}_1\colon 3\to\NumCifarChanOne$ channels ($5\times5$, stride $2$), $\mathrm{conv}_2\colon \NumCifarChanOne\to\NumCifarChanTwo$ ($3\times3$, stride $2$), global average pooling, a bias-free linear read-out $W_3$, and squared loss on one-hot targets. Positive homogeneity of the ReLU makes the per-sample loss exactly invariant under the two interface rescalings $(W_1,W_2)\mapsto(e^{\rho}W_1,e^{-\rho}W_2)$ and $(W_2,W_3)\mapsto(e^{\rho}W_2,e^{-\rho}W_3)$, giving two Noether channels $C_1=\tfrac12(\|W_1\|_F^2-\|W_2\|_F^2)$ and $C_2=\tfrac12(\|W_2\|_F^2-\|W_3\|_F^2)$ with the same per-sample orthogonality as before (Euler identities along the flows). Unlike every fully connected lane, the per-sample gradient of a convolution is a sum of outer products over spatial positions rather than rank one, so this benchmark also exercises the covariance-trace bookkeeping beyond the rank-one gradient structure; per-sample squared norms are evaluated exactly through the unfold representation of the convolutions, in float64, and the per-batch drift identity $\Delta C_i/\eta=(\eta/2)(\|g_{\mathrm{up},B}\|_F^2-\|g_{\mathrm{down},B}\|_F^2)$ holds along every shipped trajectory to maximal relative residual $\NumCifarIdentityResid$.

Each seed draws its own training subset of $\NumCifarTrainSize$ examples (sampled without replacement, per-channel mean centered) and trains with mini-batch size $\NumCifarBatch$ sampled with replacement, learning rate $\eta=\NumCifarLr$, and $\NumCifarSteps$ steps. The bridge lane uses $\NumCifarEnsemble$ seeds and evaluates the exact conditional drift prediction of both channels at every visited state; the control lane uses $\NumCifarControlEnsemble$ paired seeds with SGD, rWBC, and DWC-F acting on the conv-interface channel $C_1$ under the protocol of Supplementary Section~\ref{suppsec:control-details}.

\subsection{Results}

\begin{figure*}[t]
\centering
\includegraphics[width=\textwidth]{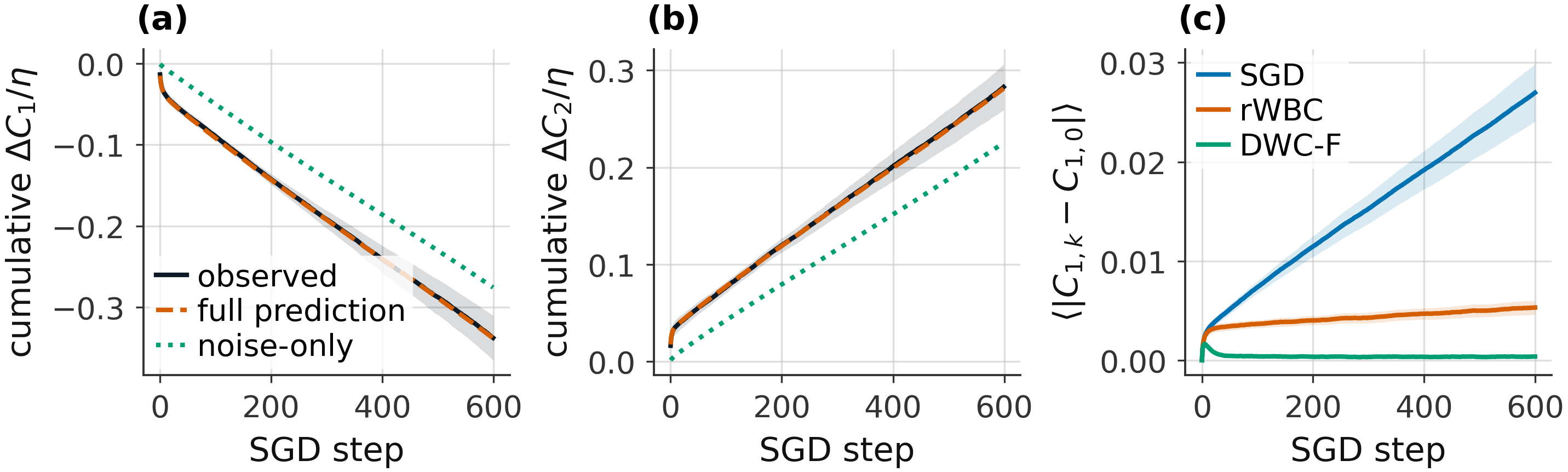}
\caption{The finite-step bookkeeping and the drift-feedback controller transfer to a bias-free convolutional network on CIFAR-10. Panels (a) and (b): cumulative symmetry drift of the two interface channels $C_1$ (conv1/conv2) and $C_2$ (conv2/read-out) over $\NumCifarEnsemble$ seeds, with the full finite-step prediction and the noise-only diffusion term. Panel (c): paired orbit excursions of the $C_1$ channel for SGD, rWBC, and DWC-F over $\NumCifarControlEnsemble$ seeds.}
\label{fig:sm-cifar}
\end{figure*}

Figure~\ref{fig:sm-cifar} shows both lanes. On the bridge lane the full finite-step prediction tracks the cumulative drift of both channels, with path-level relative deviation $\NumCifarCOneRelCum$ ($C_1$, correlation $\NumCifarCOneCorr$) and $\NumCifarCTwoRelCum$ ($C_2$, correlation $\NumCifarCTwoCorr$), against noise-only deviations of $\NumCifarCOneRelCumDiff$ and $\NumCifarCTwoRelCumDiff$; per seed the full prediction wins the paired comparison in $\NumCifarCOneWins$ of $\NumCifarEnsemble$ seeds on $C_1$ (Wilson $95\%$ CI $\NumCifarCOneWinsCI$, median error ratio $\NumCifarCOneRmseRatio$) and $\NumCifarCTwoWins$ of $\NumCifarEnsemble$ on $C_2$ (median error ratio $\NumCifarCTwoRmseRatio$). On the control lane, DWC-F suppresses the paired orbit excursion to $\NumCifarDwcFAuc$ of the SGD baseline (better in $\NumCifarDwcFBetterSeeds$ of $\NumCifarControlEnsemble$ seeds, CI $\NumCifarDwcFBetterCI$) at a final training-loss gap of $\NumCifarDwcFLossGap$ and test-accuracy gap of $\NumCifarDwcFTestAccGap$, while rWBC reaches $\NumCifarRwbcAuc$. The finite-step bookkeeping and the drift-feedback controller therefore carry over to a convolutional architecture and a second real dataset without modification.

The rWBC outcome here is the complement of the Fashion-MNIST result and supports the mechanism we attribute the failure to. This benchmark is not near a balance point: both channels have noise-only and observed drifts of the same sign, with the noise-only term merely $\NumCifarCOneRelCumDiff$ low on $C_1$, and the observed drift is resolved away from zero ($|t|=\NumCifarCOneObsEndT$). The noise-only score is therefore an adequate, if imprecise, drift signal, and the controller built on it attenuates the excursion rather than amplifying it (better than SGD in $\NumCifarRwbcBetterSeeds$ of $\NumCifarControlEnsemble$ seeds, at a final-loss gap of $\NumCifarRwbcLossGap$). The amplification on Fashion-MNIST is thus specific to the near-cancellation regime, where the noise-only level misstates the sign of the net drift. The same law, the same implementation, and the same gain succeed once the omitted squared-gradient contribution stops dominating the residual. For the absolute operating point rather than the paired gap: the SGD baseline over $\NumCifarBaselineSeeds$ seeds reaches mean final test accuracy $\NumCifarTestAcc$, mean final training loss $\NumCifarTrainLoss$, and mean final test loss $\NumCifarTestLoss$---the two-convolution network trains but does not saturate this ten-class task in $\NumCifarSteps$ steps, consistent with a bookkeeping validation rather than an accuracy benchmark.

\subsection{Scope of the real-data validation}

The real-data benchmarks are small classifiers trained with plain SGD---fully connected at depths two and three on Fashion-MNIST, and a two-convolution network on CIFAR-10---validating the bookkeeping across loss geometries, depths, and both fully connected and convolutional architectures, not at deep-network scale. Batch normalization, momentum, and adaptive optimizers remain outside the per-sample symmetry assumptions used here.

\section*{Acknowledgments}
GPT and Gemini assisted with parts of the proofs and derivations, coding, and writing. The author checked these contributions and takes responsibility for the entire paper.

\bibliography{references}
\end{document}